\documentclass{article} 
\usepackage{iclr2027_conference,times}

\usepackage{amsmath,amsfonts,bm}

\def\eqref#1{equation~\ref{#1}}

\def\1{\bm{1}}

\DeclareMathAlphabet{\mathsfit}{\encodingdefault}{\sfdefault}{m}{sl}
\SetMathAlphabet{\mathsfit}{bold}{\encodingdefault}{\sfdefault}{bx}{n}

\usepackage{hyperref}
\hypersetup{hidelinks}
\usepackage{url}
\usepackage{graphicx}
\usepackage{booktabs}
\usepackage{multirow}
\usepackage{array}
\usepackage{algorithm}
\usepackage{algorithmic}

\title{SyncTAP: Tracking Any Point\\
  from Unsynchronized Multi-View Videos}

\author{Semyeong Yu \quad Jaeho Moon \quad Munchurl Kim \\
Korea Advanced Institute of Science and Technology (KAIST), Republic of Korea \\
\texttt{\{semyu01, jaeho.moon, mkimee\}@kaist.ac.kr} \\
\url{https://kaist-viclab.github.io/synctap-site/}}

\iclrfinalcopy 
\begin{document}

\maketitle

\begin{figure}[ht]
\begin{center}
\includegraphics[width=1.0\linewidth]{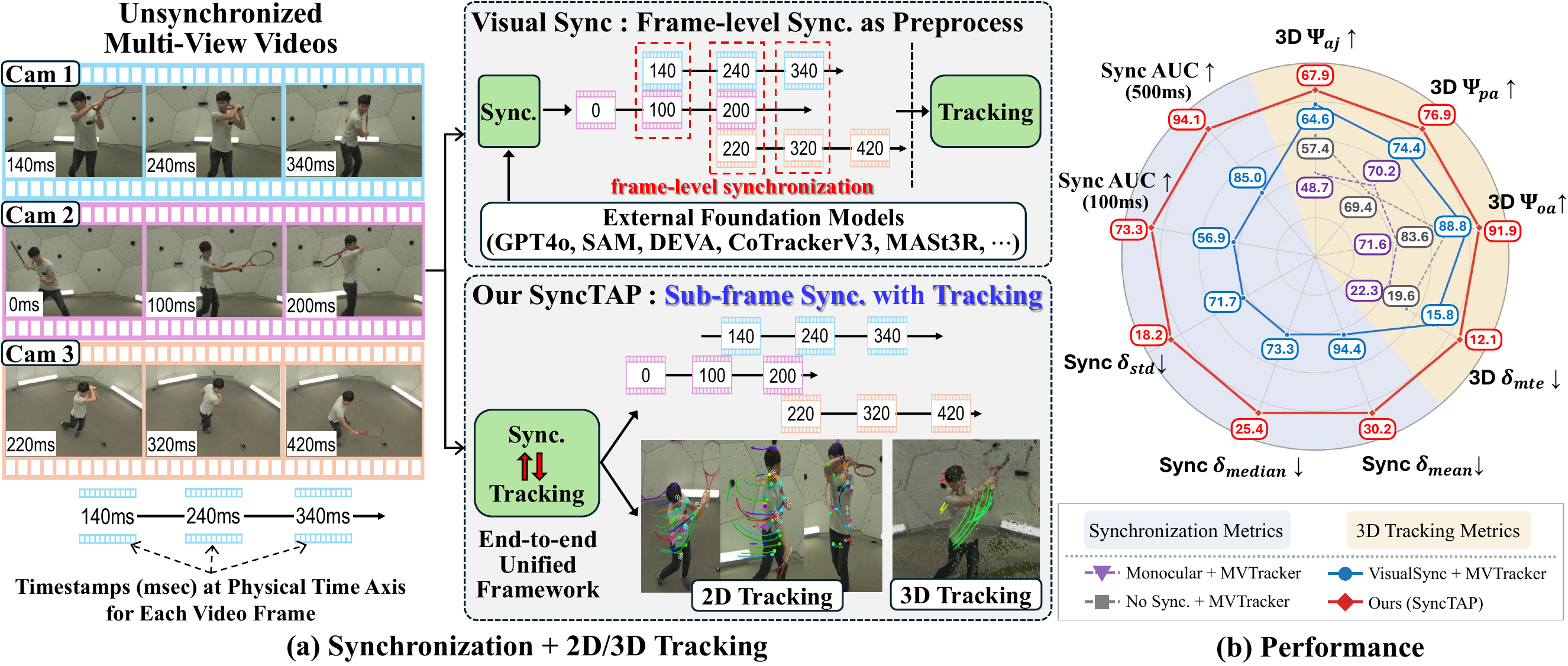}
\end{center}
\caption{(a) We introduce \textbf{SyncTAP}, a novel unified framework that jointly estimates sub-frame-level time offsets and high-fidelity one-to-one correspondent 2D/3D trajectories for unsynchronized multi-view videos. (b) SyncTAP outperforms the baseline for both synchronization and 3D tracking.}
\label{fig:fig1}
\end{figure}

\begin{abstract}
Multi-view 3D point tracking is an important prior to understand dynamic 3D scenes, but typically assumes temporally aligned input videos. Even small time offsets collapse the underlying epipolar geometry, disrupting cross-view feature aggregation and severely degrading tracking performance. We propose \textbf{SyncTAP}, the first unified tracking framework that jointly estimates sub-frame per-view time offsets and high-fidelity one-to-one correspondent 2D/3D trajectories from unsynchronized multi-view videos. First, our \textit{Epipolar-based Time Offset Initialization (EpiInit)} analytically finds initial time offsets using an epipolar constraint and a 2nd-order Taylor approximation. Then, a transformer-based refinement stage alternates two operations: (i) an \textit{Epipolar-based Time Offset Refinement (EpiRef)} module updates time offsets via Sampson error landscapes; (ii) a \textit{Spatio-Temporal-Cross-View (STCV) attention} module refines 2D/3D trajectories by introducing novel attention layers for robust feature aggregation under temporal misalignment. This joint optimization yields a mutually beneficial cycle between synchronization accuracy and tracking accuracy. Extensive experiments demonstrate that our SyncTAP achieves sub-frame synchronization accuracy, \textit{significantly} outperforming SOTA visual-based synchronization method and establishing a robust new baseline for multi-view tracking under unsynchronized conditions.
\end{abstract}
\section{Introduction}
\label{sec:introduction}

Tracking individual 3D points is a fundamental key to understand complex dynamic 3D scenes in real world. Many researchers have advanced the field of point tracking, from monocular 2D trajectory~\citep{Karaev_2025_ICCV, doersch2024bootstap} to more challenging tasks of multi-view or 3D trajectory~\citep{koo2026mv, rajivc2025multi, galoaa2026look, xiao2025spatialtrackerv2, zhang2025tapip3d} estimation. Among them, multi-view 3D point tracking~\citep{rajivc2025multi, galoaa2026look} has emerged as the most powerful geometric prior as it can incorporate diverse observations from multiple viewpoints and overcome view-specific occlusions, paving the way for future advancements in many downstream tasks such as dynamic 3D scene reconstruction.

Previous SOTA multi-view trackers heavily rely on cross-view attention~\citep{koo2026mv} or geometric projection~\citep{rajivc2025multi, galoaa2026look} for cross-view feature aggregation, strictly assuming that all multi-view videos are synchronized. Even a few frames of time offsets easily collapse the epipolar geometry, severely degrading 2D/3D tracking performance. Therefore, aligning unsynchronized multi-view videos relying on visual cues is a highly difficult but very important task.

To overcome this challenging problem, we utilize a pretrained 2D tracker with the epipolar constraint as a geometric cue for multi-view synchronization. If the two frames from a video pair are in the same global timestamp, they can be assumed to share spatially consistent cross-view correspondences. For this, we propose \textbf{SyncTAP}, a novel unified framework that \textbf{\textit{jointly} estimates \textit{sub-frame-level} per-view time offsets and high-fidelity one-to-one correspondent 2D/3D trajectories for \textit{unsynchronized} multi-view videos}. Our SyncTAP consists of a two-stage architecture with Initialization and Refinement: In the Initialization stage, our SyncTAP finds initial time offsets analytically based on the epipolar constraint resolved by the 2nd-order Taylor series approximation. In the Refinement stage, the initial time offsets and 2D/3D trajectories are iteratively refined by alternating the two operations: (i) our Epipolar-based Time Offset Refinement (EpiRef) module updates time offsets using Sampson error to capture the optimal time offsets yielding the highest cross-view consistency near the current time offset estimates; (ii) our Spatio-Temporal-Cross-View (STCV) attention network refines 2D/3D trajectories by enhancing its cross-view attention layers with temporal tolerance in order to robustly estimate trajectories under unsynchronized video inputs. This alternating refinement between the EpiRef module and STCV attention network benefits each other such that refined 2D trajectories provide more reliable epipolar landscape and more accurate time offsets lead to high-fidelity 2D/3D trajectories. Our SyncTAP shows \textit{significantly improved} \textbf{synchronization performance} with \textbf{30.2 ms (0.36 frames)} in Mean Absolute Error on our 12 fps Kubric evaluation dataset where given input videos are unsynchronized with the mean time offset of 351.1 ms, achieving \textbf{68.0\%} \textbf{reduction} compared to the SOTA visual-based synchronization method \citep{liu2025visualsync}. Consequently, the \textbf{tracking performances} of our SyncTAP are superior to those of the cascaded baselines of (i) synchronization \citep{liu2025visualsync} and a SOTA 2D tracker \citep{koo2026mv} by \textbf{4.4\%} improvement, and (ii) synchronization \citep{liu2025visualsync} and a SOTA 3D tracker \citep{rajivc2025multi} re-trained on MV-Kubric2 by \textbf{6.5\%} improvement in Average Jaccard. Our main contributions are:
\begin{itemize}
\item We propose \textbf{SyncTAP}, the first unified tracking framework for joint estimation of sub-frame per-view time offsets and one-to-one correspondent 2D/3D trajectories from unsynchronized multi-view videos.
\item We present \textbf{Epipolar-based time-offset Initialization (EpiInit)}, an analytic method using an epipolar constraint and a Taylor series approximation for robust time offset initialization.
\item \textbf{Epipolar-based time offset Refinement (EpiRef)} is proposed, which is a learning-based refinement that uses the Sampson error landscape for sub-frame time offset estimation.
\item \textbf{Spatio-Temporal-Cross-View (STCV)} attention is proposed to robustly aggregate multi-view features and improve 2D/3D tracking under temporally misaligned multi-view videos.
\end{itemize}

\section{Related Work}
\label{sec:related_works}

\noindent
\textbf{Monocular point tracking.} Long-term point tracking has advanced rapidly since TAP-Vid~\citep{doersch2022tap} and PIPs~\citep{harley2022particle}. Recent methods achieve highly accurate monocular 2D point tracking by introducing iterative refinement~\citep{doersch2023tapir}, local 4D correlation volumes~\citep{cho2024local}, cross-trajectory attention~\citep{karaev2024cotracker, Karaev_2025_ICCV}, self-supervision~\citep{doersch2024bootstap}, high-resolution dense outputs~\citep{harley2025alltracker}, and online next-token prediction~\citep{zholus2025tapnext}. For monocular 3D point tracking, several methods lift 2D trajectories to the world-space using monocular depth~\citep{xiao2024spatialtracker, xiao2025spatialtrackerv2, zhang2025tapip3d} or achieve dense long-range tracking~\citep{ngo2025delta}. Reconstruction-centric approaches~\citep{wang2025shape, seidenschwarz2025dynomo, feng2025st4rtrack} further integrate tracking with 4D scene reconstruction. Despite these advances, monocular point tracking suffers from unrecoverable occlusions and depth scale ambiguities for 3D tracking, necessitating multi-view camera setups.

\noindent
\textbf{Multi-view point tracking.} For multi-view point tracking, classical pipelines rely on feature matching~\citep{sarlin2020superglue, sun2021loftr, edstedt2024roma} and triangulation, but struggle on textureless surfaces. Other approaches obtain trajectories via Gaussian primitives~\citep{luiten2024dynamic, zheng2025gstar}. Recent advanced multi-view trackers estimate trajectories by aggregating per-view features from uplifted pixels~\citep{rajivc2025multi}, geometric constraint masks~\citep{galoaa2026look}, or cross-view attention~\citep{koo2026mv}. These tracking methods show good performance, but they commonly assume perfectly synchronized input videos for cross-view feature aggregation.

\noindent
\textbf{Multi-view synchronization.} Recovering temporal alignment is crucial for unsynchronized multi-view setups. Early works utilize two-view geometric constraints~\citep{albl2017two, rao2003view}. Some recent learning-based methods rely on domain-specific audio-visual cues~\citep{iashin2024synchformer} or human pose~\citep{choi2025humans}. Other approaches integrate synchronization directly into per-scene optimization for 3D reconstruction with NeRF~\citep{kim2024sync} or 3DGS~\citep{xu2026dynamic, lee2026synctrack4d}. Other recent methods utilize geometric motion cues~\citep{liu2025visualsync, lee2026synctrack4d}. Among them, VisualSync~\citep{liu2025visualsync} estimates time offsets via exhaustive temporal search of the Sampson error relying on external foundation models (such as dynamic object recognition~\citep{achiam2023gpt}, segmentation~\citep{ren2024grounded, cheng2023tracking}, tracking~\citep{Karaev_2025_ICCV}, and matching~\citep{leroy2024grounding}), which inherits the errors of those upstream models. To overcome this limitation, our SyncTAP itself analytically finds initial time offsets from an epipolar constraint resolved by 2nd-order Taylor series approximation, and iteratively refines both time offset estimation module and tracking module in a mutually beneficial alternating manner.
\section{Method}
\label{sec:method}

\subsection{Pipeline Overview}
\label{sec:overview}

\begin{figure}[ht]
\begin{center}
\includegraphics[width=1.0\linewidth]{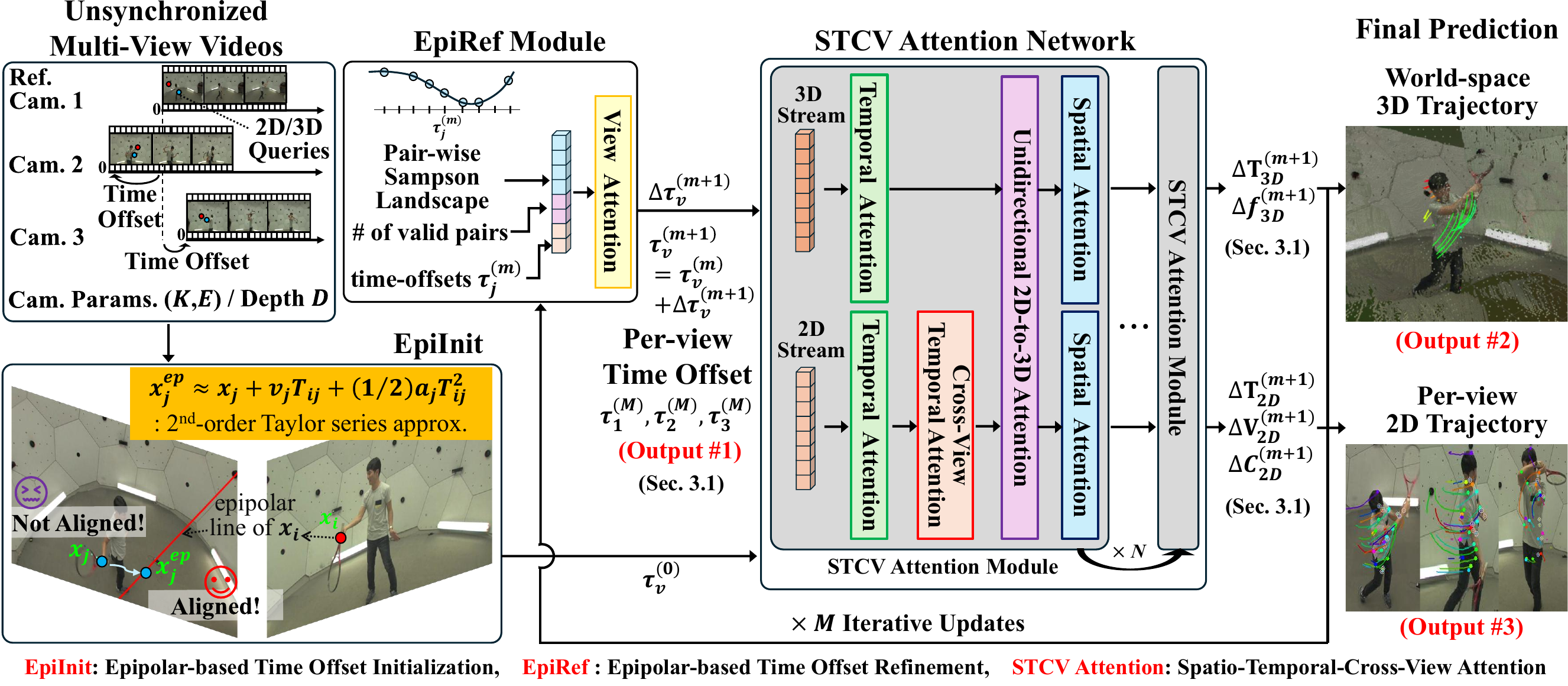}
\end{center}
\caption{\textbf{Overall pipeline of SyncTAP.} For unsynchronized videos, our framework jointly estimates (i) sub-frame per-view time offsets and (ii) one-to-one correspondent 2D/3D trajectories in the two stages where the initialization stage (\textbf{EpiInit}) is described in Sec.~\ref{sec:epiinit}, and the refinement stage alternates between \textbf{EpiRef} module (Sec.~\ref{sec:epiref}) and \textbf{STCV} attention network (Sec.~\ref{sec:tracking}).}
\label{fig:mainpipeline}
\end{figure}

Fig.~\ref{fig:mainpipeline} shows the overall architecture of our SyncTAP. Given $V$ unsynchronized multi-view videos of a dynamic scene with known stationary camera parameters, depth maps, and 2D/3D query points, the pipeline of SyncTAP jointly estimates (i) the per-view time offsets $\{\tau_v \in \mathbb{R}\}_{v=1}^{V}$, (ii) the world-space 3D trajectories $\mathbf{T}_{3D} \in \mathbb{R}^{T \times N \times 3}$ with visibility $\mathbf{V}_{3D} \in \mathbb{R}^{T \times N \times 1}$, and (iii) the pixel-space 2D trajectories $\mathbf{T}_{2D} \in \mathbb{R}^{V \times T \times N \times 2}$ with visibility $\mathbf{V}_{2D} \in \mathbb{R}^{V \times T \times N \times 1}$, where $T$ is the total number of each video's frames and $N$ is the total number of trajectories in each video, through a two-stage framework with Initialization and Refinement. In the Initialization stage, EpiInit (Sec.~\ref{sec:epiinit}) extracts 2D trajectories and analytically finds the initial time offset $\tau_v^0$ for each view $v$ using the epipolar constraint and the 2nd-order Taylor series approximation (TSA). In the Refinement stage (Sec.~\ref{sec:refinement}), time offsets $\tau_v$ and 2D/3D trajectories $\mathbf{T}_{2D}, \mathbf{T}_{3D}$ are refined in an alternating manner. At $m$-th iteration for $m \ge 0$, our EpiRef module (Sec.~\ref{sec:epiref}) predicts the time offset residual $\Delta \tau_{v}^{(m+1)}$ utilizing the local epipolar landscape, and our STCV attention network (Sec.~\ref{sec:tracking}) predicts the residual of 3D coordinates $\Delta \mathbf{T}_{3D}^{(m+1)}$, 3D feature $\Delta \mathbf{f}_{3D}^{(m+1)} \in \mathbb{R}^{T \times N \times h}$ (used to predict 3D visibility $\mathbf{V}_{3D}^{(M)}$ where $h$ is the latent space dimension), 2D coordinates $\Delta \mathbf{T}_{2D}^{(m+1)}$, 2D visibility $\Delta \mathbf{V}_{2D}^{(m+1)}$, and 2D confidence $\Delta \mathbf{C}_{2D}^{(m+1)} \in \mathbb{R}^{V \times T \times N \times 1}$, where we newly introduce Cross-View Temporal Attention Layer and Unidirectional 2D-to-3D Attention Layer to robustly aggregate other 2D views' features under temporal misalignments. Then these residuals are added iteratively as $\mathbf{X}^{(m+1)} = \mathbf{X}^{(m)} + \Delta \mathbf{X}^{(m+1)}$ for those estimates $\mathbf{X} \in \{\tau_v, \mathbf{T}_{3D}, \mathbf{f}_{3D}, \mathbf{T}_{2D}, \mathbf{V}_{2D}, \mathbf{C}_{2D}\}$.

\subsection{EpiInit: Epipolar-based Time-Offset Initialization}
\label{sec:epiinit}

Our EpiInit provides the initial per-view time offsets $\{ \tau_v^0 \}_{v=1}^V$ through an iterative two-step process: Pairwise-fitting and Global-fitting. In the Pairwise-fitting step, we obtain pairwise time offsets $T_{ij}^{n,t}$ for $n$-th trajectory pair between $i$-th video and $j$-th video at frame $t$, by applying a 2nd-order TSA to epipolar relationship to obtain a closed-form solution without an exhaustive temporal search. In the Global-fitting step, we obtain the initial per-view time offsets $\{ \tau_v^0 \}_{v=1}^V$ from all combinations of pairwise time offsets $\{T_{ij}\}_{i,j=1}^{V}$ via Laplacian solver~\citep{barooah2008estimation}.

\textbf{Pairwise-fitting via Epipolar constraint and Taylor Series Approximation (TSA).} 
\label{sec:pairwisefitting}
We first find valid pairs of visible and dynamic 2D trajectory points $\{(\mathbf{x}_i^{n,t}, \mathbf{x}_j^{n,t})\}_{n=1,t=1}^{N, T}$. Since the view pair is not yet synchronized, the epipolar constraint is violated such that $\mathbf{x}_j^{n,t}$ is not on the epipolar line of $\mathbf{x}_i^{n,t}$, that is, ${\mathbf{x}_j^{n,t}}^{\!\top} \mathbf{F}_{ij} \mathbf{x}_i^{n,t} \neq 0$, where $\mathbf{F}_{ij}$ is the fundamental matrix obtained from camera parameters of view $i$, $j$. However, we know how $\mathbf{x}_j^{n,t}$ moves by deriving velocity $\mathbf{v}_j^{n,t}$ and acceleration $\mathbf{a}_j^{n,t}$ from coordinates $\mathbf{x}_j^{n,t}$. Therefore, we can analytically predict when the tracking point will intersect the epipolar line of $\mathbf{x}_i^{n,t}$ in sub-frame precision via the following 2nd-order TSA:
\begin{equation}
\label{eq:eq1}
    \left( \mathbf{x}_j^{n,t} + \mathbf{v}_j^{n,t}\,T_{ij}^{n,t} + \tfrac{1}{2}\,\mathbf{a}_j^{n,t}\,(T_{ij}^{n,t})^{2}\right)^{\!\top} \mathbf{F}_{ij}\, \mathbf{x}_i^{n,t} \approx 0.
\end{equation}
This quadratic equation yields a closed-form estimation of pairwise time offset $T_{ij}^{n,t}$ for each valid point pair. Detailed mathematical derivation is provided in Appendix~\ref{sec:epitaylor}.
\begin{equation}
\label{eq:eq2}
    T_{ij}^{n,t} \;=\; -2C/(B \,+\, \operatorname{sign}(B)\sqrt{B^{2}-4AC})
\end{equation}
where $\enspace A = \tfrac{1}{2}\,{\mathbf{a}_{j}^{n,t}}^{\!\top} \mathbf{F}_{ij}\,\mathbf{x}_i^{n,t}$, $\enspace B = {\mathbf{v}_{j}^{n,t}}^{\!\top} \mathbf{F}_{ij}\,\mathbf{x}_i^{n,t}$, and $\enspace C = {\mathbf{x}_{j}^{n,t}}^{\!\top} \mathbf{F}_{ij}\,\mathbf{x}_i^{n,t}$.

\textbf{Global-fitting via Laplacian Solver.}
\label{sec:globalfitting}
After the Pairwise-fitting step, a single view pair $i,j$ has a distribution of pairwise time offsets $\{T_{ij}^{n,t}\}_{n=1,t=1}^{N,T}$. Rather than naively averaging, which can be vulnerable to outliers from inaccurate tracks, we aggregate point-pairwise time offsets $\{T_{ij}^{n,t}\}_{n=1, t=1}^{N,T}$ into a single representative view-pairwise time offset $T_{ij}$ by taking the mode of their orthogonality-weighted histogram. The orthogonality upweights the well-posed dynamic points moving perpendicular to the epipolar line. Given these \textit{view-pairwise} time offsets $\{T_{ij}\}$, we obtain the initial \textit{per-view} time offsets $\{ \Delta \tau_{v}^0 \}_{v=1}^{V}$ by minimizing a weighted energy function for all view pairs as:
\begin{equation}
\label{eq:eq3}
    E(\Delta\tau^0) \;=\; \sum\nolimits_{j=1}^{V} \sum\nolimits_{i\ne j} W_{ij}\,\bigl(\Delta\tau_i^0 - \Delta\tau_j^0 -  T_{ij}\bigr)^{2},
\end{equation}
where the confidence weight $W_{ij}$ is derived from the number of valid point pairs and the sharpness of the pairwise time offset distribution. We can formulate this problem as Laplacian matrix equation which yields closed-form solution. Detailed mathematical derivation and the assumption of graph connectivity can be found in Appendix~\ref{sec:laplaciansolver} and \ref{sec:revision_connectivity}, respectively. In Eq.~\ref{eq:eq3}, the Laplacian matrix becomes singular if any reference view does not exist, leading to an infinite number of solutions. To solve this, we apply Tikhonov regularization and shift the estimated per-view time offsets to set the first view (Camera 1) as the reference view ($\Delta \tau_1^0 = 0$).

Since we can obtain $\{ \Delta \tau_{v}^0 \}_{v=1}^{V}$ via the closed-form solutions for Eqs. \ref{eq:eq2} and \ref{eq:eq3}, this eliminates the need for an exhaustive temporal search over the entire time. However, the 2nd-order TSA in Eq. \ref{eq:eq1} is a local approximation which works well only near the current estimate with small $T_{ij}^{n,t}$. Therefore, EpiInit iteratively alternates between Pairwise-fitting and Global-fitting until convergence. We empirically found that most samples converge within nearly 4 iterations on our Kubric dataset. Detailed experiments are in Appendix~\ref{sec:epiinititer}. Importantly, the initial sub-frame per-view time offsets $\{ \Delta \tau_{v}^0 \}_{v=1}^{V}$ become good starting points for the refinement of time offsets in the following Refinement stage.

\subsection{Refinement Stage - Iterative Refinement of Time Offsets and Trajectories}
\label{sec:refinement}

Since the estimated 2D trajectories used in the EpiInit module are not accurate under cross-view attention of temporally misaligned features due to the absence of initially estimated time offsets, each pairwise time offset $T_{ij}$ is often noisy from inaccurately estimated $\mathbf{v}_j$ and $\mathbf{a}_j$. So, we need to alternately refine (i) the time offset residual $\Delta \tau_{v}^{(m+1)}$ via the EpiRef module and (ii)  the 2D/3D trajectory coordinates residuals, $\Delta \mathbf{T}_{2D}^{(m+1)}$ and $\Delta \mathbf{T}_{3D}^{(m+1)}$, via the STCV attention network. The strength of SyncTAP also lies in this alternating iterative refinement where they mutually benefit each other. That is, the improved time offset from the EpiRef module re-aligns per-view 2D information to yield more accurate trajectories, and the refined trajectories from the STCV attention network make the epipolar landscape sharper, leading to estimate the time offsets more accurately.

\subsubsection{EpiRef: Epipolar-based Time Offset Refinement Module}
\label{sec:epiref}

The EpiRef module utilizes an epipolar constraint landscape as a hint for time offset estimation. This is motivated from the recent 2D point trackers \citep{cho2024local}, where they encode a local landscape of cosine similarities between the query point's features and nearby pixels' features so that transformer can recognize \textit{which nearby pixel looks the most similar to the query point.} We apply this strategy analogously to the time offset refinement. For time offset estimate $\tau_{j}^{(m)}$ at $m$-th iteration for $j$-th view, we sample a set of time offset candidates, denoted as $\tau_{j, \text{cand}}^{(m)}=\tau_{j}^{(m)} + \delta \times s$, where $\delta \in \{-R, ..., R\}$ is an offset adjustment within a temporal range $R$ and $s$ is a scale factor for $\delta$. We shift the current estimated 2D trajectory $\mathbf{x}_j^{(m)}(t_j)$ and known camera parameters $K_j(t_j), E_j(t_j)$ at frame $t_j$ of view $j$ by the candidate, which yields $\mathbf{x}_j^{(m)}(t_{\text{cand}})$, $K_j(t_{\text{cand}})$, and $E_j(t_{\text{cand}})$ where $t_{\text{cand}} = t_j - \delta \times s$. For error measurement, we utilize the Sampson error \citep{hartley2003multiple} which approximates the distance from a point $\mathbf{x}_j^{(m)}(t_{\text{cand}})$ of view $j$ to the epipolar line of the corresponding point $\mathbf{x}_i^{(m)}(t_i)$ of view $i$ where $t_{\text{cand}} = t_i - (\tau_{j, \text{cand}}^{(m)} - \tau_i^{(m)})$. The Sampson error with the fundamental matrix $\mathbf{F}_{ij}$ between $i$-th camera at time $t_i$ and $j$-th camera at time $t_{\text{cand}}$ is:
\begin{equation}
    \scalebox{0.95}{$
    E_{\text{Sam}}\left(\mathbf{x}_i^{(m)}, \mathbf{x}_j^{(m)}, \mathbf{F}_{ij}\right) 
    = \left( {\mathbf{x}_j^{(m)}(t_{\text{cand}})}^\top \mathbf{F}_{ij} \mathbf{x}_i^{(m)}(t_i) \right)^2 \Bigg/ \left[ \left\| \mathbf{F}_{ij} \mathbf{x}_i^{(m)}(t_i) \right\|_{1,2}^{2} + \left\| \mathbf{F}_{ij}^\top \mathbf{x}_j^{(m)}(t_{\text{cand}}) \right\|_{1,2}^{2} \right]
    $}
\end{equation}

For each time offset candidate, we aggregate point-pairwise Sampson errors $E_{\text{Sam}}$ into view-pairwise Sampson errors $\sum E_{\text{Sam}}^{ij}$ between view $i$ and $j$. Then we concatenate the errors across all time offset candidates and map them into min-max normalized matching scores $S_{\text{Sam}}^{ij} = \exp(-\text{Norm}(\sum E_{\text{Sam}}^{ij}))$. We encode them into pair-wise embeddings $Emb_{ij}$, and sum across all other views $i \neq j$ to yield per-view embedding $Emb_j$. To construct the final input token for our EpiRef module, we concatenate $Emb_j$ with $\tau_{j}^{(m)}$ and $N_{j}^{\text{vp}}$, where $N_{j}^{\text{vp}}$ is the number of views sharing at least one valid (dynamic and visible) point pair with view $j$. Importantly, the final input token enables the module to recognize \textit{which time offset candidate yields the best geometric consistency to minimize the Sampson error against other views.} Finally, the EpiRef module predicts time offset residual $\Delta \tau_{j}^{(m+1)}$ at $m$-th iteration by a view attention layer from the final input token.

\subsubsection{Spatio-Temporal-Cross-View (STCV) Attention Network}
\label{sec:tracking}

\begin{figure}[ht]
\begin{center}
\includegraphics[width=0.7\linewidth]{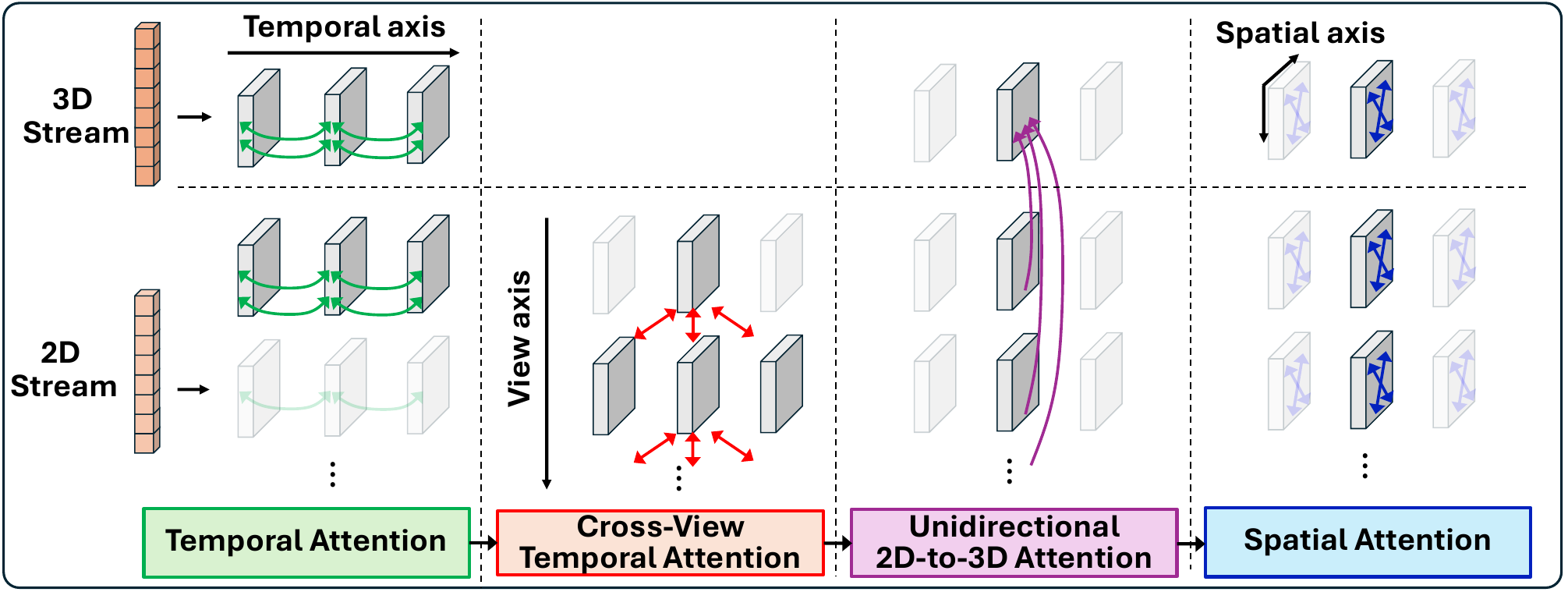}
\end{center}
\caption{\textbf{Our STCV attention module.} It newly contains (i) a Cross-View Temporal Attention Layer that allows each 2D view embedding to attend to temporally nearby embeddings of other 2D views, and (ii) an Unidirectional 2D-to-3D Attention Layer allowing 3D stream to robustly aggregate 2D embeddings in latent space for high-fidelity tracking under unsynchronized multi-view inputs.}
\label{fig:trackingblock}
\end{figure}

We adopt the architectures of MV-TAP \citep{koo2026mv} and MVTracker \citep{rajivc2025multi} as the backbones of 2D and 3D tracking, respectively. Fig.~\ref{fig:trackingblock} illustrates the concept of our STCV Attention network that robustly handles unsynchronized inputs by newly adding two attention layers: Cross-View Temporal Attention Layer and Unidirectional 2D-to-3D Attention Layer.

\textbf{Cross-view Temporal Attention Layer (CVTAL).} MV-TAP \citep{koo2026mv} applies a cross-view self-attention across corresponding frames. Given unsynchronized inputs, identical video frame indices no longer correspond to the same global timestamp. To address this temporal misalignment, we introduce CVTAL so that each 2D view can attend to a local temporal neighborhood ($\pm \rho$ frames) in other views under current $\tau_v^{(m)}$. This provides cross-view temporal tolerance, enabling the CVTAL to robustly assign higher attention weights to the most aligned frames while our EpiRef converges.

\textbf{Unidirectional 2D-to-3D Attention Layer (U3DAL).} Following MVTracker \citep{rajivc2025multi}, 3D input token aggregates per-view 2D features by computing feature correlation between 3D tracking point and $K$-nearest uplifted 2D pixels in the world space. This deterministic point-wise sampling relying on geometric unprojection easily fails under unsynchronized inputs. Instead, we introduce U3DAL so that 3D embedding can robustly capture multi-view 2D information in latent space. Notably, the attention layer is unidirectional (2D $\rightarrow$ 3D) to preserve the capability of 2D input tokens constructed from 4D feature correlation within each video regardless of time offsets.

\subsection{Loss Functions}
\label{sec:loss}

We jointly optimize the total loss $\mathcal{L}_{\text{total}}^{j}$ of $j$-th sliding window for time offset and 2D/3D trajectory:
\begin{equation}
\resizebox{\linewidth}{!}{$
\mathcal{L}_{\text{total}}^{j} = \sum\limits_{m=1}^{M} \gamma^{M-m} \Big(\lambda_{\text{coords}}^{\text{2D}} \mathcal{L}_{\text{coords}}^{\text{2D}} + \lambda_{\text{vis}}^{\text{2D}} \mathcal{L}_{\text{vis}}^{\text{2D}} + \lambda_{\text{conf}}^{\text{2D}} \mathcal{L}_{\text{conf}}^{\text{2D}} + \lambda_{\text{coords}}^{\text{3D}} \mathcal{L}_{\text{coords}}^{\text{3D}} + \lambda_{\text{vis}}^{\text{3D}} \mathcal{L}_{\text{vis}}^{\text{3D}} + \lambda_{\text{offset}}\mathcal{L}_{\text{offset}} \Big),
$}
\end{equation}

where $\gamma$ is an exponential decay factor for iterative updates and $\lambda_{*}^{\text{2D}}, \lambda_{*}^{\text{3D}}$ are loss weights. The 2D/3D trajectory losses ($\mathcal{L}_{\text{coords}}^{\text{2D}}, \mathcal{L}_{\text{vis}}^{\text{2D}}, \mathcal{L}_{\text{conf}}^{\text{2D}}$ / $\mathcal{L}_{\text{coords}}^{\text{3D}}, \mathcal{L}_{\text{vis}}^{\text{3D}}$) are the same as those of \citet{koo2026mv} and \citet{rajivc2025multi}. The time offset loss is defined as: $\mathcal{L}_{\text{offset}}=\sum_{v=1}^{V}|\tau_v^{(m)}-\tau_v^*|$ where $\tau_v^{(m)}$ is $m$-th predicted time offset and $\tau_v^*$ is GT time offset for view $v$. See Appendix~\ref{sec:loss_equation} for details.
\section{Experiments}
\label{sec:experiments}
\textbf{Datasets.} Recent multi-view 3D trackers rely on synthetic training data due to the need for ground-truth 3D trajectories. The MV-Kubric dataset \citep{rajivc2025multi} consists of 5K videos of 24-frame length, each of which is too short to simulate unsynchronized inputs with diverse offset ranges. So, we newly generated a synthetic dataset of 5,265 scenes, named as \textbf{MV-Kubric2}, each of which consists of 10 views of 48-frame length following the MV-Kubric generation pipeline. Then we evaluate models on MV-Kubric2 test set. To prove generalizability, we also evaluate models on four real-world datasets: CMU Panoptic Studio dataset \citep{joo2015panoptic}, DexYCB dataset \citep{chao2021dexycb}, Harmony4D dataset \citep{khirodkar2024harmony4d}, and 3D-POP dataset \citep{naik20233d}. We simulate unsynchronized multi-view videos by sampling ground-truth per-view time offsets from the normal distribution $\mathcal{N}(0, \sigma_{\tau}^2)$ where the configuration for each dataset is described in Appendix~\ref{sec:dataset}.

\textbf{Evaluation metrics.} We report per-view synchronization errors in milliseconds (\textit{ms}) regardless of dataset-specific frame rates. \textbf{Synchronization performance} is measured in terms of \textbf{(i) Mean Absolute Error} $\mathbf{\delta_{\text{mean}}}$, \textbf{(ii) Median Absolute Error} $\mathbf{\delta_{\text{median}}}$, \textbf{(iii) Standard Deviation of Absolute Error} $\delta_{\text{std}}$, and \textbf{(iv) Area Under the Curve (AUC)} with thresholds 100 $ms$ ($A@100$) and 500 $ms$ ($A@500$), excluding the reference view for a fair comparison since we set $\tau_{1}=0$. \textbf{2D/3D tracking performance} is measured in terms of \textbf{(i) Average Position Accuracy} $\psi_{\text{pa}}$ as the Percentage of Correct Keypoints averaged over pre-defined thresholds, \textbf{(ii) Occlusion Accuracy} $\psi_{\text{oa}}$ as the binary classification of visibility, and \textbf{(iii) Average Jaccard} $\psi_{\text{aj}}$ as a joint evaluation of $\psi_{\text{pa}}$ and $\psi_{\text{oa}}$. 3D tracking performance is also measured in terms of \textbf{(iv) Median Trajectory Error} $\delta_{\text{mte}}$ as the median spatial error in the unit of centimeters. More details about metrics are described in Appendix~\ref{sec:metric}.

\textbf{Implementation details.} We train our SyncTAP on MV-Kubric2 dataset for 30k iterations using two NVIDIA A6000 48GB GPUs (1 batch/GPU). Our 2D and 3D backbones are initialized from \citet{koo2026mv} and \citet{rajivc2025multi}, respectively. To process long videos, we use a sliding window of 12 frames with a stride of 8. Details about implementation details are in Appendix~\ref{sec:implementation}.

\textbf{Baselines.} For multi-view synchronization, we compare our SyncTAP against frame-level estimation models (MASt3R~\citep{leroy2024grounding}, VisualSync~\citep{liu2025visualsync}) and a per-scene optimization method (SyncNeRF~\citep{kim2024sync}). For multi-view point tracking, we compare our SyncTAP against (i) \textit{single baselines} without synchronization (MV-TAP~\citep{koo2026mv} for 2D, and MVTracker~\citep{rajivc2025multi} for 3D), (ii) \textit{MASt3R-cascaded baselines} (MASt3R + MV-TAP/MVTracker), and (iii) \textit{VisualSync-cascaded baselines} (VisualSync + MV-TAP/MVTracker). For 3D tracker baseline, we adopt both the original released MVTracker and the MVTracker re-trained on MV-Kubric2 with the same training setup as SyncTAP. The 3D tracking performance is evaluated with two protocols: (I) the whole interval (at least one recorded view) and (II) the all-view-overlap interval (all input views recorded), where the synchronization performance of the cascaded baselines is unchanged by this choice. Details about baseline implementation are in Appendix~\ref{sec:baseline}.

\begin{table}[t]
  \caption{
    \textbf{Multi-view synchronization performance} on MV-Kubric2, CMU Panoptic Studio, DexYCB, 3D-POP, and Harmony4D datasets. \textbf{Bold}: best, \underline{underline}: second-best.
  }
  \label{tab:sync}
  \begin{center}
  \renewcommand{\arraystretch}{1.15}
  \setlength{\tabcolsep}{2pt}
  \resizebox{\linewidth}{!}{%
    \begin{tabular}{l *{5}{c} *{5}{c} *{5}{c}}
      \toprule
      \multirow{2}{*}{\textbf{Method}}
        & \multicolumn{5}{c}{\textbf{MV-Kubric2}}
        & \multicolumn{5}{c}{\textbf{CMU Panoptic Studio}}
        & \multicolumn{5}{c}{\textbf{DexYCB}} \\
      \cmidrule(lr){2-6} \cmidrule(lr){7-11} \cmidrule(lr){12-16}
        & $\delta_{\text{mean}}$ $\downarrow$ & $\delta_{\text{median}}$ $\downarrow$ & $\delta_{\text{std}}$ $\downarrow$ & $\text{A}@100$ $\uparrow$ & $\text{A}@500$ $\uparrow$
        & $\delta_{\text{mean}}$ $\downarrow$ & $\delta_{\text{median}}$ $\downarrow$ & $\delta_{\text{std}}$ $\downarrow$ & $\text{A}@100$ $\uparrow$ & $\text{A}@500$ $\uparrow$
        & $\delta_{\text{mean}}$ $\downarrow$ & $\delta_{\text{median}}$ $\downarrow$ & $\delta_{\text{std}}$ $\downarrow$ & $\text{A}@100$ $\uparrow$ & $\text{A}@500$ $\uparrow$ \\
      \midrule
      GT offset
        & 351.1 & 325.3 & 188.7 & 9.9 & 39.3
        & 361.1 & 355.6 & 163.6 & 8.3 & 33.4
        & 193.3 & 190.0 & \underline{57.1} & 20.0 & 61.5 \\
      SyncNeRF~\citep{kim2024sync}
        & 386.4 & 345.8 & 408.0 & 5.4 & 37.2
        & 350.3 & 344.9 & 445.3 & 11.6 & 33.8
        & 255.0 & 229.1 & 303.8 & 15.4 & 51.5 \\
      MASt3R~\citep{leroy2024grounding}
        & 157.0 & 147.6 & 79.2  & 40.0 & 74.7
        & 479.6 & 511.1 & 209.7 & 14.4 & 42.0
        & 233.3 & 230.0 & 112.5 & 18.3 & 62.0 \\
      VisualSync~\citep{liu2025visualsync}
        & \underline{94.4} & \underline{73.3} & \underline{71.7} & \underline{56.9} & \underline{85.0}
        & \underline{168.5} & \underline{166.7} & \underline{89.2} & \underline{31.5} & \underline{67.8}
        & \underline{133.3} & \underline{100.0} & 100.8 & \underline{45.0} & \underline{73.7} \\
      \textbf{SyncTAP (Ours)}
        & \textbf{30.2} & \textbf{25.4} & \textbf{18.2} & \textbf{73.3} & \textbf{94.1}
        & \textbf{29.4} & \textbf{27.5} & \textbf{18.3} & \textbf{70.9} & \textbf{94.0}
        & \textbf{44.7} & \textbf{32.4} & \textbf{33.3} & \textbf{70.4} & \textbf{91.4} \\
      \midrule
      \multirow{2}{*}{\textbf{Method}}
        & \multicolumn{5}{c}{\textbf{3D-POP}}
        & \multicolumn{5}{c}{\textbf{Harmony4D}}
        & \multicolumn{5}{c}{} \\
      \cmidrule(lr){2-6} \cmidrule(lr){7-11}
        & $\delta_{\text{mean}}$ $\downarrow$ & $\delta_{\text{median}}$ $\downarrow$ & $\delta_{\text{std}}$ $\downarrow$ & $\text{A}@100$ $\uparrow$ & $\text{A}@500$ $\uparrow$
        & $\delta_{\text{mean}}$ $\downarrow$ & $\delta_{\text{median}}$ $\downarrow$ & $\delta_{\text{std}}$ $\downarrow$ & $\text{A}@100$ $\uparrow$ & $\text{A}@500$ $\uparrow$
        & & & & & \\
      \midrule
      GT offset
        & 483.3 & 475.0 & \underline{163.8} & 6.9 & 25.1
        & \underline{262.0} & 227.8 & \underline{150.7} & 22.0 & 47.3
        & & & & & \\
      MASt3R~\citep{leroy2024grounding}
        & 463.9 & 491.7 & 219.4 & 5.6 & 31.4
        & 392.6 & 363.9 & 181.6 & 14.4 & 43.0
        & & & & & \\
      VisualSync~\citep{liu2025visualsync}
        & \underline{350.0} & \underline{341.7} & 240.6 & \underline{12.5} & \underline{38.3}
        & 264.8 & \underline{208.3} & 162.6 & \underline{25.2} & \underline{53.1}
        & & & & & \\
      \textbf{SyncTAP (Ours)}
        & \textbf{37.2} & \textbf{38.9} & \textbf{27.4} & \textbf{68.2} & \textbf{93.2}
        & \textbf{135.6} & \textbf{125.7} & \textbf{90.3} & \textbf{49.3} & \textbf{73.6}
        & & & & & \\
      \bottomrule
    \end{tabular}
  }
  \end{center}
\end{table}
\begin{table}[t]
  \caption{
    \textbf{Multi-view 3D tracking performance} on MV-Kubric2, CMU Panoptic Studio, and DexYCB datasets.
  }
  \label{tab:tracking_3d}
  \centering
  \vspace{\baselineskip}
  \renewcommand{\arraystretch}{1.0}
  \setlength{\tabcolsep}{2.5pt}
  \resizebox{\linewidth}{!}{%
    \begin{tabular}{l c *{4}{c} *{4}{c} *{4}{c}}
      \toprule
      \multirow{2}{*}{\textbf{Method}}
      & \multirow{2}{*}{\textbf{Sync.}}
      & \multicolumn{4}{c}{\textbf{MV-Kubric2}}
      & \multicolumn{4}{c}{\textbf{CMU Panoptic Studio}}
      & \multicolumn{4}{c}{\textbf{DexYCB}} \\
      
      \cmidrule(lr){3-6}
      \cmidrule(lr){7-10}
      \cmidrule(lr){11-14}
      
      &
      & $\psi_{\text{aj}}\uparrow$
      & $\psi_{\text{pa}}\uparrow$
      & $\psi_{\text{oa}}\uparrow$
      & $\delta_{\text{mte}}\downarrow$
      
      & $\psi_{\text{aj}}\uparrow$
      & $\psi_{\text{pa}}\uparrow$
      & $\psi_{\text{oa}}\uparrow$
      & $\delta_{\text{mte}}\downarrow$
      
      & $\psi_{\text{aj}}\uparrow$
      & $\psi_{\text{pa}}\uparrow$
      & $\psi_{\text{oa}}\uparrow$
      & $\delta_{\text{mte}}\downarrow$
      \\
      \midrule

      \multicolumn{14}{l}{\textbf{\textit{Whole interval evaluation protocol}}} \\
      MVTracker~\citep{rajivc2025multi}
      &
      &
      51.6 & 70.6 & 76.8 & 20.4
      &
      56.9 & \underline{84.1} & 67.6 & 7.8
      &
      \underline{67.4} & 82.7 & 80.6 & 3.22
      \\

      MASt3R~\citep{leroy2024grounding} + MVTracker~\citep{rajivc2025multi}
      & \checkmark
      &
      50.8 & 69.6 & 77.3 & 20.3
      &
      53.0 & 81.6 & 66.2 & 7.6
      &
      66.4 & 82.2 & 79.0 & 3.37
      \\

      VisualSync~\citep{liu2025visualsync} + MVTracker~\citep{rajivc2025multi}
      & \checkmark
      &
      52.8 & 71.1 & 78.4 & 19.8
      &
      51.7 & 80.6 & 65.0 & 7.0
      &
      67.2 & \underline{83.4} & 79.7 & \underline{2.98}
      \\

      MVTracker (re-trained) &  & 50.3 & 70.6 & 76.0 & 20.8 & 59.3 & 83.6 & 70.8 & 7.9 & 65.5 & 81.4 & 82.1 & 3.53 \\

      MASt3R + MVTracker (re-trained) & \checkmark & 54.8 & 72.3 & 81.1 & \underline{16.5} & 57.5 & 83.1 & 71.4 & 7.3 & 64.4 & 81.1 & 80.7 & 3.64 \\
      
      VisualSync + MVTracker (re-trained) & \checkmark & \underline{58.2} & \textbf{74.3} & \underline{83.4} & \textbf{15.8} & \underline{59.6} & 83.4 & \underline{76.6} & \underline{6.0} & 66.8 & 82.2 & \underline{82.4} & 3.33 \\

      \textbf{SyncTAP (Ours)}
      & \checkmark
      &
      \textbf{62.0} & \underline{73.6} & \textbf{90.2} & \textbf{15.8}
      &
      \textbf{67.7} & \textbf{86.5} & \textbf{85.4} & \textbf{4.4}
      &
      \textbf{74.4} & \textbf{85.3} & \textbf{89.6} & \textbf{2.95}
      \\

      \midrule

      \multicolumn{14}{l}{\textbf{\textit{All-view-overlap evaluation protocol}}} \\
      
      MVTracker~\citep{rajivc2025multi} &  & 55.7 & 67.8 & 81.4 & 20.7 & 67.4 & \underline{91.6} & 74.8 & \underline{4.3} & 74.3 & 82.9 & \underline{88.3} & 2.89 \\
      
      MASt3R~\citep{leroy2024grounding} + MVTracker~\citep{rajivc2025multi} & \checkmark & 59.2 & 69.9 & 85.5 & 19.9 & 66.7 & 90.9 & 74.9 & 4.5 & 73.7 & 82.7 & 85.8 & 3.05 \\
      
      VisualSync~\citep{liu2025visualsync} + MVTracker~\citep{rajivc2025multi} & \checkmark & 62.0 & 71.9 & 87.3 & 19.2 & 68.0 & 88.3 & 77.6 & 5.1 & \underline{75.1} & \underline{83.9} & \underline{88.3} & \underline{2.79} \\
      
      MVTracker (re-trained) &  & 57.4 & 69.4 & 83.6 & 19.6 & 73.4 & 90.3 & 82.9 & 4.5 & 71.2 & 81.6 & 88.0 & 3.27 \\
      
      MASt3R + MVTracker (re-trained) & \checkmark & 61.0 & 71.9 & 86.7 & 16.4 & 72.7 & 90.5 & 82.1 & 4.4 & 70.9 & 81.1 & 87.9 & 3.59 \\
      
      VisualSync + MVTracker (re-trained) & \checkmark & \underline{64.6} & \underline{74.4} & \underline{88.8} & \underline{15.8} & \underline{76.4} & 90.6 & \underline{86.0} & \underline{4.3} & 72.5 & 82.4 & \underline{88.3} & 3.14 \\
      
      \textbf{SyncTAP (Ours)} & \textbf{\checkmark} & \textbf{67.9} & \textbf{76.9} & \textbf{91.9} & \textbf{12.1} & \textbf{79.2} & \textbf{91.8} & \textbf{88.3} & \textbf{3.9} & \textbf{79.3} & \textbf{85.8} & \textbf{93.7} & \textbf{2.72} \\

      \bottomrule
    \end{tabular}
  }
\end{table}

\subsection{Quantitative evaluation} Table~\ref{tab:sync} shows the performance comparison for multi-view synchronization. As shown, our SyncTAP outperforms the recent SOTA visual synchronization methods in all the metrics for all the dataset \textit{by significantly large margins}. While VisualSync \citep{liu2025visualsync} finds frame-level time offsets as pre-processing relying on external foundation models, our SyncTAP itself estimates sub-frame time offsets via our EpiInit, EpiRef, and STCV attention module. Table~\ref{tab:tracking_3d} and~\ref{tab:tracking_2d}(in Appendix~\ref{sec:ablations}) tabulate the 3D and 2D tracking performance results, respectively. As shown, our SyncTAP outperforms existing SOTA multi-view 3D/2D trackers robustly under unsynchronized videos.

\subsection{Qualitative evaluation}

\begin{figure}[ht]
\begin{center}
\includegraphics[width=1.0\linewidth]{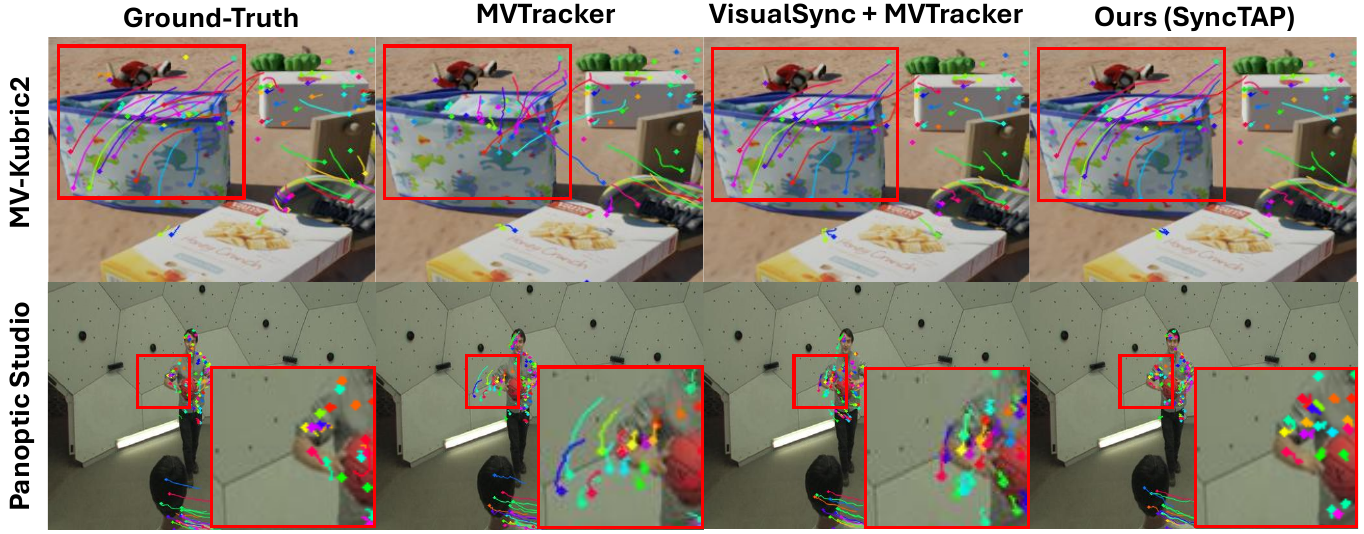}
\end{center}
\caption{\textbf{Qualitative comparison of multi-view 3D point tracking for unsynchronized videos.} We visualize 3D trajectories by projecting them onto a novel viewpoint unseen in 4-view inference inputs. Our SyncTAP robustly estimates high-fidelity 3D trajectories for highly dynamic objects (1st row) and yields no ghosting artifacts of floating 3D trajectories (2nd row).}
\label{fig:qualitative_3dtracking}
\end{figure}

\begin{figure}[ht]
\begin{center}
\includegraphics[width=0.88\linewidth]{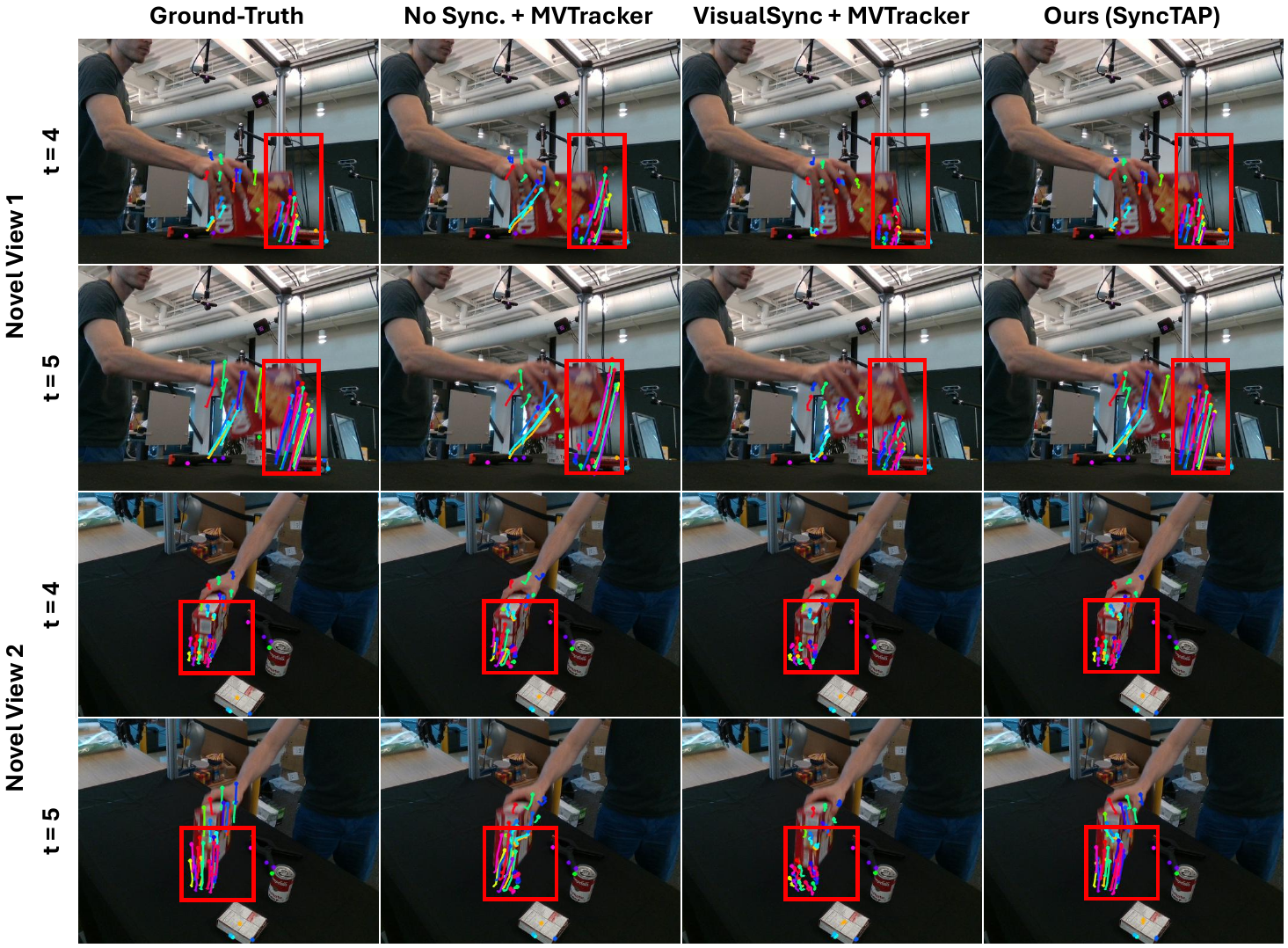}
\end{center}
\caption{\textbf{Multi-view 3D point tracking for unsynchronized videos on the DexYCB dataset.} We visualize 3D trajectories by projecting them onto novel viewpoints unseen in 4-view inference inputs. Our SyncTAP robustly estimates 3D trajectories for highly dynamic object.}
\label{fig:qualitative_dexycb}
\end{figure}

Fig.~\ref{fig:qualitative_3dtracking} shows 3D trajectory projections onto a novel viewpoint on MV-Kubric2 and Panoptic Studio datasets, where high-fidelity projections demonstrate strong multi-view consistency. MVTracker without synchronization degrades; (i) for highly dynamic objects (e.g., falling blue basket in the 1st row), small time offsets cause larger spatial discrepancies, which leads to 3D tracking failure by aggregating spatially inconsistent 2D features; and (ii) ghosting artifacts occur (e.g., floating trajectories in the 2nd row) since 2D features from different timestamps hallucinate the presence of an object in empty regions and 3D trajectory estimation is disrupted by the contaminated 2D features. `VisualSync + MVTracker' also suffers from inaccurate offsets due to external preprocessing and frame-level synchronization. In contrast, our SyncTAP accurately estimates sub-frame time offsets and high-fidelity 3D trajectories even for highly dynamic objects without ghosting artifacts.

Fig.~\ref{fig:qualitative_dexycb} shows a qualitative evaluation of the projected 3D trajectories onto a novel viewpoint on the DexYCB dataset by providing two frames for each of two novel viewpoints. For single baseline of MVTracker without synchronization, 3D points on the cracker box starts to move earlier since the 2D features from future frames of another view interfered due to temporal misalignments. Also, for cascaded baseline of VisualSync and MVTracker, it fails to track highly dynamic object, such as the cracker box, since time offset is not correctly estimated. In contrast, our SyncTAP successfully estimates 3D trajectories even for highly dynamic objects without inter-frame interference.

\subsection{Ablation Studies and Analysis}

\begin{figure}[ht]
\begin{center}
\includegraphics[width=1.0\linewidth]{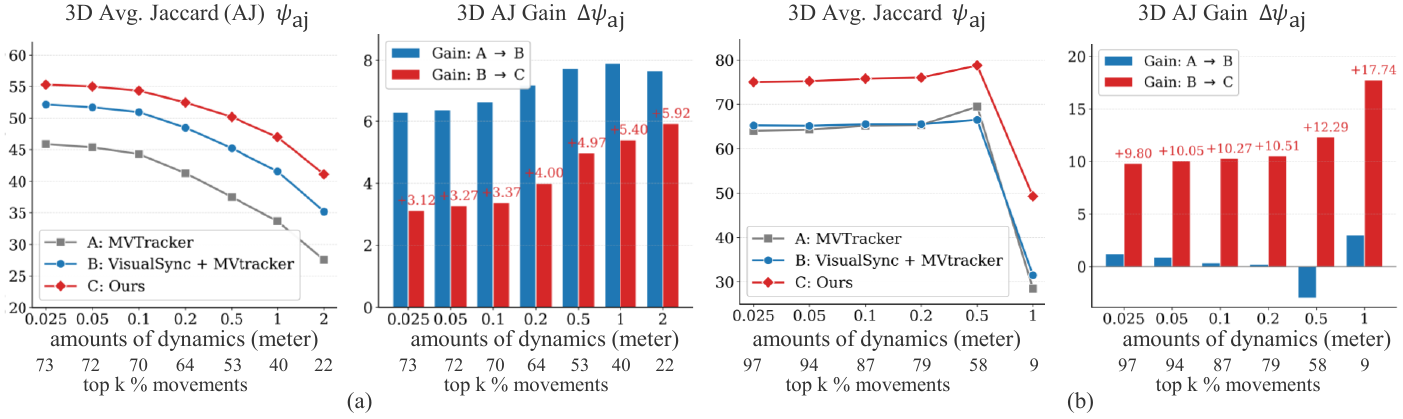}
\end{center}
\caption{\textbf{3D tracking performance in average jaccard ($\psi_{\text{aj}}$) for dynamic 3D trajectories.} $\psi_{\text{aj}}$ performance solely on dynamic trajectories is measured for various amounts of trajectory movements for (a) MV-Kubric2 and (b) Panoptic Studio datasets.}
\label{fig:dyn_thres_graph}
\end{figure}

\textbf{Importance of synchronization especially on dynamic trajectories.} Fig.~\ref{fig:dyn_thres_graph} shows the 3D tracking performance ($\psi_{\text{aj}}$) on only dynamic 3D trajectories across various motion thresholds. Our method becomes much more effective for highly dynamic cases than VisualSync since our approach achieves precise sub-frame synchronization. Importantly, fast-moving objects are highly vulnerable to synchronization errors since even a slight temporal misalignment leads to severe 3D spatial deviations.

\begin{table}[ht]
  \centering
  
  \caption{
    \textbf{Ablation of pipeline components on MV-Kubric2 dataset.}
  }
  \label{tab:ablation_component}
  \vspace{0.5\baselineskip}
  \setlength{\tabcolsep}{3pt}
  \resizebox{\linewidth}{!}{%
    \begin{tabular}{l c c c c *{4}{c} *{5}{c}}
      \toprule
      \multirow{2}{*}{\textbf{Method}} 
      & \multicolumn{4}{c}{\textbf{Modules}} 
      & \multicolumn{4}{c}{\textbf{3D Tracking}} 
      & \multicolumn{5}{c}{\textbf{Synchronization}} \\
      \cmidrule(lr){2-5} \cmidrule(lr){6-9} \cmidrule(lr){10-14}
      & EpiInit & EpiRef & CVTAL & U3DAL 
        & 3D $\psi_{\text{aj}}$ $\uparrow$ & 3D $\psi_{\text{pa}}$ $\uparrow$ & 3D $\psi_{\text{oa}}$ $\uparrow$ & 3D $\delta_{\text{mte}}$ $\downarrow$ 
        & $\delta_{\text{mean}}$ $\downarrow$ & $\delta_{\text{median}}$ $\downarrow$ & $\delta_{\text{std}}$ $\downarrow$ & $\text{A}@100$ $\uparrow$ & $\text{A}@500$ $\uparrow$ \\
      \midrule
      \textbf{(i)} Baseline (MV-TAP + MVTracker)          & & & &             
        & 55.7 & 67.8 & 81.4 & 20.7 
        & 351.1 & 325.3 & 188.7 & 9.9 & 39.3 \\
      \textbf{(ii)} (i)\,+\,EpiInit         & \checkmark & & &  
        & 63.9 & 73.6 & 87.8 & 16.2 
        & 25.5 & 20.1 & 16.9 & 77.4 & 94.8 \\
      \textbf{(iii)} (i)\,+\,EpiRef          & & \checkmark & &  
        & 61.9 & 72.8 & 87.4 & 15.2 
        & 93.8 & 79.0 & 62.9 & 46.6 & 81.2 \\
      \textbf{(iv)} (iii)\,+\,EpiInit         & \checkmark & \checkmark & & 
        & 65.1 & 75.3 & 88.8 & 14.5 
        & 31.6 & 27.7 & 18.4 & 72.4 & 93.9 \\
      \textbf{(v)} (iv)\,+\,CVTAL           & \checkmark & \checkmark & \checkmark & 
        & 66.4 & 76.1 & 89.7 & 13.3
        & 30.7 & 28.3 & 17.6 & 73.3 & 94.4 \\
      \textbf{(vi)} (v)\,+\,U3DAL \textbf{(SyncTAP (Ours, Full))} 
        & \checkmark & \checkmark & \checkmark & \checkmark 
        & 67.9 & 76.9 & 91.9 & 12.1 
        & 30.2 & 25.4 & 18.2 & 73.3 & 94.1 \\
      \bottomrule
    \end{tabular}
  }

  \vspace{\baselineskip}

  \caption{
    \textbf{Robustness for varying time offset amounts $\sigma_\tau$ on MV-Kubric2 dataset.} 
  }
  \label{tab:offsetstd}
  \vspace{0.5\baselineskip}
  \setlength{\tabcolsep}{3.5pt}
  \resizebox{0.7\linewidth}{!}{%
    \begin{tabular}{c *{4}{c} *{5}{c}}
      \toprule
      \multirow{2}{*}{$\sigma_\tau$ (frames)}
      & \multicolumn{4}{c}{\textbf{Tracking}}
      & \multicolumn{5}{c}{\textbf{Synchronization}} \\
      \cmidrule(lr){2-5} \cmidrule(lr){6-10}
        & 3D $\psi_{\text{aj}}$ $\uparrow$ & 3D $\psi_{\text{pa}}$ $\uparrow$ & 3D $\psi_{\text{oa}}$ $\uparrow$ & $\delta_{\text{mte}}$ $\downarrow$
        & $\delta_{\text{mean}}$ $\downarrow$ & $\delta_{\text{median}}$ $\downarrow$ & $\delta_{\text{std}}$ $\downarrow$
        & $\text{A}@100$ $\uparrow$ & $\text{A}@500$ $\uparrow$ \\
      \midrule
      0 (Sync.) & \textbf{69.8} & \textbf{79.4} & \textbf{92.7} & \textbf{10.5}  & \textbf{16.9}          & \textbf{16.2}          & \textbf{6.5} & \textbf{85.7} & \textbf{97.1} \\
      2         & \underline{65.7}          & \underline{77.0}          & \underline{90.6}          & \underline{12.1}          & \underline{21.1} & \underline{18.9} & \underline{10.9}          & \underline{81.4}          & \underline{96.1}          \\
      5         & 62.0          & 73.6          & 90.2          & 15.8          & 30.2          & 25.4          & 18.2          & 73.3          & 94.1          \\
      10        & 58.4          & 70.8          & 89.7          & 18.2          & 53.9          & 37.2          & 44.4          & 64.1          & 89.6          \\
      15        & 57.4          & 69.9          & 89.3          & 20.2          & 72.0          & 54.4          & 54.2          & 58.7          & 87.1          \\
      \bottomrule
    \end{tabular}
  }

  \vspace{\baselineskip}

  \caption{
    \textbf{Robustness for sub-frame time offsets on MV-Kubric2 and Panoptic Studio datasets.}
  }
  \label{tab:subframe}
  \vspace{0.5\baselineskip}
  \setlength{\tabcolsep}{3pt}
  \resizebox{\linewidth}{!}{%
    \begin{tabular}{l *{5}{c} *{5}{c} *{5}{c}}
      \toprule
      \multirow{2}{*}{Method}
        & \multicolumn{5}{c}{$S=1\enspace (\text{orig. fps})$}
        & \multicolumn{5}{c}{$S=2\enspace (\text{orig. fps / 2})$}
        & \multicolumn{5}{c}{$S=3\enspace (\text{orig. fps / 3})$} \\
      \cmidrule(lr){2-6} \cmidrule(lr){7-11} \cmidrule(lr){12-16}
        & $\delta_{\text{mean}}$ $\downarrow$ & $\delta_{\text{median}}$ $\downarrow$ & $\delta_{\text{std}}$ $\downarrow$ & $\text{A}@100$ $\uparrow$ & $\text{A}@500$ $\uparrow$
        & $\delta_{\text{mean}}$ $\downarrow$ & $\delta_{\text{median}}$ $\downarrow$ & $\delta_{\text{std}}$ $\downarrow$ & $\text{A}@100$ $\uparrow$ & $\text{A}@500$ $\uparrow$
        & $\delta_{\text{mean}}$ $\downarrow$ & $\delta_{\text{median}}$ $\downarrow$ & $\delta_{\text{std}}$ $\downarrow$ & $\text{A}@100$ $\uparrow$ & $\text{A}@500$ $\uparrow$ \\
      \midrule
      \multicolumn{16}{l}{\textit{MV-Kubric2}} \\
      \midrule
      No Sync
        & 351.1         & 325.3         & 188.7         & 9.9           & 39.3
        & 351.1         & 325.3         & 188.7         & 9.9           & 39.3
        & 351.1         & 325.3         & 188.7         & 9.9           & 39.3          \\
      MASt3R~\citep{leroy2024grounding}
        & 157.0         & 147.6         & 79.2 & 40.0          & 74.7
        & 336.3         & 298.2         & 164.3         & 14.6          & 46.7
        & 300.9         & 249.0         & 184.8         & 17.5           & 53.6          \\
      VisualSync~\citep{liu2025visualsync}
        & \underline{94.4} & \underline{73.3} & \underline{71.7} & \underline{56.9} & \underline{85.0}
        & \underline{134.2} & \underline{101.4} & \underline{101.3} & \underline{37.7} & \underline{78.1}
        & \underline{258.7} & \underline{215.9} & \underline{141.6} & \underline{19.3} & \underline{57.4} \\
      \textbf{SyncTAP (Ours)}
        & \textbf{30.2} & \textbf{25.4} & \textbf{18.2} & \textbf{73.3} & \textbf{94.1}
        & \textbf{53.8} & \textbf{40.0} & \textbf{36.7} & \textbf{55.5} & \textbf{89.2}
        & \textbf{83.3} & \textbf{77.3} & \textbf{48.9} & \textbf{40.5} & \textbf{83.6} \\
      \midrule
      \multicolumn{16}{l}{\textit{Panoptic Studio}} \\
      \midrule
      No Sync
        & 361.1         & 355.6         & 163.6         & 8.3           & 33.4
        & \underline{361.1} & \underline{355.6} & \underline{163.6} & 8.3 & 33.4
        & \underline{361.1} & 355.6 & \underline{163.6} & \underline{8.3} & \underline{33.4} \\
      MASt3R~\citep{leroy2024grounding}
        & 479.6         & 511.1         & 209.7         & 14.4          & 42.0
        & 627.8         & 600.0         & 210.8         & 4.6           & 29.4
        & 498.1        & 494.4        & 267.1         & 3.7           & 22.4          \\
      VisualSync~\citep{liu2025visualsync}
        & \underline{168.5} & \underline{166.7} & \underline{89.2} & \underline{31.5} & \underline{67.8}
        & 609.3         & 527.8         & 222.9         & \underline{29.2} & \underline{49.5}
        & 468.5         & \underline{338.9} & 257.2         & 5.6           & 33.4 \\
      \textbf{SyncTAP (Ours)}
        & \textbf{29.4} & \textbf{27.5} & \textbf{18.3} & \textbf{70.9} & \textbf{94.0}
        & \textbf{21.2} & \textbf{14.8} & \textbf{11.4} & \textbf{80.0} & \textbf{96.0}
        & \textbf{20.8} & \textbf{20.7} & \textbf{11.2} & \textbf{79.9} & \textbf{96.0} \\
      \bottomrule
    \end{tabular}
  }

\end{table}

\textbf{Ablation of pipeline components.} Table~\ref{tab:ablation_component} shows progressive 3D tracking improvements when each component is added. Meanwhile, (iii) adding EpiRef reduces $\delta_{\text{mean}}$ by 73.3\%, showing network learns synchronization from epipolar constraints. (iv) Adding EpiInit reduces $\delta_{\text{mean}}$ by 66.3\%, showing epipolar constraints with TSA provide accurate offset initialization. (v) Adding CVTAL shows mutual benefits of tracking and synchronization under temporal tolerance. (vi) Adding U3DAL improves only 3D tracking without affecting synchronization since it updates 3D stream in unidirectional way. On MV-Kubric2, (ii) EpiInit alone already achieves sub-frame synchronization accuracy as well as the last 3 rows, but there are also cases where learning-based refinement further corrects the residual error such as Panoptic dataset in Appendix~\ref{sec:revision_epiref}. The necessity of EpiInit, EpiRef, and mutual alternating refinement is explored in Appendix~\ref{sec:revision_noinit},~\ref{sec:revision_epiref}, and~\ref{sec:revision_alternating}, respectively.

\textbf{Robustness for varying time offset amounts.} Table~\ref{tab:offsetstd} compares 3D tracking and synchronization performance across various time offset standard deviations $\sigma_\tau$. Our SyncTAP is trained only with $\sigma_\tau=5$, but robustly achieves sub-frame synchronization for varying $\sigma_\tau$, maintaining $\delta_{\text{mean}} \le 72\textit{ms}$ ($<1$ frames) on 12 fps MV-Kubric2. Smaller $\sigma_\tau$ improves 3D tracking since more temporal overlap across views contains richer multi-view context. Our SyncTAP also correctly estimates $\tau_{v}^{M} \approx 0$ even for perfectly synchronized videos($\sigma_\tau=0$), ensuring robust tracking for both synchronized and unsynchronized multi-view videos. The baseline performances for various $\sigma_\tau$ are in Appendix~\ref{sec:offsetstd_baselines}.

\textbf{Sub-frame vs. Frame-level time offset estimation.} Table~\ref{tab:subframe} compares synchronization performance in sub-frame time offset scenarios for low-fps input videos. We downsample input frames with stride $S \in \{2,3\}$ so that a 1-frame offset sampled at the original frame rate effectively becomes a $0.33$-frame offset at $S=3$. VisualSync degrades severely when $S>1$ due to its frame-level alignment. In contrast, our SyncTAP captures sub-frame time offsets, demonstrating its applicability for real-world videos where temporal misalignments occur in a continuous physical time axis.
\section{Conclusion}
\label{sec:conclusion}

Our SyncTAP is a novel unified framework that deals with the challenging problem of multi-view 3D point tracking under unsynchronized multi-view videos. Our approach analytically initializes sub-frame time offsets via EpiInit, and iteratively refines both time offsets and 2D/3D trajectories via EpiRef and STCV attention. Extensive experiments demonstrate that our method achieves remarkable sub-frame synchronization and tracking accuracy, outperforming baselines by a large margin.

\newpage
\subsection*{AI use statement}

In this work, we used generative AI tools to polish writing such as grammar check and sentence completion. We have not used generative AI tools for other tasks including research ideas, synthetic dataset generation, experiments, and analysis. We take responsibility for the final content of our work.

\subsection*{Reproducibility statement}

We show the reproducibility of our work in various ways. In Sec.~\ref{sec:experiments} and Appendix~\ref{sec:dataset_metrics_baselines}, we provide detailed explanations for reproducibility, including dataset descriptions, evaluation metric descriptions, and implementation details for training and evaluation. Specifically, for datasets, we utilized several public evaluation datasets, and our synthetic training dataset was also constructed by the public synthetic data generation pipeline, where we also explain how we generate the synthetic dataset MV-Kubric2 and what the dataset consists of in Sec.~\ref{sec:experiments} and Appendix~\ref{sec:dataset}. In Appendix~\ref{sec:equations_algorithm}, we show the derivation of equations and the pseudo-code of convergence algorithm used in our work. Beyond the explanation, we plan to release the code of our method and the MV-Kubric2 dataset with its generation pipeline after acceptance for other researchers to reproduce our experiments. As mentioned in Appendix~\ref{sec:implementation}, we fix the evaluation protocol, such as the number of views and queries, and its random seed across methods to ensure reproducibility and fair comparison. Furthermore, in Appendix~\ref{sec:random_seed}, we provide multiple random seed statistics on the synchronization performance and the 3D tracking performance to prove the robustness of our method and to provide confidence intervals for the reproducibility by other researchers.

\subsubsection*{Acknowledgments}

This work was supported by Institute of Information \& communications Technology Planning \& Evaluation (IITP) grant funded by the Korean Government [Ministry of Science and ICT (Information and Communications Technology)] (Project Number: RS-2022-00144444, Project Title: Deep Learning Based Visual Representational Learning and Rendering of Static and Dynamic Scenes) and IITP (AI Computing Support Project for R\&D) grant funded by the Korea government(MSIT) (Project Number: RS-2026-25505492, Project Title: High-Performance Research AI Computing Infrastructure Support at the 2 PFLOPS Scale).

\bibliography{iclr2027_conference}
\bibliographystyle{iclr2027_conference}

\newpage
\appendix
\appendix
\section*{Appendix}
\label{sec:appendix}
In this appendix, we first introduce the full mathematical derivations for our EpiInit method along with the pseudo-code and experiments for our EpiInit convergence algorithm in Sec.~\ref{sec:equations_algorithm}. We explain training loss functions in Sec.~\ref{sec:loss_equation}. Then, we provide detailed descriptions of experiment settings: datasets, evaluation metrics, implementation details, and baselines in Sec.~\ref{sec:dataset_metrics_baselines}. Furthermore, we demonstrate quantitative ablation studies to compare our model's performance in Sec.~\ref{sec:ablations}, and present qualitative results in Sec.~\ref{sec:qualitative}. Finally, we address the limitations of our approach in Sec.~\ref{sec:limitation}.

\section{Equation Derivation and Algorithm}
\label{sec:equations_algorithm}

\subsection{Mathematical Derivation of Equations in EpiInit}
While our Sampson (epipolar constraint) formulation can theoretically support moving cameras, in this work, we focus on a multi-view stationary camera setup of a dynamic scene to align with the standard configuration of widely used multi-view 2D/3D tracking benchmark.

\textbf{Pairwise-fitting via Epipolar constraint and Taylor Series Approximation (TSA).} 
\label{sec:epitaylor}
In Pairwise-fitting step of Sec.~\ref{sec:pairwisefitting}, for valid pairs of visible and dynamic 2D trajectory points $\{(\mathbf{x}_i^{n,t}, \mathbf{x}_j^{n,t})\}_{n=1,t=1}^{N, T}$ between view $i$ and $j$, we apply the 2nd-order Taylor series approximation to the epipolar constraint as:
\begin{equation}
\label{eq:appendixeq1}
    \left( \mathbf{x}_j^{n,t} + \mathbf{v}_j^{n,t}\,T_{ij}^{n,t} + \tfrac{1}{2}\,\mathbf{a}_j^{n,t}\,(T_{ij}^{n,t})^{2}\right)^{\!\top} \mathbf{F}_{ij}\, \mathbf{x}_i^{n,t} \approx 0.
\end{equation}
Then, we organize Eq.~\ref{eq:appendixeq1} as:
\begin{equation}
\label{eq:appendixeq2}
    A\,(T_{ij}^{n,t})^{2} + B\,T_{ij}^{n,t} + C \;=\; 0, \quad \text{where}\quad A = \tfrac{1}{2}\,a_j^{\!\top} F_{ij}\,x_i,\quad B = v_j^{\!\top} F_{ij}\,x_i,\quad C = x_j^{\!\top} F_{ij}\,x_i.
\end{equation}
The solution of Eq.~\ref{eq:appendixeq2} obtained by the naive closed-form root $T_{ij}^{n,t} = (-B \pm \sqrt{B^{2}-4AC})/(2A)$ is unstable when a dynamic point moves steadily ($a_j \approx 0$ makes $A \approx 0$). We instead use the conjugate form as:
\begin{equation}
    T_{ij}^{n,t} \;=\; \frac{-2C}{B \,+\, \operatorname{sign}(B)\sqrt{B^{2}-4AC}}.
\end{equation}
and fall back to the 1st-order TSA estimate $T_{ij}^{n,t} = -C/B$ if $B^{2}-4AC < 0$ due to tracker noise. 

\textbf{Global-fitting via Laplacian Solver.} 
\label{sec:laplaciansolver}
In Global-fitting step of Sec.~\ref{sec:globalfitting}, given view-pairwise time offsets $\{T_{ij}\}$ and nonnegative confidences $\{ W_{ij} \}$, we obtain the initial \textit{per-view} time offsets $\{ \Delta \tau_{v}^0 \}_{v=1}^{V}$ by minimizing a weighted energy function for all view pairs as:

\begin{equation}
\label{eq:appendixeq3}
    E(\{ \Delta \tau_{v}^0 \}_{v=1}^{V}) \;=\; \sum\nolimits_{j=1}^{V} \sum\nolimits_{i\ne j} W_{ij}\,\bigl(\Delta\tau_i^0 - \Delta\tau_j^0 -  T_{ij}\bigr)^{2},
\end{equation}
If we aggregate equations $\partial E(\{ \Delta \tau_{v}^0 \}_{v=1}^{V}) / \partial \Delta\tau_v^0 = 0$ for $v=1, ..., V$ to find the optimal $\{ \Delta \tau_{v}^0 \}_{v=1}^{V}$ which minimizes $E(\{ \Delta \tau_{v}^0 \}_{v=1}^{V})$, we can formulate matrix equation as:
\begin{equation}
\begin{split}
    \underbrace{
        \sum_{m\ne k}(W_{km}+W_{mk})
    }_{L_{kk}}
    \Delta\tau_k^0
    \;+\;
    \sum_{m\ne k}
    \underbrace{
        \bigl[-(W_{km}+W_{mk})\bigr]
    }_{L_{km}}
    \Delta\tau_m^0
    \\
    =
    \underbrace{
        \sum_{m\ne k}
        \bigl(W_{km}T_{km}-W_{mk}T_{mk}\bigr)
    }_{b_k}.
\end{split}
\end{equation}
That is,
\begin{equation}
\label{eq:appendixeq4}
    \mathbf{L} \mathbf{\Delta \tau} = \mathbf{b},
\end{equation}
where $\mathbf{L} \in \mathbb{R}^{V \times V}$ is the symmetric Graph Laplacian whose edge weights are pairwise confidence $W_{ij}+W_{ji}$. Because the energy is quadratic in $\Delta \tau_v^0$ where $2\mathbf{L}$ is the Hessian of $E(\{ \Delta \tau_{v}^0 \}_{v=1}^{V})$, we can obtain a closed-form solution of the system in Eq.~\ref{eq:appendixeq4} without exhaustive grid search. Note that, since a global time shift of all views with the same amount is not observable from pairwise differences, $\mathbf{L}$ itself has an one-dimensional null space. We resolve this ambiguity by applying Tikhonov regularization and shifting the estimated per-view time offsets such that the first view (Camera 1) is set as the reference view with $\Delta \tau_1^0 = 0$. Let us call 'a group' as a set of views linked by edges, directly or through other views. When the view graph has disconnected edges, the graph Laplacian has one more null direction for each connected group of which views have no path to the reference camera since a common shift within each group is also unobservable. Its null space is one-dimensional only for a connected view graph, and the approach for handling disconnected edges in the view graph is described in Appendix~\ref{sec:revision_connectivity}.

\subsection{Experiments on EpiInit Iteration and Convergence Algorithm}
\label{sec:epiinititer}

To prevent unnecessary computation while ensuring optimal initialization, our EpiInit stage iterates the Pairwise-fitting and the Global-fitting steps until the residuals of time offsets converge with one of the three criteria: (a) if the average change in time offsets is small at the beginning for early stopping for synchronized inputs, (b) if the average change in time offsets is kept small for several times, or (c) if the average change in time offsets is small and descends over the previous estimates. The detailed pseudocode is provided in Algorithm~\ref{alg:epiinit-converge}.

\begin{algorithm}[ht]
\caption{Iterative EpiInit with Robust Convergence}
\label{alg:epiinit-converge}
\textbf{Input:} visible, dynamic 2D trajectory point pairs $\{(\mathbf{x}_i^{n,t}, \mathbf{x}_j^{n,t})\}_{n=1,t=1}^{N, T}$, \\ 
\hphantom{\textbf{Input:}} fundamental matrices $\{F_{ij}\}$, \\
\hphantom{\textbf{Input:}} maximum iteration $N_{\max}$, time offset change thresholds $\epsilon_{\text{abs}}, \epsilon_{\text{first}}$, \\
\hphantom{\textbf{Input:}} descent ratio $\rho \in (0,1)$, persistence count threshold $K_{\text{cons}}$ \\
\textbf{Output:} Initialized per-view time offsets $\{\tau_v^0\}$ \\
\hphantom{\textbf{Output:}} The number of EpiInit iterations $r$
\begin{algorithmic}[1]
\STATE $\tau_{v}^{0, (0)} \gets 0$ for all $v \in \{1,\dots,V\}$ \hfill\COMMENT{$\tau_{v}^{0, (r)}$: time offset of view $v$ at $r$-th EpiInit iteration}
\STATE $r \gets 0$, \; $c \gets 0$, \; $\bar{\delta}_{\text{prev}} \gets \texttt{None}$
\WHILE{$r < N_{\max}$}
    \STATE $r \gets r + 1$
    \STATE $\{T_{ij}\} \gets \textbf{Pairwise-fitting}\bigl(\{(\mathbf{x}_i^{n,t}, \mathbf{x}_j^{n,t})\}, \{F_{ij}\}, \{\tau_{v}^{0, (r-1)}\}\bigr)$
    \STATE $\{\Delta \tau_{v}^{0, (r)}\} \gets \textbf{Global-fitting}\bigl(\{T_{ij}\}\bigr)$
    \STATE $\tau_{v}^{0, (r)} \gets \tau_{v}^{0, (r-1)} + \Delta \tau_{v}^{0, (r)}$ for all $v$
    \STATE $\bar{\delta} \gets \tfrac{1}{V}\sum_{v} |\Delta \tau_{v}^{0, (r)}|$
    \IF{$r \geq 2$}
        \STATE $\texttt{small} \gets \bigl(\bar{\delta} < \epsilon_{\text{abs}}\bigr)$
        \STATE $\texttt{descend} \gets \bigl(\bar{\delta}_{\text{prev}} \neq \texttt{None}\bigr) \land \bigl(\bar{\delta} < \rho \cdot \bar{\delta}_{\text{prev}}\bigr)$
        \STATE $c \gets c + 1$ \textbf{if} \texttt{small} \textbf{else} $0$
        \STATE $\mathcal{C}_a \gets (r = 2) \land (\bar{\delta} < \epsilon_{\text{first}})$ \hfill\COMMENT{(a) already sync.}
        \STATE $\mathcal{C}_b \gets (c \geq K_{\text{cons}})$ \hfill\COMMENT{(b) keep stably small $\bar{\delta}$}
        \STATE $\mathcal{C}_c \gets \texttt{small} \land \texttt{descend}$ \hfill\COMMENT{(c) small $\bar{\delta}$ \& descending $\bar{\delta}$}
        \IF{$\mathcal{C}_a \lor \mathcal{C}_b \lor \mathcal{C}_c$}
            \STATE \textbf{break}
        \ENDIF
    \ENDIF
    \STATE $\bar{\delta}_{\text{prev}} \gets \bar{\delta}$
\ENDWHILE
\STATE \textbf{return} (i) $\{\tau_{v}^{0, (r)}\}$ as $\{\tau_v^0\}$ and (ii) $r$
\end{algorithmic}
\end{algorithm}

Tables~\ref{tab:num_iters_kubric} and ~\ref{tab:num_iters_panoptic} show the effect of the number of iterative steps ($N_{\text{iter}}$) of Pairwise-fitting step and Global-fitting step in our EpiInit and validate our convergence-based stopping criteria by comparing the 3D tracking and synchronization performance among the cases of fixed iteration ($N_{\text{iter}} \in \{1..5\}$) and our adaptive convergence algorithm. 

\textbf{Early saturation on MV-Kubric2 dataset with $\sigma_\tau=5$.} Table~\ref{tab:num_iters_kubric} compares 3D tracking and synchronization performance over the number of iterations of our EpiInit on our MV-Kubric2 dataset. Both tracking and synchronization performance improve when we iterate EpiInit more, and nearly saturate at $N_{\text{iter}}=4 \sim 5$. Our convergence-based experiment repeats EpiInit for $N_{\text{iter}} \sim 4.2$ iterations on average, which proves that the adaptive stopping criteria in Algorithm~\ref{alg:epiinit-converge} correctly identifies the saturation of performance and saves unnecessary computation.

\textbf{More iterations on CMU Panoptic Studio dataset with $\sigma_\tau=12.5$.} Table~\ref{tab:num_iters_panoptic} compares 3D tracking and synchronization performance over the number of EpiInit iterations on CMU Panoptic Studio dataset. To simulate the same synchronization error in physical time axis in the unit of [ms], we sampled ground truth time offsets from higher standard deviation $\sigma_\tau$ in the unit of [frame] for higher fps input videos. For harder cases with these larger ground-truth time offsets, we need to iterate more to obtain satisfiable performance. That is, a fixed iteration strategy has a bottleneck in performance since it cannot deal with diverse $\sigma_\tau$, and needs a manual hyperparameter decision for each scene to obtain accurate performance. In contrast, our convergence-based strategy repeats EpiInit for $N_{\text{iter}} \sim 6.5$ iterations on average and it proves that the stopping criterion also works well on higher fps input videos. 

These results validate our adaptive convergence algorithm across diverse difficulties. It saves computation by early stopping on the datasets of small $\sigma_\tau$, and it repeats more iterations to achieve high performance on the challenging datasets of big $\sigma_\tau$.

\begin{table}[t]
  \caption{
    \textbf{Ablation studies across the number of EpiInit iterations on MV-Kubric2 dataset.}
  }
  \label{tab:num_iters_kubric}
  \begin{center}
  \setlength{\tabcolsep}{4pt}
  \resizebox{\linewidth}{!}{%
    \begin{tabular}{l *{4}{c} *{5}{c}}
      \toprule
      \multirow{2}{*}{Method}
      & \multicolumn{4}{c}{\textbf{3D Tracking}}
      & \multicolumn{5}{c}{\textbf{Synchronization}} \\
      \cmidrule(lr){2-5} \cmidrule(lr){6-10}
        & 3D $\psi_{\text{aj}}$ $\uparrow$ & 3D $\psi_{\text{pa}}$ $\uparrow$ & 3D $\psi_{\text{oa}}$ $\uparrow$ & $\delta_{\text{mte}}$ $\downarrow$
        & $\delta_{\text{mean}}$ $\downarrow$ & $\delta_{\text{median}}$ $\downarrow$ & $\delta_{\text{std}}$ $\downarrow$
        & $\text{A}@100$ $\uparrow$ & $\text{A}@500$ $\uparrow$ \\
      \midrule
      No Sync. + MVTracker~\citep{rajivc2025multi}            & 51.6 & 70.6 & 76.8 & 20.4 & 351.1 & 325.3 & 188.7 & 9.9  & 39.3 \\
      MASt3R~\citep{leroy2024grounding} + MVTracker~\citep{rajivc2025multi}             & 50.8 & 69.6 & 77.3 & 20.3 & 157.0 & 147.6 & 79.2  & 40.0 & 74.7 \\
      VisualSync~\citep{liu2025visualsync} + MVTracker~\citep{rajivc2025multi}         & 52.8 & 71.1 & 78.4 & 19.8 & 94.4 & 73.3 & 71.7 & 56.9 & 85.0 \\
      \midrule
      Ours ($N_{\text{iter}}=1$)        & 52.6 & 69.9 & 80.5 & 20.7 & 283.8 & 262.1 & 155.0 & 13.3 & 47.7 \\
      Ours ($N_{\text{iter}}=2$)        & 60.0 & 73.4 & 87.7 & 16.0 & 92.7  & 72.6  & 65.0  & 48.9 & 80.8 \\
      Ours ($N_{\text{iter}}=3$)        & 61.8 & \textbf{73.9} & 89.6 & \textbf{14.9} & 45.2 & 36.9 & 31.4 & 68.5 & 90.9 \\
      Ours ($N_{\text{iter}}=4$)        & 61.7 & 73.6 & 89.9 & 15.7 & 38.1 & 31.9 & 21.6 & 71.5 & 93.1 \\
      Ours ($N_{\text{iter}}=5$)        & \underline{62.0} & \underline{73.7} & \underline{90.2} & \underline{15.6} & \underline{33.0} & \underline{28.1} & \underline{18.3} & \textbf{73.6} & \underline{94.0} \\
      \textbf{Ours (with converge algorithm)}    & \textbf{62.0} & 73.6 & \textbf{90.2} & 15.8 & \textbf{30.2} & \textbf{25.4} & \textbf{18.2} & \underline{73.3} & \textbf{94.1} \\
      \bottomrule
    \end{tabular}
  }
  \end{center}
\end{table}
\begin{table}[t]
  \caption{
    \textbf{Ablation studies across the number of EpiInit iterations on CMU Panoptic Studio dataset.}
  }
  \label{tab:num_iters_panoptic}
  \begin{center}
  \setlength{\tabcolsep}{4pt}
  \resizebox{\linewidth}{!}{%
    \begin{tabular}{l *{4}{c} *{5}{c}}
      \toprule
      \multirow{2}{*}{Method}
      & \multicolumn{4}{c}{\textbf{3D Tracking}}
      & \multicolumn{5}{c}{\textbf{Synchronization}} \\
      \cmidrule(lr){2-5} \cmidrule(lr){6-10}
        & 3D $\psi_{\text{aj}}$ $\uparrow$ & 3D $\psi_{\text{pa}}$ $\uparrow$ & 3D $\psi_{\text{oa}}$ $\uparrow$ & $\delta_{\text{mte}}$ $\downarrow$
        & $\delta_{\text{mean}}$ $\downarrow$ & $\delta_{\text{median}}$ $\downarrow$ & $\delta_{\text{std}}$ $\downarrow$
        & $\text{A}@100$ $\uparrow$ & $\text{A}@500$ $\uparrow$ \\
      \midrule
      No Sync. + MVTracker~\citep{rajivc2025multi}            & 56.9 & 84.1 & 67.6 & 7.8 & 361.1 & 355.6 & 163.6 & 8.3  & 33.4 \\
      MASt3R~\citep{leroy2024grounding} + MVTracker~\citep{rajivc2025multi}             & 53.0 & 81.6 & 66.2 & 7.6 & 479.6 & 511.1 & 209.7 & 14.4 & 42.0 \\
      VisualSync~\citep{liu2025visualsync} + MVTracker~\citep{rajivc2025multi}         & 51.7 & 80.6 & 65.0 & 7.0 & 168.5 & 166.7 & 89.2  & 31.5 & 67.8 \\
      \midrule
      Ours ($N_{\text{iter}}=1$)        & 61.3 & 83.1 & 73.5 & 8.0 & 322.6 & 314.7 & 147.0 & 12.8  & 38.0 \\
      Ours ($N_{\text{iter}}=2$)        & 63.9 & \textbf{86.9} & 77.3 & 5.4 & 212.8 & 230.3 & 95.2 & 17.9 & 56.7 \\
      Ours ($N_{\text{iter}}=3$)        & 64.3 & 86.5 & 81.1 & 4.6 & 112.7 & 120.7 & \underline{31.8} & 36.3 & 76.4 \\
      Ours ($N_{\text{iter}}=4$)        & 65.0 & 85.9 & 82.6 & 4.6 & 83.9  & 72.9  & 35.9 & 51.7 & 81.8 \\
      Ours ($N_{\text{iter}}=5$)        & \underline{66.3} & \underline{86.8} & \underline{83.0} & \underline{4.4} & \underline{60.6} & \underline{65.5} & 42.6 & \underline{56.7} & \underline{87.9} \\
      \textbf{Ours (with converge algorithm)}    & \textbf{67.7} & 86.5 & \textbf{85.4} & \textbf{4.4} & \textbf{29.4} & \textbf{27.5} & \textbf{18.3} & \textbf{70.9} & \textbf{94.0} \\
      \bottomrule
    \end{tabular}
  }
  \end{center}
\end{table}

\section{Loss Functions}
\label{sec:loss_equation}

As explained in Sec.~\ref{sec:overview}, at each iteration $m$, the EpiRef module predicts the residual of time offsets $\Delta \tau_v^{(m+1)}$, and STCV modules predict the residuals of 2D trajectory coordinates $\Delta \mathbf{T}_{2D}^{(m+1)}$, 2D trajectory visibilities $\Delta \mathbf{V}_{2D}^{(m+1)}$, 2D trajectory confidence $\Delta \mathbf{C}_{2D}^{(m+1)}$, 3D trajectory coordinates $\Delta \mathbf{T}_{3D}^{(m+1)}$, and 3D trajectory features $\Delta \mathbf{f}_{3D}^{(m+1)}$.
And we iteratively update the estimates as follows:
\begin{equation}
\begin{aligned}
    \tau_v^{(m+1)} &= \tau_v^{(m)} + \Delta \tau_v^{(m+1)}, \\
    \mathbf{T}_{2D}^{(m+1)} &= \mathbf{T}_{2D}^{(m)} + \Delta \mathbf{T}_{2D}^{(m+1)}, \\
    \mathbf{V}_{2D}^{(m+1)} &= \mathbf{V}_{2D}^{(m)} + \Delta \mathbf{V}_{2D}^{(m+1)}, \\ \mathbf{C}_{2D}^{(m+1)} &= \mathbf{C}_{2D}^{(m)} + \Delta \mathbf{C}_{2D}^{(m+1)}, \\
    \mathbf{T}_{3D}^{(m+1)} &= \mathbf{T}_{3D}^{(m)} + \Delta \mathbf{T}_{3D}^{(m+1)}, \\
    \mathbf{f}_{3D}^{(m+1)} &= \mathbf{f}_{3D}^{(m)} + \Delta \mathbf{f}_{3D}^{(m+1)}, \\
\end{aligned}
\end{equation}
Then, at the final iteration $m=M-1$, $\mathbf{f}_{3D}^{(M)}$ is used to estimate 3D visibility $\mathbf{V}_{3D}^{(M)}=\sigma(W \mathbf{f}_{3D}^{(M)})$, where $\sigma(\cdot)$ is the sigmoid function and $W$ is a learned projection matrix.

As explained in Sec.~\ref{sec:loss}, the total loss of $j$-th sliding window is a weighted sum over all $M$ iterations with an exponential decay factor $\gamma$ as:
\begin{equation}
\mathcal{L}_{\text{total}}^{j} = \sum_{m=1}^{M} \gamma^{M-m} \Big(\lambda_{\text{coords}}^{\text{2D}} \mathcal{L}_{\text{coords}}^{\text{2D}} + \lambda_{\text{vis}}^{\text{2D}} \mathcal{L}_{\text{vis}}^{\text{2D}} + \lambda_{\text{conf}}^{\text{2D}} \mathcal{L}_{\text{conf}}^{\text{2D}} + \lambda_{\text{coords}}^{\text{3D}} \mathcal{L}_{\text{coords}}^{\text{3D}} + \lambda_{\text{vis}}^{\text{3D}} \mathcal{L}_{\text{vis}}^{\text{3D}} + \lambda_{\text{offset}}\mathcal{L}_{\text{offset}} \Big),
\end{equation}
where exponential decay factor $\gamma=0.8$ and loss weights $\lambda_{\text{coords}}^{\text{2D}}=0.02$, $\lambda_{\text{vis}}^{\text{2D}}=0.5$, $\lambda_{\text{conf}}^{\text{2D}}=1.0$, $\lambda_{\text{coords}}^{\text{3D}}=8.0$, $\lambda_{\text{vis}}^{\text{3D}}=1.0$, and $\lambda_{\text{offset}}=1.5$ are empirically found by hyperparameter search.

Then we sum up the total loss $\mathcal{L}_{\text{total}}^{j}$ of $j$-th sliding window over $J$ sliding windows to yield the final loss as:
$\mathcal{L}_{\text{final}} = \sum_{j=1}^{J} \mathcal{L}_{\text{total}}^{j}$.

To optimize both 2D trajectory regression and occlusion prediction at $m$-th iteration, we construct the losses as the same with MV-TAP~\citep{koo2026mv}:
\begin{equation}
\begin{aligned}
    \mathcal{L}_{\text{coords}}^{\text{2D}}(\mathbf{T}_{2D}^{(m)}, \mathbf{T}_{2D}^{*}) = \ell_{\text{Huber}}\big(\mathbf{T}_{2D}^{(m)}, \mathbf{T}_{2D}^{*}\big)  , \\
    \mathcal{L}_{\text{vis}}^{\text{2D}}(\mathbf{V}_{2D}^{(m)}, \mathbf{V}_{2D}^{*}) = \ell_{\text{balanced-BCE}}\big(\mathbf{V}_{2D}^{(m)}, \mathbf{V}_{2D}^{*}\big)  , \\
    \mathcal{L}_{\text{conf}}^{\text{2D}}(\mathbf{C}_{2D}^{(m)}, \mathbf{C}_{2D}^{*}) = \ell_{\text{BCE}}\big(\mathbf{C}_{2D}^{(m)}, \mathbf{C}_{2D}^{*}\big)  ,
\end{aligned}
\end{equation}
where
$\mathbf{T}_{2D}^{*}$ is the GT 2D trajectory coordinates, $\mathbf{V}_{2D}^{*}$ is the binary GT 2D visibility, $\mathbf{C}_{2D}^{*}=\mathbb{I}\left(\|\mathbf{T}_{2D}^{(m)} - \mathbf{T}_{2D}^{*}\|_2 < \tau\right)$ is the binary GT 2D confidence of whether $m$-th predicted 2D trajectory coordinates are sufficiently close to the GT 2D trajectory coordinates within a threshold $\tau$. We use a Huber loss~\citep{huber1992robust} for 2D trajectory coordinates in pixel coordinates, which is robust to outliers in the initial estimates. We use a balanced Binary Cross Entropy loss for 2D trajectory visibility, which is robust to class imbalance. We use a Binary Cross Entropy loss for 2D trajectory confidence.

To optimize both 3D trajectory regression at $m$-th iteration and occlusion prediction at the final prediction, we construct the losses as the same with MVTracker~\citep{rajivc2025multi}:
\begin{equation}
\begin{aligned}
    \mathcal{L}_{\text{coords}}^{\text{3D}}(\mathbf{T}_{3D}^{(m)}, \mathbf{T}_{3D}^{*}) = \ell_{1}\big(\mathbf{T}_{3D}^{(m)}, \mathbf{T}_{3D}^{*}\big)  , \\
    \mathcal{L}_{\text{vis}}^{\text{3D}}(\mathbf{V}_{3D}^{(M)}, \mathbf{V}_{3D}^{*}) = \ell_{\text{balanced-BCE}}\big(\mathbf{V}_{3D}^{(M)}, \mathbf{V}_{3D}^{*}\big)  ,
\end{aligned}
\end{equation}
where
$\mathbf{T}_{3D}^{*}$ is the GT 3D trajectory coordinates, and $\mathbf{V}_{3D}^{*}$ is the binary GT 3D visibility. We use a L1 loss for 3D trajectory coordinates in the world-space coordinates. We use a balanced Binary Cross Entropy loss for 3D trajectory visibility, which is robust to class imbalance.

To optimize time offsets at $m$-th iteration, we construct the supervised time offset loss as follows:
\begin{equation}
    \mathcal{L}_{\text{offset}}(\tau_v^{(m)})=\sum_{v=1}^{V}|\tau_v^{(m)}-\tau_v^*|
\end{equation}
where $\tau_v^*$ is the GT time offset for view $v$.


\section{Dataset, Evaluation metrics, Implementation Details, and Baselines}
\label{sec:dataset_metrics_baselines}

\subsection{Dataset}
\label{sec:dataset}
Our MV-Kubric2 dataset is constructed following the MV-Kubric generation pipeline \citep{rajivc2025multi} which is built on Blender that produces photo-realistic multi-view synthetic videos with ground-truth annotations such as camera parameters, point trajectories, depths, and segmentations. To prevent data contamination such as repeated scenes across training, validation, and test sets, we use disjoint random seeds for options with randomness such as asset selection and camera placement. The MV-Kubric2 dataset consists of 5,265 scenes, and is split into 5,100, 82, and 83 scenes for training set, validation set, and test set, respectively. Following the annotation of \citep{rajivc2025multi}, we evaluate the methods on our MV-Kubric2 test set (83 scenes). To prove generalizability and robustness of method, we also evaluate the methods on four real-world datasets: CMU Panoptic Studio dataset (6 scenes) \citep{joo2015panoptic}, DexYCB dataset (10 scenes) \citep{chao2021dexycb}, Harmony4D dataset (12 scenes) \citep{khirodkar2024harmony4d}, and 3D-POP dataset (4 scenes) \citep{naik20233d}. CMU Panoptic Studio dataset \citep{joo2015panoptic} is a real-world dataset captured inside the constrained dome with calibrated and synchronized cameras that record multi-person activities (e.g., basketball, juggle, and tennis) and provide optimization-based ground-truth depths. DexYCB dataset \citep{chao2021dexycb} is a benchmark for capturing hand grasping of objects under eight RGB-D cameras, providing MANO 3D hand poses. Since the DexYCB dataset does not have high-quality ground-truth depth maps and it only has raw sensor depths with many holes, we utilized DUSt3R-estimated depths~\citep{wang2024dust3r} in the main tables. Harmony4D dataset \citep{khirodkar2024harmony4d} curated by \citet{koo2026mv} is a real-world video dataset for in-the-wild close contact human interactions (e.g. grappling, karate, and mma) that are captured from about 20 synchronized cameras and provide ground-truth annotations such as camera parameters and 2D/3D human poses. 3D-POP dataset \citep{naik20233d} is a video dataset with marker-based motion capture where freely moving small distant pigeons are captured with 4 synchronized cameras to provide keypoint annotations of 2D/3D posture movements. 

We simulate unsynchronized multi-view input videos by sampling ground-truth per-view time offsets from the normal distribution $\mathcal{N}(0, \sigma_{\tau}^2)$, where $\sigma_\tau=5$ frames for 12 $fps$ MV-Kubric2 dataset, and $\sigma_\tau=3$ frames for 10 $fps$ DexYCB dataset, and $\sigma_\tau=12.5$ frames for 30 $fps$ CMU Panoptic Studio, Harmony4D, and 3D-POP dataset unless otherwise specified.

\subsection{Evaluation metrics}
\label{sec:metric}
As mentioned in Sec.~\ref{sec:experiments}, we measure \textbf{per-view time offset estimation} performance by (i) $\mathbf{\delta_{\text{mean}}}$, (ii) $\mathbf{\delta_{\text{median}}}$, (iii) $\delta_{\text{std}}$, and (iv) $A@100$ and $A@500$, where AUC($A@100$, $A@500$) is more robust metric to outliers due to its cumulative formulation. We exclude the reference view (e.g. Cam. 1) for the metrics $\mathbf{\delta_{\text{mean}}}$, $\mathbf{\delta_{\text{median}}}$, and $\mathbf{\delta_{\text{std}}}$ to ensure a fair comparison since $\tau_{1}$ is always 0 in our setting. We record the synchronization metrics in the unit of milliseconds [\textit{ms}] to indicate the synchronization error regardless of the frame rate of each dataset. 

We measure \textbf{2D/3D tracking} performance by (i) $\psi_{\text{pa}}$, (ii) $\psi_{\text{oa}}$, and (iii) $\psi_{\text{aj}}$, where we additionally measure (iv) $\delta_{\text{mte}}$ for 3D tracking performance. For 2D $\psi_{\text{pa}}$ and 2D $\psi_{\text{aj}}$, they are averaged over thresholds $\mathcal{T}_{2d} = \{1, 2, 4, 8, 16\}$ in pixel coordinates. For 3D $\psi_{\text{pa}}$ and 3D $\psi_{\text{aj}}$, they are averaged over distance thresholds $\mathcal{T}_{3d} = \{0.05, 0.1, 0.2, 0.4, 0.8\}$ in MV-Kubric2 dataset and $\mathcal{T}_{3d} = \{0.05, 0.1, 0.2, 0.4\}$ in CMU Panoptic Studio dataset in world-space coordinates. Following the mathematical notation of Sec.~\ref{sec:overview}, the exact equations of each metric is shown as follows:

Evaluation Metrics for \textbf{per-view time offset estimation performance}:
\begin{equation}
\begin{aligned}
    \delta_{\text{mean}} &= \frac{1}{V-1} \sum_{v=1, v\neq\tilde v}^{V} e_v , \\
    \delta_{\text{median}} &= \text{median} \{ e_1, e_2, \dots, e_{v}, \dots, e_{V}|_{v\neq\tilde v} \} , \\
    \delta_{\text{std}} &= \sqrt{ \frac{1}{V-1} \sum_{v=1, v\neq\tilde v}^{V} (e_v - \delta_{\text{mean}})^2 } , \\
    A@\tau &= \frac{100}{|\mathcal{P}|} \sum_{(i,j) \in \mathcal{P}} \max \left( 1 - \frac{e_{i,j}}{\tau}, 0 \right) ,
\end{aligned}
\end{equation}
where $e_v=|\tau_v^{*} - \tau_v^{(M)}|$ is per-view time offset error of view $v$ as the difference between the ground-truth and the final predicted(at $M$-th iteration) value of per-view time offset, $\tilde v$ is the reference view (e.g. Cam. 1) to exclude at time offset metrics for a fair comparison since $\tau_{1}$ is always 0 in our model, $e_{i,j}=|\tau_{i,j}^{*} - \tau_{i,j}^{(M)}|$ is pairwise time offset error between view $i$ and $j$ as the difference between the ground-truth and the final predicted(at $M$-th iteration) value of pairwise time offset, and $\mathcal{P}$ is a set of view pairs.

Evaluation Metrics for \textbf{2D/3D tracking performance}:
\begin{equation}
\begin{aligned}
    \psi_{\text{pa}} &= \frac{1}{K} \sum_{\mathcal{\tau}\in \mathcal{T}_{2d/3d}} \left( \frac{1}{N} \sum_{n=1}^N \frac{\sum_{t=1}^T \mathbb{I}({v^*}^{n,t} = 1) \mathbb{I}(\|{\mathbf{T}_{2D/3D}^{(M)}}^{n,t} - {\mathbf{T}_{2D/3D}^{*}}^{n,t}\|_2 < \mathcal{\tau})}{\sum_{t=1}^T {v^*}^{n,t}} \right) , \\
    \psi_{\text{oa}} &= \frac{1}{N} \sum_{n=1}^N \left( \frac{1}{T} \sum_{t=1}^T \mathbb{I}({v^{(M)}}^{n,t} = {v^*}^{n,t}) \right) , \\
    \psi_{\text{aj}} &= \frac{1}{K} \sum_{\mathcal{\tau}\in \mathcal{T}_{2d/3d}} \left( \frac{1}{N} \sum_{n=1}^N \frac{\sum_{t=1}^T {v^*}^{n,t} {v^{(M)}}^{n,t} \alpha^{n,t, \mathcal{\tau}}}{\sum_{t=1}^T \left( {v^*}^{n,t} + (1 - {v^*}^{n,t}){v^{(M)}}^{n,t} + {v^*}^{n,t} {v^{(M)}}^{n,t} (1 - \alpha^{n,t, \mathcal{\tau}}) \right)} \right) , \\
    \delta_{\text{mte}} &= \frac{1}{N} \sum_{n=1}^N \text{median} \left\{ \|{\mathbf{T}_{3D}^{(M)}}^{n,t} - {\mathbf{T}_{3D}^{*}}^{n,t}\|_2 \;\middle|\; t=1, \dots, T, \; {v^*}^{n,t} = 1 \right\} ,
\end{aligned}
\end{equation}
where $K=\text{len}(\mathcal{T}_{2d/3d})$ is the number of thresholds in $\mathcal{T}_{2d/3d}$, $\mathbb{I}(\cdot)$ is a binary indicator function, $v = \mathbf{V}_{2D/3D}$ is the visibility of 2D or 3D trajectories, $\mathbf{X}^*$ and $\mathbf{X}^{(M)}$ are respectively the ground-truth and the final predicted(at $M$-th iteration) value for each variable $\mathbf{X} \in \{\mathbf{T}_{3D}, \mathbf{V}_{3D}, \mathbf{T}_{2D}, \mathbf{V}_{2D}\}$, and $\alpha^{n,t, \mathcal{\tau}}:=\mathbb{I}(\|{\mathbf{T}_{2D/3D}^{(M)}}^{n,t} - {\mathbf{T}_{2D/3D}^{*}}^{n,t}\|_2 < \mathcal{\tau})$ for $n$-th trajectory point, $t$-th frame, and $\mathcal{\tau}\in \mathcal{T}_{2d/3d}$.

\subsection{Implementation details}
\label{sec:implementation}
We provide further explanation on implementation details not covered in~\ref{sec:experiments}. We train our SyncTAP utilizing various techniques such as gradient checkpointing~\citep{chen2016training}, flash-attention~\citep{dao2024flashattention}, and mixed-precision~\citep{micikevicius2017mixed} for memory-efficiency. We use AdamW~\citep{loshchilov2017decoupled} optimizer with base LR=1e-4, weight decay=1e-4, and OneCycleLR scheduler. 

To process long videos, we use a sliding window of 12 frames with a stride of 8, starting at sufficiently negative timestamp on the reference camera's time axis to cover any view with negatively initialized time offset. The 2D query frame is set to the first visible frame for each view, and the 3D query frame is set to the reference cam's first frame. We apply masked attention to exclude empty (duplicated) edge frames in the current sliding window due to time offsets. Within model, EpiRef samples time offset candidates $\tau_{j}^{(m)} + \delta \times s$ for $\delta \in \{-2, \dots, 2\}$ and $s \in \{1,2\}$, giving seven distinct residual time offset candidates $\{0, \pm 1, \pm 2, \pm 4\}$. In CVTAL, frames attend to 5 nearby frames in other views. The refinement is performed over $M=4$ iterations.

The sliding window follows the reference camera's discrete time axis: global time $t$ corresponds to local time $t-\tau_v$ in view $v$. For fractional offsets, we linearly interpolate 2D features, trajectories, and camera parameters between neighboring frames, using SLERP for rotations. As in MVTracker, the 3D branch uses the nearest frame's point cloud to avoid blending surfaces from different times. Predicted 2D trajectories are mapped back to each view's frame grid by the same interpolation for comparison with each view's frame-indexed ground truth.

As a fair comparison, we established the same evaluation protocol across methods. $V=4$ randomly sampled views are fixed across methods in each dataset, and we use $N=300$ queries unless otherwise specified. As mentioned in Appendix~\ref{sec:random_seed}, we fix random seed as zero in the main tables for ensuring reproducibility and fair comparison. We report the 3D tracking performance over two settings in evaluated frame interval: (i) the whole interval, where at least one recorded view is available, and (ii) the all-view-overlap interval, where all input views are recorded. The former measures estimation throughout the recorded videos, as our objective is to recover point trajectories of all frames. The latter more cleanly shows synchronization benefits with all views available. Correct alignment leaves only one to three observed views near clip boundaries, while zero-offset alignment incorrectly matches over all four frames. As shown in Table~\ref{tab:sync_importance}, limited boundary evidence can therefore partly mask synchronization gains: GT offsets improve original MVTracker 3D AJ from 51.6 to 53.8 over the whole interval, whereas from 55.7 to 63.8 over the all-view-overlap interval. Offset-corrected unsynchronized clips are consequently not equivalent to originally synchronized clips. Table~\ref{tab:ablation_component} uses the all-view-overlap interval to focus on each component's contribution of our model under full-view setup, and other tracking ablations use the whole interval unless stated otherwise. Synchronization metrics are independent of the choice of evaluated frame interval protocol.

\subsection{Baselines}
\label{sec:baseline}
We compare the synchronization performance on three baselines whose code is available: (i) MASt3R~\citep{leroy2024grounding} utilizes attention confidence scores to capture the similarity between frames, (ii) VisualSync~\citep{liu2025visualsync} is the SOTA visual-based synchronization method which performs an exhaustive temporal search of the Sampson error using external foundation models as preprocessing, and (iii) SyncNeRF~\citep{kim2024sync} in a Sync-K-Planes representation is a per-scene optimization-based synchronization method of which training took around 5 minutes per scene on average for 5k iterations. We also trained for 15k iterations, but the synchronization performance was not that different.

For 2D/3D tracking performance, we utilize the most recent multi-view 2D tracker MV-TAP~\citep{koo2026mv} and 3D tracker MVTracker~\citep{rajivc2025multi} as the backbone of our SyncTAP and as the naive baseline. We compare the 2D/3D tracking performance on three baselines: (i) single baselines without synchronization (MV-TAP for 2D, and MVTracker for 3D) , (ii) MASt3R-cascaded baselines (MASt3R + MV-TAP/MVTracker), and (iii) VisualSync-cascaded baselines (VisualSync + MV-TAP/MVTracker).

We additionally re-train MVTracker on MV-Kubric2 using the same training setup as SyncTAP, which also starts from pretrained MVTracker weights. For the cascaded baselines, original MVTracker and re-trained MVTracker use identical estimated time offsets, so re-training changes only tracking measurements. It distinguishes the contribution of backbone training from the contribution of synchronization and tracking-module.

For fair comparison, both VisualSync and SyncTAP use GT cameras. We modify VisualSync to compute fundamental matrices from the given camera parameters instead of estimated camera parameters with VGGT-1B.

\section{Additional ablation studies and analysis}
\label{sec:ablations}

\begin{table}[t]
  \caption{
    \textbf{Importance of synchronization in multi-view videos.} Sync. denotes GT-offset correction of unsynchronized clips, not originally synchronized input. 
  }
\label{tab:sync_importance}
\begin{center}
\setlength{\tabcolsep}{3pt}
\resizebox{\linewidth}{!}{\begin{tabular}{ll*{11}{c}}
\toprule
Video input & Method & \multicolumn{3}{c}{2D Tracking} & \multicolumn{4}{c}{3D: whole interval} & \multicolumn{4}{c}{3D: all-view-overlap interval} \\
\cmidrule(lr){3-5}\cmidrule(lr){6-9}\cmidrule(lr){10-13}
& & $\psi_{\rm aj}\uparrow$ & $\psi_{\rm pa}\uparrow$ & $\psi_{\rm oa}\uparrow$ & $\psi_{\rm aj}\uparrow$ & $\psi_{\rm pa}\uparrow$ & $\psi_{\rm oa}\uparrow$ & $\delta_{\rm mte}\downarrow$ & $\psi_{\rm aj}\uparrow$ & $\psi_{\rm pa}\uparrow$ & $\psi_{\rm oa}\uparrow$ & $\delta_{\rm mte}\downarrow$ \\
\midrule
Monocular ($V\!=\!1$) & MV-TAP~\citep{koo2026mv} & 63.9 & 79.4 & 85.5 & -- & -- & -- & -- & -- & -- & -- & -- \\
Monocular ($V\!=\!1$) & MVTracker~\citep{rajivc2025multi} & -- & -- & -- & 47.2 & 68.7 & 70.1 & 22.6 & 47.2 & 68.7 & 70.1 & 22.6 \\
Unsync. ($V\!=\!4$) & MV-TAP~\citep{koo2026mv} & 50.9 & 69.1 & 79.6 & -- & -- & -- & -- & -- & -- & -- & -- \\
Unsync. ($V\!=\!4$) & MVTracker~\citep{rajivc2025multi} & -- & -- & -- & 51.6 & 70.6 & 76.8 & 20.4 & 55.7 & 67.8 & 81.4 & 20.7 \\
Sync. ($V\!=\!4$) & MV-TAP~\citep{koo2026mv} & 66.2 & 81.3 & 87.1 & -- & -- & -- & -- & -- & -- & -- & -- \\
Sync. ($V\!=\!4$) & MVTracker~\citep{rajivc2025multi} & -- & -- & -- & 53.8 & 71.7 & 79.0 & 18.7 & 63.8 & 72.9 & 88.8 & 18.7 \\
Monocular ($V\!=\!1$) & MVTracker (re-trained) & -- & -- & -- & 48.7 & 70.2 & 71.6 & 22.3 & 48.7 & 70.2 & 71.6 & 22.3 \\
Unsync. ($V\!=\!4$) & MVTracker (re-trained) & -- & -- & -- & 50.3 & 70.6 & 76.0 & 20.8 & 57.4 & 69.4 & 83.6 & 19.6 \\
Sync. ($V\!=\!4$) & MVTracker (re-trained) & -- & -- & -- & 60.1 & 75.5 & 84.9 & 14.1 & 66.9 & 76.2 & 90.2 & 13.7 \\
\bottomrule
\end{tabular}}
\end{center}
\end{table}

\subsection{Importance of Synchronization in Multi-View Videos}
Table~\ref{tab:sync_importance} validates the importance of the synchronization task for 2D/3D multi-view tracking from unsynchronized multi-view input videos. The table compares the 2D/3D tracking performance of the SOTA multi-view tracking baselines(MV-TAP~\citep{koo2026mv} for 2D and MVTracker~\citep{rajivc2025multi} for 3D) on the MV-Kubric2 dataset of $\sigma_\tau=5$ over different setups: (i) monocular setup, (ii) multi-view, but unsynchronized setup by setting predicted offsets as zero, and (iii) multi-view and synchronized setup by setting predicted offsets as GT offsets. Table~\ref{tab:sync_importance} shows the severe tracking degradation for unsynchronized multi-view input videos, where it often pushes below the tracking performance of monocular setup. Multi-view point tracking is useful for dynamic 3D scene understanding since it resolves view-specific occlusions and depth ambiguities, but unsynchronized multi-view videos often do not have better advantages than just monocular video. Thus, the synchronization task is very important for unsynchronized multi-view input videos to fully utilize the advantages of multi-view inputs.

\begin{table}[htbp]
\centering
\caption{
    \textbf{Multi-view 3D tracking performance} on MV-Kubric2, CMU Panoptic Studio, and DexYCB datasets with GT oracle rows added.
}
\label{tab:tracking_3d_oracle}
\vspace{\baselineskip}
\renewcommand{\arraystretch}{1.0}
\setlength{\tabcolsep}{2.5pt}
\resizebox{\linewidth}{!}{%
  \begin{tabular}{l c *{4}{c} *{4}{c} *{4}{c}}
    \toprule
    \multirow{2}{*}{\textbf{Method}}
    & \multirow{2}{*}{\textbf{Sync.}}
    & \multicolumn{4}{c}{\textbf{MV-Kubric2}}
    & \multicolumn{4}{c}{\textbf{CMU Panoptic Studio}}
    & \multicolumn{4}{c}{\textbf{DexYCB}} \\
    \cmidrule(lr){3-6}
    \cmidrule(lr){7-10}
    \cmidrule(lr){11-14}
    &
    & $\psi_{\text{aj}}\uparrow$
    & $\psi_{\text{pa}}\uparrow$
    & $\psi_{\text{oa}}\uparrow$
    & $\delta_{\text{mte}}\downarrow$
    & $\psi_{\text{aj}}\uparrow$
    & $\psi_{\text{pa}}\uparrow$
    & $\psi_{\text{oa}}\uparrow$
    & $\delta_{\text{mte}}\downarrow$
    & $\psi_{\text{aj}}\uparrow$
    & $\psi_{\text{pa}}\uparrow$
    & $\psi_{\text{oa}}\uparrow$
    & $\delta_{\text{mte}}\downarrow$ \\
    \midrule

    \multicolumn{14}{l}{\textbf{\textit{Whole interval evaluation protocol}}} \\

    MVTracker~\citep{rajivc2025multi}
    &
    & 51.6 & 70.6 & 76.8 & 20.4
    & 56.9 & 84.1 & 67.6 & 7.8
    & 67.4 & 82.7 & 80.6 & 3.22 \\

    MASt3R~\citep{leroy2024grounding} + MVTracker~\citep{rajivc2025multi}
    & \checkmark
    & 50.8 & 69.6 & 77.3 & 20.3
    & 53.0 & 81.6 & 66.2 & 7.6
    & 66.4 & 82.2 & 79.0 & 3.37 \\

    VisualSync~\citep{liu2025visualsync} + MVTracker~\citep{rajivc2025multi}
    & \checkmark
    & 52.8 & 71.1 & 78.4 & 19.8
    & 51.7 & 80.6 & 65.0 & 7.0
    & 67.2 & 83.4 & 79.7 & 2.98 \\

    GT offset + MVTracker (\textit{oracle})
    & GT
    & 53.8 & 71.7 & 79.0 & 18.7
    & 50.8 & 78.1 & 67.0 & 7.1
    & 69.8 & \textbf{86.2} & 81.3 & \textbf{2.34} \\

    MVTracker (re-trained)
    &
    & 50.3 & 70.6 & 76.0 & 20.8
    & 59.3 & 83.6 & 70.8 & 7.9
    & 65.5 & 81.4 & 82.1 & 3.53 \\

    MASt3R + MVTracker (re-trained)
    & \checkmark
    & 54.8 & 72.3 & 81.1 & 16.5
    & 57.5 & 83.1 & 71.4 & 7.3
    & 64.4 & 81.1 & 80.7 & 3.64 \\

    VisualSync + MVTracker (re-trained)
    & \checkmark
    & 58.2 & \underline{74.3} & 83.4 & \underline{15.8}
    & 59.6 & 83.4 & 76.6 & 6.0
    & 66.8 & 82.2 & 82.4 & 3.33 \\

    GT offset + MVTracker (re-trained) (\textit{oracle})
    & GT
    & \underline{60.1} & \textbf{75.5} & \underline{84.9} & \textbf{14.1}
    & \underline{61.0} & \underline{84.8} & \underline{79.5} & \underline{4.7}
    & \underline{69.3} & 85.2 & \underline{82.8} & \underline{2.85} \\

    \textbf{SyncTAP (Ours)}
    & \checkmark
    & \textbf{62.0} & 73.6 & \textbf{90.2} & \underline{15.8}
    & \textbf{67.7} & \textbf{86.5} & \textbf{85.4} & \textbf{4.4}
    & \textbf{74.4} & \underline{85.3} & \textbf{89.6} & 2.95 \\

    \midrule

    \multicolumn{14}{l}{\textbf{\textit{All-view-overlap evaluation protocol}}} \\

    MVTracker~\citep{rajivc2025multi}
    &
    & 55.7 & 67.8 & 81.4 & 20.7
    & 67.4 & 91.6 & 74.8 & \underline{4.3}
    & 74.3 & 82.9 & 88.3 & 2.89 \\

    MASt3R~\citep{leroy2024grounding} + MVTracker~\citep{rajivc2025multi}
    & \checkmark
    & 59.2 & 69.9 & 85.5 & 19.9
    & 66.7 & 90.9 & 74.9 & 4.5
    & 73.7 & 82.7 & 85.8 & 3.05 \\

    VisualSync~\citep{liu2025visualsync} + MVTracker~\citep{rajivc2025multi}
    & \checkmark
    & 62.0 & 71.9 & 87.3 & 19.2
    & 68.0 & 88.3 & 77.6 & 5.1
    & 75.1 & 83.9 & 88.3 & 2.79 \\

    GT offset + MVTracker (\textit{oracle})
    & GT
    & 63.8 & 72.9 & 88.8 & 18.7
    & 69.7 & 85.5 & 79.7 & 6.4
    & \underline{79.2} & \textbf{87.3} & \underline{89.7} & \textbf{2.16} \\

    MVTracker (re-trained)
    &
    & 57.4 & 69.4 & 83.6 & 19.6
    & 73.4 & 90.3 & 82.9 & 4.5
    & 71.2 & 81.6 & 88.0 & 3.27 \\

    MASt3R + MVTracker (re-trained)
    & \checkmark
    & 61.0 & 71.9 & 86.7 & 16.4
    & 72.7 & 90.5 & 82.1 & 4.4
    & 70.9 & 81.1 & 87.9 & 3.59 \\

    VisualSync + MVTracker (re-trained)
    & \checkmark
    & 64.6 & 74.4 & 88.8 & 15.8
    & 76.4 & 90.6 & 86.0 & \underline{4.3}
    & 72.5 & 82.4 & 88.3 & 3.14 \\

    GT offset + MVTracker (re-trained) (\textit{oracle})
    & GT
    & \underline{66.9} & \underline{76.2} & \underline{90.2} & \underline{13.7}
    & \textbf{80.5} & \textbf{92.6} & \underline{88.1} & \textbf{3.9}
    & 76.4 & \underline{85.9} & 89.5 & \underline{2.65} \\

    \textbf{SyncTAP (Ours)}
    & \checkmark
    & \textbf{67.9} & \textbf{76.9} & \textbf{91.9} & \textbf{12.1}
    & \underline{79.2} & \underline{91.8} & \textbf{88.3} & \textbf{3.9}
    & \textbf{79.3} & 85.8 & \textbf{93.7} & 2.72 \\

    \bottomrule
  \end{tabular}%
}
\end{table}

\subsection{Multi-View 3D Tracking Performance with GT oracle row added}
Table~\ref{tab:tracking_3d_oracle} extends Table~\ref{tab:tracking_3d} with additional GT oracle row where GT offset is given to each baseline MVTracker. Retraining baseline improves its tracking performance, which makes us separate the contribution of backbone training from the proposed modules. On all-view-overlap interval protocol, it is more visible that more accurate synchronization leads to higher 3D tracking performance, where we can see the synchronization's contribution to 3D tracking performance more clearly. And our SyncTAP still achieves better 3D AJ performance than any other cascaded baselines even with the re-trained MVTracker thanks to the contribution of both synchronization modules(EpiInit, EpiRef) and modified tracking modules(CVTAL, U3DAL) that are robust to unsynchronized input videos of different time interval coverage for each video.

\begin{table}[t]
  \caption{
    \textbf{Multi-view 2D tracking performance} on MV-Kubric2, CMU Panoptic Studio, and DexYCB datasets.
  }
  \label{tab:tracking_2d}
  \begin{center}
  \renewcommand{\arraystretch}{1.15}
  \setlength{\tabcolsep}{3pt}
  \resizebox{1.0\linewidth}{!}{%
    \begin{tabular}{l c *{3}{c} *{3}{c} *{3}{c}}
      \toprule
      \multirow{2}{*}{\textbf{Method}}
      & \multirow{2}{*}{\textbf{Sync.}}
      & \multicolumn{3}{c}{\textbf{MV-Kubric2}}
      & \multicolumn{3}{c}{\textbf{CMU Panoptic Studio}}
      & \multicolumn{3}{c}{\textbf{DexYCB}} \\
      \cmidrule(lr){3-5}
      \cmidrule(lr){6-8}
      \cmidrule(lr){9-11}
      &
      & $\psi_{\text{aj}}\uparrow$
      & $\psi_{\text{pa}}\uparrow$
      & $\psi_{\text{oa}}\uparrow$
      & $\psi_{\text{aj}}\uparrow$
      & $\psi_{\text{pa}}\uparrow$
      & $\psi_{\text{oa}}\uparrow$
      & $\psi_{\text{aj}}\uparrow$
      & $\psi_{\text{pa}}\uparrow$
      & $\psi_{\text{oa}}\uparrow$
      \\
      \midrule

      MV-TAP~\citep{koo2026mv}
      &
      &
      50.9 & 69.1 & 79.6
      &
      37.7 & 50.3 & 74.4
      &
      65.3 & 82.5 & 86.8
      \\

      MASt3R~\citep{leroy2024grounding} + MV-TAP~\citep{koo2026mv}
      & \checkmark
      &
      57.8 & 75.3 & 83.7
      &
      35.9 & 51.1 & 73.2
      &
      64.8 & 83.5 & 83.9
      \\

      VisualSync~\citep{liu2025visualsync} + MV-TAP~\citep{koo2026mv}
      & \checkmark
      &
      \underline{61.6} & \underline{77.7} & \underline{85.9}
      &
      \underline{48.8} & \underline{64.8} & \underline{81.6}
      &
      \underline{71.3} & \underline{85.8} & \underline{88.3}
      \\

      \textbf{SyncTAP (Ours)}
      & \checkmark
      &
      \textbf{64.3} & \textbf{79.9} & \textbf{86.6}
      &
      \textbf{60.1} & \textbf{77.2} & \textbf{84.9}
      &
      \textbf{73.0} & \textbf{86.9} & \textbf{89.6}
      \\

      \bottomrule
    \end{tabular}
  }
  \end{center}
\end{table}

\begin{table}[t]
  \caption{%
    \textbf{Inference runtime on MV-Kubric2 dataset.}
    Average runtime per scene ($V{=}4, T{=}24, N{=}300$). (a) Comparison of our SyncTAP with the cascaded baselines. (b) Runtime of our SyncTAP across varying $\sigma_\tau$.
  }
  \label{tab:runtime}
  \begin{center}
  \renewcommand{\arraystretch}{1.15}
  \begin{minipage}[t]{0.6\linewidth}
    \centering
    \setlength{\tabcolsep}{4pt}
    \resizebox{\linewidth}{!}{
    \begin{tabular}{l c}
      \toprule
      \textbf{Method} & \textbf{Runtime (s)} $\downarrow$ \\
      \midrule
      MASt3R~\citep{leroy2024grounding} + MVTracker~\citep{rajivc2025multi}            & 51.0 \\
      VisualSync~\citep{liu2025visualsync} + MVTracker~\citep{rajivc2025multi}        & 58.2 \\
      \textbf{SyncTAP (Ours)}                 & \textbf{4.7} \\
      \bottomrule
    \end{tabular}
    }
    \\[4pt]
    \small (a) Total runtime including synchronization.
  \end{minipage}
  \hfill
  \begin{minipage}[t]{0.35\linewidth}
    \centering
    \setlength{\tabcolsep}{4pt}
    \resizebox{\linewidth}{!}{
    \begin{tabular}{l c}
      \toprule
      \textbf{Method} & \textbf{Runtime (s)} $\downarrow$ \\
      \midrule
      SyncTAP (Ours) ($\sigma_\tau{=}0$)           & 3.8 \\
      SyncTAP (Ours) ($\sigma_\tau{=}2$)           & 4.5 \\
      SyncTAP (Ours) ($\sigma_\tau{=}5$)           & 4.7 \\
      SyncTAP (Ours) ($\sigma_\tau{=}10$)          & 5.0 \\
      SyncTAP (Ours) ($\sigma_\tau{=}15$)          & 5.1 \\
      \bottomrule
    \end{tabular}
    }
    \\[4pt]
    \small (b) Runtime vs.\ unsync. level $\sigma_\tau$.
  \end{minipage}
  \end{center}
\end{table}

\subsection{Inference Runtime}
Table~\ref{tab:runtime} compares the average inference runtime per scene on the MV-Kubric2 dataset under a representative setting ($V{=}4, T{=}24, N{=}300$) excluding the runtime for depth estimation (We utilize ground-truth or already estimated depth maps contained in each dataset folder for all methods). As shown in Table~\ref{tab:runtime} (a), on the MV-Kubric2 dataset unsynchronized with $\sigma_\tau=5$, the cascaded baseline of VisualSync and MVTracker requires 58.2s due to heavy preprocessing for synchronization with external foundation models such as segmentation, dense tracking, and matching, while our SyncTAP takes only 4.7s for joint estimation of both synchronization and multi-view tracking. As shown in Table~\ref{tab:runtime} (b), highly unsynchronized videos with higher $\sigma_\tau$ results in longer runtime. Since we start the first sliding window at sufficiently negative frame in terms of the reference camera to cover any view with negatively initialized time offsets, higher $\sigma_\tau$ widens the temporal range to estimate, leading to more sliding windows and consequently a longer runtime.

\begin{table}[t]
  \caption{
    \textbf{Synchronization performance of our SyncTAP on the Harmony4D dataset} for success case and failure case.
  }
  \label{tab:harmony4d_sync}
  \begin{center}
  \setlength{\tabcolsep}{4pt}
  \resizebox{0.7\linewidth}{!}{%
    \begin{tabular}{l c *{5}{c}}
      \toprule
      \multirow{2}{*}{Scene}
      & \multirow{2}{*}{\# Scenes}
      & \multicolumn{5}{c}{\textbf{Synchronization}} \\
      \cmidrule(lr){3-7}
        &
        & $\delta_{\text{mean}}$ $\downarrow$ & $\delta_{\text{median}}$ $\downarrow$ & $\delta_{\text{std}}$ $\downarrow$
        & $\text{A}@100$ $\uparrow$ & $\text{A}@500$ $\uparrow$ \\
      \midrule
      Success ($\delta_{\text{mean}} < 100$ms) 
      &  7 & \textbf{32.0} & \textbf{24.0} & \textbf{19.8} & \textbf{68.7} & \textbf{93.8} \\
      Failure ($\delta_{\text{mean}} \geq 100$ms) 
      &  5 & 280.8 & 268.1 & 188.9 & 22.2 & 45.3 \\
      \midrule
      All scenes
      & 12 & 135.6 & 125.7 & 90.3 & 49.3 & 73.6 \\
      \bottomrule
    \end{tabular}
  }
  \end{center}
\end{table}

\begin{table}[!t]
  \caption{
    \textbf{Per-scene synchronization performance of our SyncTAP on the Harmony4D dataset.}
  }
  \label{tab:harmony4d_sync_perscene}
  \begin{center}
  \setlength{\tabcolsep}{4pt}
  \resizebox{0.55\linewidth}{!}{
    \begin{tabular}{l *{5}{c}}
      \toprule
      \multirow{2}{*}{Scene}
      & \multicolumn{5}{c}{\textbf{Synchronization}} \\
      \cmidrule(lr){2-6}
        & $\delta_{\text{mean}}$ $\downarrow$ & $\delta_{\text{median}}$ $\downarrow$ & $\delta_{\text{std}}$ $\downarrow$
        & $\text{A}@100$ $\uparrow$ & $\text{A}@500$ $\uparrow$ \\
      \midrule
      \multicolumn{6}{l}{\textit{Success ($\delta_{\text{mean}} < 100$ms)}} \\
      \midrule
      04\_sword\_part1       &  10.7 &   6.9 &   9.5 & 86.9 & 97.4 \\
      14\_mma3               &  18.4 &  16.9 &   3.0 & 90.3 & 98.1 \\
      05\_sword2             &  26.9 &  32.4 &  14.0 & 67.7 & 93.5 \\
      11\_karate3            &  33.4 &  25.4 &  21.6 & 60.2 & 92.0 \\
      09\_karate             &  40.2 &  24.5 &  27.9 & 65.0 & 93.0 \\
      04\_sword\_part2       &  45.8 &  20.8 &  45.7 & 42.6 & 88.8 \\
      15\_mma4               &  48.5 &  41.0 &  16.9 & 68.0 & 93.6 \\
      \midrule
      \multicolumn{6}{l}{\textit{Single-view failure ($100$ms $\leq \delta_{\text{mean}} < 200$ms)}} \\
      \midrule
      13\_mma2               & 133.1 &  47.7 & 121.2 & 38.0 & 74.6 \\
      10\_karate2            & 170.0 &  28.0 & 205.7 & 42.4 & 61.3 \\
      \midrule
      \multicolumn{6}{l}{\textit{Failure ($\delta_{\text{mean}} \geq 200$ms)}} \\
      \midrule
      02\_grappling          & 299.5 & 202.0 & 168.6 &  9.6 & 39.2 \\
      01\_hugging            & 400.0 & 500.0 & 190.5 &  0.0 & 20.6 \\
      07\_ballroom           & 401.3 & 563.1 & 258.4 & 20.8 & 30.8 \\
      \midrule
      All (12 scenes)        & 135.6 & 125.7 &  90.3 & 49.3 & 73.6 \\
      \bottomrule
    \end{tabular}
  }
  \end{center}
\end{table}

\subsection{Failure cases on Harmony4D dataset}
Table~\ref{tab:sync} in the main paper demonstrates that the Harmony4D dataset~\citep{khirodkar2024harmony4d} shows the degraded synchronization performance compared to other datasets. We analyzed the failure cases of our SyncTAP on the Harmony4D dataset by measuring the synchronization performance for each scene. Table~\ref{tab:harmony4d_sync_perscene} shows that our SyncTAP fails for three scenes: 02\_grappling, 01\_hugging, and 07\_ballroom. For 02\_grappling scene, the selected reference view with random seed 0 has almost no valid (dynamic and co-visible) trajectory pair to utilize for synchronization. For 01\_hugging scene, two humans hug each other very slowly, which leads to almost no valid (dynamic and co-visible) trajectory pair to utilize for synchronization. For 07\_ballroom scene, two humans rotate in place, which confuses time offset estimation. Table~\ref{tab:harmony4d_sync} measures the synchronization performance separately for scenes of success cases and failure cases. For scenes of success cases, our SyncTAP on the Harmony4D dataset also achieves highly accurate synchronization performance similar to other datasets in Table~\ref{tab:sync}.

\begin{table}[t]
  \caption{
    \textbf{Synchronization robustness for input query source on CMU Panoptic Studio dataset.} \textbf{Bold}: best and \underline{underline}: second-best are marked among synchronization methods for each input query source.}
  \label{tab:input_query_source_panoptic}
  \begin{center}
  \setlength{\tabcolsep}{4pt}
  \resizebox{0.9\linewidth}{!}{%
    \begin{tabular}{c c c *{4}{c} c}
      \toprule
      \multirow{2}{*}{Input Query}
      & \multirow{2}{*}{Method}
      & \multirow{2}{*}{$N$}
      & \multicolumn{4}{c}{\textbf{Synchronization}}
      & \multirow{2}{*}{Runtime (s) $\downarrow$} \\
      \cmidrule(lr){4-7}
      &
      &
      & $\delta_{\text{mean}}$ $\downarrow$
      & $\delta_{\text{median}}$ $\downarrow$
      & $\text{A}@100$ $\uparrow$
      & $\text{A}@500$ $\uparrow$
      & \\
      \midrule

      -
      & GT offset
      & -
      & 361.1
      & 355.6
      & 8.3
      & 33.4
      & - \\

      ViTPose
      & MASt3R~\citep{leroy2024grounding}
      & 55
      & 479.6
      & 511.1
      & 14.4
      & 42.0
      & 91.5 \\

      ViTPose
      & VisualSync~\citep{liu2025visualsync}
      & 55
      & \underline{259.3}
      & \underline{144.4}
      & \underline{27.3}
      & \underline{53.6}
      & 6.1 \\

      ViTPose
      & \textbf{SyncTAP (Ours)}
      & 55
      & \textbf{64.4}
      & \textbf{45.4}
      & \textbf{62.3}
      & \textbf{87.0}
      & 5.4 \\

      GT
      & VisualSync~\citep{liu2025visualsync}
      & 55
      & \underline{181.5}
      & \underline{138.9}
      & \underline{41.2}
      & \underline{65.1}
      & 6.1 \\

      GT
      & \textbf{SyncTAP (Ours)}
      & 55
      & \textbf{53.2}
      & \textbf{36.5}
      & \textbf{62.2}
      & \textbf{88.5}
      & 5.4 \\

      \bottomrule
    \end{tabular}
  }
  \end{center}
\end{table}

\subsection{Robustness for Estimated Queries}
\label{sec:robustness_query_source}
Table~\ref{tab:input_query_source_panoptic} compares the synchronization performance of methods on the CMU Panoptic Studio dataset for two input query sources: GT queries or ViTPose~\citep{xu2022vitpose} estimated queries. This experiment proves that our SyncTAP robustly works on multi-view datasets capturing humans, even when the ground-truth queries are not provided. We evaluated on the CMU Panoptic Studio dataset which contains multi-person to estimate its 2D human pose. Also, only the synchronization performance is measured since there is no ground-truth 3D trajectories corresponding to those human pose estimated queries. ViTPose~\citep{xu2022vitpose} provides 2D human pose estimation and we utilize them for the initialization of multi-view 2D queries. The number of query points made from the human pose joints of ViTPose is 55, 28, 96, 48, 56, and 47 for basketball, boxes, football, juggle, softball, and tennis scene, respectively; the average number of detected human pose joints is then $N=55$. We compare these results with the cases of using GT queries where the GT queries are randomly sampled as the same number of the ViTPose queries for a fair comparison. It should be noted that VisualSync~\citep{liu2025visualsync} is originally designed to utilize dense grid queries to estimate monocular trajectories by CoTracker3~\citep{Karaev_2025_ICCV}. So, for a fair comparison, we modified it to utilize the given (GT or ViTPose-estimated) input queries for monocular trajectory estimation. Additionally, using given cross-view one-to-one correspondent queries instead of dense grid queries reduces VisualSync's runtime since it skips cross-view matching process with MASt3R.

With the estimated ViTPose query initialization, our SyncTAP outperforms VisualSync since our SyncTAP has much more accurate time offset estimation module: EpiInit for robust time offset initialization and EpiRef for data-driven time offset refinement. For VisualSync, the synchronization performance with the estimated(noisy) ViTPose query initialization gets worse than that with the GT query initialization. However, for our SyncTAP, both the estimated ViTPose query initialization and the GT query initialization show similar synchronization performance, which proves that our SyncTAP is robust to the quality of initialized queries. Surprisingly, our SyncTAP with the estimated ViTPose query initialization even outperforms VisualSync with GT query initialization, corresponding to approximately 64.5\% reductions and 33.6\% improvements in $\delta_{mean}$ and $A@500$, respectively. It's because our SyncTAP has accurate sub-frame time offset estimation modules and utilizes diverse strategies to deal with the noisy input estimates as mentioned in Appendix~\ref{sec:noise_robustness}.

\begin{table}[t]
  \caption{
    \textbf{Synchronization and 3D tracking robustness for estimated camera parameters and depths on DexYCB dataset.}
  }
  \label{tab:estimated_camera_depth}
  \begin{center}
  \renewcommand{\arraystretch}{1.15}
  \setlength{\tabcolsep}{3pt}
  \resizebox{\linewidth}{!}{%
    \begin{tabular}{c c *{4}{c} *{4}{c}}
      \toprule
      \multirow{2}{*}{\textbf{Camera}}
      & \multirow{2}{*}{\textbf{Depth}}
      & \multicolumn{4}{c}{\textbf{Synchronization}}
      & \multicolumn{4}{c}{\textbf{3D Tracking}} \\
      
      \cmidrule(lr){3-6}
      \cmidrule(lr){7-10}
      
      &
      & $\delta_{\text{mean}}\downarrow$
      & $\delta_{\text{median}}\downarrow$
      & $\text{A}@100\uparrow$
      & $\text{A}@500\uparrow$
      & $\psi_{\text{aj}}\uparrow$
      & $\psi_{\text{pa}}\uparrow$
      & $\psi_{\text{oa}}\uparrow$
      & $\delta_{\text{mte}}\downarrow$
      \\
      \midrule

      GT
      & Raw sensor
      & 44.7
      & 32.4
      & 70.4
      & 91.4
      & 49.1
      & 60.4
      & 89.1
      & 8.2
      \\

      GT
      & DUSt3R (Estimated)
      & 44.7
      & 32.4
      & 70.4
      & 91.4
      & 74.4
      & 85.3
      & 89.6
      & 3.0
      \\

      VGGT-$\Omega$ (Estimated, aligned)
      & VGGT-$\Omega$ (Estimated)
      & 59.2
      & 68.4
      & 68.5
      & 89.8
      & 73.4
      & 84.6
      & 89.5
      & 2.8
      \\

      \bottomrule
    \end{tabular}
  }
  \end{center}
\end{table}

\subsection{Robustness for Estimated Camera Parameters and Depths}
\label{sec:robustness_cam_depth}
Table~\ref{tab:estimated_camera_depth} compares the synchronization and 3D tracking performance of our SyncTAP on the DexYCB dataset for different combinations of camera and depth sources. For depth sources, we compared (i) raw sensor depth given in DexYCB dataset, (ii) DUSt3R-estimated depth~\citep{wang2024dust3r}, and (iii) VGGT-$\Omega$-estimated depth~\citep{wang2026vggtomega}. For camera parameter sources, we compared (i) Ground-Truth camera parameters given in DexYCB dataset and (ii) VGGT-$\Omega$-estimated camera parameters. Because  VGGT-$\Omega$-estimated camera parameters and GT 3D trajectories are defined in different 3D world coordinates, we apply a 7-DoF similarity transformation to align the two coordinates in order to evaluate the quantitative 3D tracking performance.

As shown in Table~\ref{tab:estimated_camera_depth}, the synchronization performance of our SyncTAP is independent of depth sources and remains robust even with (reasonably) estimated camera parameters. On the other hand, the 3D tracking performance of our SyncTAP reflects the quality of the input depths and remains robust even with (reasonably) estimated cameras and depths. Note that replacing only depth source does not change the synchronization performance because the fundamental matrix used for synchronization depends on camera parameters but not depth. Input depth quality affects only the 3D tracking performance. Since the raw sensor depth given in DexYCB dataset contains many holes and noise, the 3D tracking performance with the raw sensor depth degrades much more than that with the estimated DUSt3R depth or the estimated VGGT-$\Omega$ depth.

\begin{table}[t]
  \caption{
    \textbf{Synchronization and 3D tracking robustness for varying time offset amounts $\sigma_\tau$ on MV-Kubric2 dataset.} For synchronization performance, \textbf{Bold}: best and \underline{underline}: second-best are marked among only synchronization methods.
  }
  \label{tab:offsetstd_kubric}
  \begin{center}
  \setlength{\tabcolsep}{3.2pt}
  \resizebox{\textwidth}{!}{%
    \begin{tabular}{c l *{5}{c} *{4}{c}}
      \toprule
      \multirow{2}{*}{$\sigma_\tau$ (frames)}
      & \multirow{2}{*}{Method}
      & \multicolumn{5}{c}{\textbf{Synchronization}}
      & \multicolumn{4}{c}{\textbf{3D Tracking}} \\
      \cmidrule(lr){3-7} \cmidrule(lr){8-11}
      &
      & $\delta_{\text{mean}}$ $\downarrow$
      & $\delta_{\text{median}}$ $\downarrow$
      & $\delta_{\text{std}}$ $\downarrow$
      & $\text{A}@100$ $\uparrow$
      & $\text{A}@500$ $\uparrow$
      & $\psi_{\text{aj}}$ $\uparrow$
      & $\psi_{\text{pa}}$ $\uparrow$
      & $\psi_{\text{oa}}$ $\uparrow$
      & $\delta_{\text{mte}}$ $\downarrow$ \\
      \midrule

      \multirow{4}{*}{0 (Sync.)}
      & No Sync. + MVTracker~\citep{rajivc2025multi}
      & 0.0 & 0.0 & 0.0 & 100.0 & 100.0
      & \textbf{72.0} & \textbf{82.7} & 91.1 & \textbf{8.9} \\
      & MASt3R~\citep{leroy2024grounding} + MVTracker~\citep{rajivc2025multi}
      & 151.6 & 151.6 & 75.5 & 47.5 & 76.7
      & 61.0 & 73.7 & 85.9 & 14.8 \\
      & VisualSync~\citep{liu2025visualsync} + MVTracker~\citep{rajivc2025multi}
      & \underline{41.5} & \underline{37.1} & \underline{29.1} & \underline{69.0} & \underline{92.2}
      & 67.9 & 79.0 & 89.8 & 10.8 \\
      & No Sync. + MVTracker (re-trained) & 0.0 & 0.0 & 0.0 & 100.0 & 100.0 & \underline{71.5} & \underline{82.0} & \underline{91.9} & \underline{9.4} \\
      & MASt3R + MVTracker (re-trained) & 151.6 & 151.6 & 75.5 & 47.5 & 76.7 & 61.6 & 74.2 & 87.4 & 14.5 \\
      & VisualSync + MVTracker (re-trained) & \underline{41.5} & \underline{37.1} & \underline{29.1} & \underline{69.0} & \underline{92.2} & 67.9 & 79.0 & 90.7 & 10.8 \\
      & \textbf{SyncTAP (Ours)}
      & \textbf{16.9} & \textbf{16.2} & \textbf{6.5} & \textbf{85.7} & \textbf{97.1}
      & 69.8 & 79.4 & \textbf{92.7} & 10.5 \\
      \midrule

      \multirow{4}{*}{2}
      & No Sync. + MVTracker~\citep{rajivc2025multi}
      & 139.9 & 131.5 & 75.6 & 24.2 & 70.4
      & 59.0 & \underline{74.9} & 82.5 & 14.2 \\
      & MASt3R~\citep{leroy2024grounding} + MVTracker~\citep{rajivc2025multi}
      & 138.9 & 123.5 & 77.6 & 48.6 & 78.9
      & 57.2 & 72.7 & 82.5 & 15.2 \\
      & VisualSync~\citep{liu2025visualsync} + MVTracker~\citep{rajivc2025multi}
      & \underline{49.9} & \underline{46.2} & \underline{31.7} & \underline{63.3} & \underline{91.0}
      & 60.0 & \underline{74.9} & 84.1 & 13.6 \\
      & No Sync. + MVTracker (re-trained) & 139.9 & 131.5 & 75.6 & 24.2 & 70.4 & 58.3 & 74.4 & 82.7 & 14.8 \\
      & MASt3R + MVTracker (re-trained) & 138.9 & 123.5 & 77.6 & 48.6 & 78.9 & 59.8 & 74.3 & 84.9 & 14.1 \\
      & VisualSync + MVTracker (re-trained) & \underline{49.9} & \underline{46.2} & \underline{31.7} & \underline{63.3} & \underline{91.0} & \underline{63.2} & \textbf{77.0} & \underline{86.9} & \textbf{11.9} \\
      & \textbf{SyncTAP (Ours)}
      & \textbf{21.1} & \textbf{18.9} & \textbf{10.9} & \textbf{81.4} & \textbf{96.1}
      & \textbf{65.7} & \textbf{77.0} & \textbf{90.6} & \underline{12.1} \\
      \midrule

      \multirow{4}{*}{5}
      & No Sync. + MVTracker~\citep{rajivc2025multi}
      & 351.1 & 325.3 & 188.7 & 9.9 & 39.3
      & 51.6 & 70.6 & 76.8 & 20.4 \\
      & MASt3R~\citep{leroy2024grounding} + MVTracker~\citep{rajivc2025multi}
      & 157.0 & 147.6 & 79.2 & 40.0 & 74.7
      & 50.8 & 69.6 & 77.3 & 20.3 \\
      & VisualSync~\citep{liu2025visualsync} + MVTracker~\citep{rajivc2025multi}
      & \underline{94.4} & \underline{73.3} & \underline{71.7} & \underline{56.9} & \underline{85.0}
      & 52.8 & 71.1 & 78.4 & 19.8 \\
      & No Sync. + MVTracker (re-trained) & 351.1 & 325.3 & 188.7 & 9.9 & 39.3 & 50.3 & 70.6 & 76.0 & 20.8 \\
      & MASt3R + MVTracker (re-trained) & 157.0 & 147.6 & 79.2 & 40.0 & 74.7 & 54.8 & 72.3 & 81.1 & \underline{16.5} \\
      & VisualSync + MVTracker (re-trained) & \underline{94.4} & \underline{73.3} & \underline{71.7} & \underline{56.9} & \underline{85.0} & \underline{58.2} & \textbf{74.3} & \underline{83.4} & \textbf{15.8} \\
      & \textbf{SyncTAP (Ours)}
      & \textbf{30.2} & \textbf{25.4} & \textbf{18.2} & \textbf{73.3} & \textbf{94.1}
      & \textbf{62.0} & \underline{73.6} & \textbf{90.2} & \textbf{15.8} \\
      \midrule

      \multirow{4}{*}{10}
      & No Sync. + MVTracker~\citep{rajivc2025multi}
      & 594.4 & 612.4 & 254.2 & 7.0 & 23.6
      & 45.2 & 66.0 & 72.2 & 27.4 \\
      & MASt3R~\citep{leroy2024grounding} + MVTracker~\citep{rajivc2025multi}
      & 324.0 & 298.2 & 198.1 & 28.2 & 55.4
      & 46.2 & 67.9 & 73.5 & 21.9 \\
      & VisualSync~\citep{liu2025visualsync} + MVTracker~\citep{rajivc2025multi}
      & \underline{195.8} & \underline{142.6} & \underline{163.2} & \underline{42.5} & \underline{70.7}
      & 47.5 & 68.2 & 75.0 & 20.9 \\
      & No Sync. + MVTracker (re-trained) & 594.4 & 612.4 & 254.2 & 7.0 & 23.6 & 43.6 & 66.2 & 71.0 & 27.2 \\
      & MASt3R + MVTracker (re-trained) & 324.0 & 298.2 & 198.1 & 28.2 & 55.4 & 49.1 & 69.6 & 76.8 & \underline{20.8} \\
      & VisualSync + MVTracker (re-trained) & \underline{195.8} & \underline{142.6} & \underline{163.2} & \underline{42.5} & \underline{70.7} & \underline{52.4} & \textbf{71.1} & \underline{80.1} & \textbf{18.2} \\
      & \textbf{SyncTAP (Ours)}
      & \textbf{53.9} & \textbf{37.2} & \textbf{44.4} & \textbf{64.1} & \textbf{89.6}
      & \textbf{58.4} & \underline{70.8} & \textbf{89.7} & \textbf{18.2} \\
      \midrule

      \multirow{4}{*}{15}
      & No Sync. + MVTracker~\citep{rajivc2025multi}
      & 718.2 & 772.1 & 236.2 & 7.2 & 19.2
      & 43.2 & 64.2 & 70.0 & 32.0 \\
      & MASt3R~\citep{leroy2024grounding} + MVTracker~\citep{rajivc2025multi}
      & 392.6 & 317.3 & 249.0 & 22.2 & 48.0
      & 44.5 & 67.1 & 71.9 & 24.5 \\
      & VisualSync~\citep{liu2025visualsync} + MVTracker~\citep{rajivc2025multi}
      & \underline{279.5} & \underline{211.8} & \underline{218.2} & \underline{35.0} & \underline{62.6}
      & 45.4 & 67.1 & 73.4 & 22.8 \\
      & No Sync. + MVTracker (re-trained) & 718.2 & 772.1 & 236.2 & 7.2 & 19.2 & 41.2 & 64.6 & 68.5 & 32.7 \\
      & MASt3R + MVTracker (re-trained) & 392.6 & 317.3 & 249.0 & 22.2 & 48.0 & 47.2 & 68.8 & 75.3 & 22.9 \\
      & VisualSync + MVTracker (re-trained) & \underline{279.5} & \underline{211.8} & \underline{218.2} & \underline{35.0} & \underline{62.6} & \underline{50.0} & \underline{69.7} & \underline{78.7} & \underline{20.4} \\
      & \textbf{SyncTAP (Ours)}
      & \textbf{72.0} & \textbf{54.4} & \textbf{54.2} & \textbf{58.7} & \textbf{87.1}
      & \textbf{57.4} & \textbf{69.9} & \textbf{89.3} & \textbf{20.2} \\
      \bottomrule
    \end{tabular}
    }
  \end{center}
\end{table}
\begin{table}[t]
  \caption{
    \textbf{Synchronization and 3D tracking robustness for varying time offset amounts $\sigma_\tau$ on CMU Panoptic Studio dataset.} For synchronization performance, \textbf{Bold}: best and \underline{underline}: second-best are marked among only synchronization methods.
  }
  \label{tab:offsetstd_panoptic}
  \begin{center}
  \setlength{\tabcolsep}{3.2pt}
  \resizebox{\textwidth}{!}{%
    \begin{tabular}{c l *{5}{c} *{4}{c}}
      \toprule
      \multirow{2}{*}{$\sigma_\tau$ (frames)}
      & \multirow{2}{*}{Method}
      & \multicolumn{5}{c}{\textbf{Synchronization}}
      & \multicolumn{4}{c}{\textbf{3D Tracking}} \\
      \cmidrule(lr){3-7} \cmidrule(lr){8-11}
      &
      & $\delta_{\text{mean}}$ $\downarrow$
      & $\delta_{\text{median}}$ $\downarrow$
      & $\delta_{\text{std}}$ $\downarrow$
      & $\text{A}@100$ $\uparrow$
      & $\text{A}@500$ $\uparrow$
      & $\psi_{\text{aj}}$ $\uparrow$
      & $\psi_{\text{pa}}$ $\uparrow$
      & $\psi_{\text{oa}}$ $\uparrow$
      & $\delta_{\text{mte}}$ $\downarrow$ \\
      \midrule

      \multirow{4}{*}{0 (Sync.)}
      & No Sync. + MVTracker~\citep{rajivc2025multi}
      & 0.0 & 0.0 & 0.0 & 100.0 & 100.0
      & 81.4 & \textbf{98.0} & 85.6 & \textbf{2.2} \\
      & MASt3R~\citep{leroy2024grounding} + MVTracker~\citep{rajivc2025multi}
      & 298.1  & 322.2 & 145.3  & 13.4 & 55.1
      & 67.4 & 88.3 & 78.0 & 5.2 \\
      & VisualSync~\citep{liu2025visualsync} + MVTracker~\citep{rajivc2025multi}
      & \underline{161.1} & \underline{155.6} & \underline{48.6} & \underline{55.1} & \underline{77.2}
      & 72.0 & 91.7 & 79.7 & 3.9 \\
      & No Sync. + MVTracker (re-trained) & 0.0 & 0.0 & 0.0 & 100.0 & 100.0 & \textbf{84.9} & \underline{97.7} & \textbf{89.3} & \underline{2.4} \\
      & MASt3R + MVTracker (re-trained) & 298.1 & 322.2 & 145.3 & 13.4 & 55.1 & 71.9 & 89.3 & 83.6 & 4.7 \\
      & VisualSync + MVTracker (re-trained) & \underline{161.1} & \underline{155.6} & \underline{48.6} & \underline{55.1} & \underline{77.2} & 76.5 & 92.3 & 84.7 & 3.8 \\
      & \textbf{SyncTAP (Ours)}
      & \textbf{7.0} & \textbf{5.1} & \textbf{3.4} & \textbf{94.3} & \textbf{98.9}
      & \underline{84.4} & 97.2 & \underline{89.1} & \underline{2.4} \\
      \midrule

      \multirow{4}{*}{2}
      & No Sync. + MVTracker~\citep{rajivc2025multi}
      & 55.6 & 50.0 & 27.0 & 43.1 & 88.0
      & 75.5 & \underline{96.5} & 81.3 & \textbf{2.6} \\
      & MASt3R~\citep{leroy2024grounding} + MVTracker~\citep{rajivc2025multi}
      & 329.6 & 388.9 & 150.2 & 11.6 & 45.3
      & 60.9 & 85.8 & 74.3 & 5.2 \\
      & VisualSync~\citep{liu2025visualsync} + MVTracker~\citep{rajivc2025multi}
      & \underline{164.8} & \underline{166.7} & \underline{52.2} & \underline{48.6} & \underline{74.5}
      & 68.1 & 91.5 & 76.2 & 4.0 \\
      & No Sync. + MVTracker (re-trained) & 55.6 & 50.0 & 27.0 & 43.1 & 88.0 & \underline{79.5} & \textbf{96.6} & \underline{85.4} & \textbf{2.6} \\
      & MASt3R + MVTracker (re-trained) & 329.6 & 388.9 & 150.2 & 11.6 & 45.3 & 69.1 & 89.4 & 81.2 & 4.6 \\
      & VisualSync + MVTracker (re-trained) & \underline{164.8} & \underline{166.7} & \underline{52.2} & \underline{48.6} & \underline{74.5} & 74.4 & 92.1 & 83.5 & 3.9 \\
      & \textbf{SyncTAP (Ours)}
      & \textbf{6.7} & \textbf{6.1} & \textbf{3.9} & \textbf{92.8} & \textbf{98.6}
      & \textbf{80.5} & \underline{96.5} & \textbf{86.8} & \underline{2.7} \\
      \midrule

      \multirow{4}{*}{5}
      & No Sync. + MVTracker~\citep{rajivc2025multi}
      & 140.7 & 133.3 & 70.6 & 19.0 & 69.2
      & 69.5 & \underline{94.8} & 76.8 & \underline{3.2} \\
      & MASt3R~\citep{leroy2024grounding} + MVTracker~\citep{rajivc2025multi}
      & 285.2 & 316.7 & 137.2 & 16.7 & 58.7
      & 62.3 & 90.3 & 72.9 & 4.2 \\
      & VisualSync~\citep{liu2025visualsync} + MVTracker~\citep{rajivc2025multi}
      & \underline{151.9} & \underline{127.8} & \underline{75.0} & \underline{44.9}& \underline{77.3}
      & 60.1 & 87.8 & 71.9 & 4.9 \\
      & No Sync. + MVTracker (re-trained) & 140.7 & 133.3 & 70.6 & 19.0 & 69.2 & \underline{72.3} & 94.5 & 79.8 & \underline{3.2} \\
      & MASt3R + MVTracker (re-trained) & 285.2 & 316.7 & 137.2 & 16.7 & 58.7 & 68.4 & 91.3 & 79.0 & 4.0 \\
      & VisualSync + MVTracker (re-trained) & \underline{151.9} & \underline{127.8} & \underline{75.0} & \underline{44.9} & \underline{77.3} & 69.4 & 90.9 & \underline{80.6} & 4.1 \\
      & \textbf{SyncTAP (Ours)}
      & \textbf{9.7} & \textbf{7.1} & \textbf{5.9} & \textbf{90.7} & \textbf{98.1}
      & \textbf{77.8} & \textbf{95.1} & \textbf{86.3} & \textbf{3.0} \\
      \midrule

      \multirow{4}{*}{10}
      & No Sync. + MVTracker~\citep{rajivc2025multi}
      & 288.9 & 283.3 & 131.5 & 8.8 & 41.2
      & 60.7 & \underline{87.9} & 70.5 & 6.0 \\
      & MASt3R~\citep{leroy2024grounding} + MVTracker~\citep{rajivc2025multi}
      & 435.2 & 350.0 & 252.9 & 22.7 & 44.6
      & 58.5 & 87.2 & 70.5 & 5.6 \\
      & VisualSync~\citep{liu2025visualsync} + MVTracker~\citep{rajivc2025multi}
      & \underline{183.3} & \underline{177.8} & \underline{110.7} & \underline{35.2} & \underline{65.6}
      & 54.5 & 83.8 & 66.3 & 6.1 \\
      & No Sync. + MVTracker (re-trained) & 288.9 & 283.3 & 131.5 & 8.8 & 41.2 & 62.5 & 87.1 & 73.3 & 6.1 \\
      & MASt3R + MVTracker (re-trained) & 435.2 & 350.0 & 252.9 & 22.7 & 44.6 & \underline{64.4} & 87.3 & \underline{77.5} & \underline{5.3} \\
      & VisualSync + MVTracker (re-trained) & \underline{183.3} & \underline{177.8} & \underline{110.7} & \underline{35.2} & \underline{65.6} & 60.1 & 85.4 & 75.3 & 5.5 \\
      & \textbf{SyncTAP (Ours)}
      & \textbf{28.1} & \textbf{19.6} & \textbf{23.2} & \textbf{70.0} & \textbf{94.1}
      & \textbf{69.6} & \textbf{88.7} & \textbf{85.5} & \textbf{4.2} \\
      \midrule

      \multirow{4}{*}{12.5}
      & No Sync. + MVTracker~\citep{rajivc2025multi}
      & 361.1 & 355.6 & 163.6 & 8.3 & 33.4
      & 56.9 & \underline{84.1} & 67.6 & 7.8 \\
      & MASt3R~\citep{leroy2024grounding} + MVTracker~\citep{rajivc2025multi}
      & 479.6 & 511.1 & 209.7 & 14.4 & 42.0
      & 53.0 & 81.6 & 66.2 & 7.6 \\
      & VisualSync~\citep{liu2025visualsync} + MVTracker~\citep{rajivc2025multi}
      & \underline{168.5} & \underline{166.7} & \underline{89.2} & \underline{31.5} & \underline{67.8}
      & 51.7 & 80.6 & 65.0 & 7.0 \\
      & No Sync. + MVTracker (re-trained) & 361.1 & 355.6 & 163.6 & 8.3 & 33.4 & 59.3 & 83.6 & 70.8 & 7.9 \\
      & MASt3R + MVTracker (re-trained) & 479.6 & 511.1 & 209.7 & 14.4 & 42.0 & 57.5 & 83.1 & 71.4 & 7.3 \\
      & VisualSync + MVTracker (re-trained) & \underline{168.5} & \underline{166.7} & \underline{89.2} & \underline{31.5} & \underline{67.8} & \underline{59.6} & 83.4 & \underline{76.6} & \underline{6.0} \\
      & \textbf{SyncTAP (Ours)}
      & \textbf{29.4} & \textbf{27.5} & \textbf{18.3} & \textbf{70.9} & \textbf{94.0}
      & \textbf{67.7} & \textbf{86.5} & \textbf{85.4} & \textbf{4.4} \\
      \midrule

      \multirow{4}{*}{15}
      & No Sync. + MVTracker~\citep{rajivc2025multi}
      & 416.7 & 422.2 & 182.1 & 7.4 & 28.0
      & 55.8 & \underline{81.8} & 66.7 & 8.8 \\
      & MASt3R~\citep{leroy2024grounding} + MVTracker~\citep{rajivc2025multi}
      & 529.6 & 561.1 & 269.0 & 9.7 & 38.1
      & 50.0 & 78.7 & 63.7 & 8.5 \\
      & VisualSync~\citep{liu2025visualsync} + MVTracker~\citep{rajivc2025multi}
      & \underline{350.0} & \underline{416.7} & \underline{128.5} & \underline{31.5} & \underline{56.0}
      & 52.0 & 79.4 & 65.0 & 8.6 \\
      & No Sync. + MVTracker (re-trained) & 416.7 & 422.2 & 182.1 & 7.4 & 28.0 & \underline{57.1} & 80.7 & 69.3 & 9.0 \\
      & MASt3R + MVTracker (re-trained) & 529.6 & 561.1 & 269.0 & 9.7 & 38.1 & 54.9 & 80.7 & 70.4 & \underline{7.9} \\
      & VisualSync + MVTracker (re-trained) & \underline{350.0} & \underline{416.7} & \underline{128.5} & \underline{31.5} & \underline{56.0} & 56.4 & 80.5 & \underline{72.4} & 8.1 \\
      & \textbf{SyncTAP (Ours)}
      & \textbf{110.5} & \textbf{114.9} & \textbf{68.8} & \textbf{49.5} & \textbf{77.7}
      & \textbf{61.3} & \textbf{82.6} & \textbf{81.6} & \textbf{5.7} \\
      \bottomrule
    \end{tabular}
  }
  \end{center}
\end{table}
\begin{table}[t]
  \caption{
    \textbf{Synchronization and 3D tracking robustness for varying time offset amounts $\sigma_\tau$ on DexYCB dataset.} For synchronization performance, \textbf{Bold}: best and \underline{underline}: second-best are marked among only synchronization methods.
  }
  \label{tab:offsetstd_dexycb}
  \begin{center}
  \setlength{\tabcolsep}{3.2pt}
  \resizebox{\textwidth}{!}{%
    \begin{tabular}{c l *{5}{c} *{4}{c}}
      \toprule
      \multirow{2}{*}{$\sigma_\tau$ (frames)}
      & \multirow{2}{*}{Method}
      & \multicolumn{5}{c}{\textbf{Synchronization}}
      & \multicolumn{4}{c}{\textbf{3D Tracking}} \\
      \cmidrule(lr){3-7} \cmidrule(lr){8-11}
      &
      & $\delta_{\text{mean}}$ $\downarrow$
      & $\delta_{\text{median}}$ $\downarrow$
      & $\delta_{\text{std}}$ $\downarrow$
      & $\text{A}@100$ $\uparrow$
      & $\text{A}@500$ $\uparrow$
      & $\psi_{\text{aj}}$ $\uparrow$
      & $\psi_{\text{pa}}$ $\uparrow$
      & $\psi_{\text{oa}}$ $\uparrow$
      & $\delta_{\text{mte}}$ $\downarrow$ \\
      \midrule

      \multirow{4}{*}{0 (Sync.)}
      & No Sync. + MVTracker~\citep{rajivc2025multi}
      & 0.0 & 0.0 & 0.0 & 100.0 & 100.0
      & \textbf{79.3} & \textbf{88.3} & \underline{89.5} & \textbf{2.08} \\
      & MASt3R~\citep{leroy2024grounding} + MVTracker~\citep{rajivc2025multi}
      & 133.3 & 130.0 & 64.8 & 31.7 & 80.0
      & 75.2 & 84.8 & 87.3 & 3.20 \\
      & VisualSync~\citep{liu2025visualsync} + MVTracker~\citep{rajivc2025multi}
      & \textbf{26.7} & \textbf{10.0} & \underline{33.0} & \underline{68.3} & \underline{93.8}
      & \underline{78.3} & \underline{87.4} & 88.9 & \underline{2.53} \\
      & No Sync. + MVTracker (re-trained) & 0.0 & 0.0 & 0.0 & 100.0 & 100.0 & 74.7 & 84.9 & 88.2 & 3.35 \\
      & MASt3R + MVTracker (re-trained) & 133.3 & 130.0 & 64.8 & 31.7 & 80.0 & 71.5 & 82.4 & 87.1 & 4.03 \\
      & VisualSync + MVTracker (re-trained) & \textbf{26.7} & \textbf{10.0} & \underline{33.0} & \underline{68.3} & \underline{93.8} & 74.2 & 84.5 & 88.1 & 3.46 \\
      & \textbf{SyncTAP (Ours)}
      & \underline{39.1} & \underline{36.4} & \textbf{16.1} & \textbf{73.8} & \textbf{94.0}
      & 78.2 & 84.8 & \textbf{93.0} & 3.31 \\
      \midrule

      \multirow{4}{*}{1}
      & No Sync. + MVTracker~\citep{rajivc2025multi}
      & 86.7 & 70.0 & 50.6 & 36.7 & 81.2
      & \underline{72.0} & \underline{85.6} & 84.1 & \textbf{1.88} \\
      & MASt3R~\citep{leroy2024grounding} + MVTracker~\citep{rajivc2025multi}
      & 183.3 & 170.0 & 60.3 & 23.3 & 73.0
      & 69.5 & 83.1 & 83.2 & 2.78 \\
      & VisualSync~\citep{liu2025visualsync} + MVTracker~\citep{rajivc2025multi}
      & \underline{46.7} & \underline{40.0} & \underline{45.2} & \underline{66.7} & \underline{88.3}
      & 71.9 & \textbf{85.8} & 83.6 & \underline{2.57} \\
      & No Sync. + MVTracker (re-trained) & 86.7 & 70.0 & 50.6 & 36.7 & 81.2 & 69.4 & 82.4 & \underline{85.5} & 3.38 \\
      & MASt3R + MVTracker (re-trained) & 183.3 & 170.0 & 60.3 & 23.3 & 73.0 & 65.6 & 80.3 & 83.3 & 3.98 \\
      & VisualSync + MVTracker (re-trained) & \underline{46.7} & \underline{40.0} & \underline{45.2} & \underline{66.7} & \underline{88.3} & 69.3 & 83.0 & 84.8 & 3.29 \\
      & \textbf{SyncTAP (Ours)}
      & \textbf{36.3} & \textbf{26.1} & \textbf{21.1} & \textbf{73.1} & \textbf{93.7}
      & \textbf{75.6} & 84.2 & \textbf{91.1} & 3.21 \\
      \midrule

      \multirow{4}{*}{2}
      & No Sync. + MVTracker~\citep{rajivc2025multi}
      & 150.0 & 150.0 & 70.4 & 26.7 & 70.0
      & 69.6 & 84.3 & 82.3 & \textbf{2.63} \\
      & MASt3R~\citep{leroy2024grounding} + MVTracker~\citep{rajivc2025multi}
      & 223.3 & 210.0 & 84.1 & 13.3 & 64.5
      & 67.2 & 81.7 & 81.1 & 3.60 \\
      & VisualSync~\citep{liu2025visualsync} + MVTracker~\citep{rajivc2025multi}
      & \underline{86.7} & \textbf{40.0} & \underline{73.8} & \underline{58.3} & \underline{83.8}
      & \underline{70.4} & \textbf{85.5} & 82.5 & \textbf{2.63} \\
      & No Sync. + MVTracker (re-trained) & 150.0 & 150.0 & 70.4 & 26.7 & 70.0 & 67.1 & 81.6 & \underline{83.9} & 3.61 \\
      & MASt3R + MVTracker (re-trained) & 223.3 & 210.0 & 84.1 & 13.3 & 64.5 & 65.3 & 81.1 & 82.3 & 3.69 \\
      & VisualSync + MVTracker (re-trained) & \underline{86.7} & \textbf{40.0} & \underline{73.8} & \underline{58.3} & \underline{83.8} & 68.7 & 83.0 & 83.7 & 3.52 \\
      & \textbf{SyncTAP (Ours)}
      & \textbf{42.2} & \underline{44.8} & \textbf{24.2} & \textbf{74.3} & \textbf{92.8}
      & \textbf{74.4} & \underline{85.0} & \textbf{89.4} & \underline{3.16} \\
      \midrule

      \multirow{4}{*}{3}
      & No Sync. + MVTracker~\citep{rajivc2025multi}
      & 193.3 & 190.0 & 57.1 & 20.0 & 61.5
      & \underline{67.4} & 82.7 & 80.6 & 3.22 \\
      & MASt3R~\citep{leroy2024grounding} + MVTracker~\citep{rajivc2025multi}
      & 233.3 & 230.0 & 112.5 & 18.3 & 62.0
      & 66.4 & 82.2 & 79.0 & 3.37 \\
      & VisualSync~\citep{liu2025visualsync} + MVTracker~\citep{rajivc2025multi}
      & \underline{133.3} & \underline{100.0} & \underline{100.8} & \underline{45.0} & \underline{73.7}
      & 67.2 & \underline{83.4} & 79.7 & \underline{2.98} \\
      & No Sync. + MVTracker (re-trained) & 193.3 & 190.0 & 57.1 & 20.0 & 61.5 & 65.5 & 81.4 & 82.1 & 3.53 \\
      & MASt3R + MVTracker (re-trained) & 233.3 & 230.0 & 112.5 & 18.3 & 62.0 & 64.4 & 81.1 & 80.7 & 3.64 \\
      & VisualSync + MVTracker (re-trained) & \underline{133.3} & \underline{100.0} & \underline{100.8} & \underline{45.0} & \underline{73.7} & 66.8 & 82.2 & \underline{82.4} & 3.33 \\
      & \textbf{SyncTAP (Ours)}
      & \textbf{44.7} & \textbf{32.4} & \textbf{33.3} & \textbf{70.4} & \textbf{91.4}
      & \textbf{74.4} & \textbf{85.3} & \textbf{89.6} & \textbf{2.95} \\
      \midrule

      \multirow{4}{*}{5}
      & No Sync. + MVTracker~\citep{rajivc2025multi}
      & 216.7 & 220.0 & 50.6 & 18.3 & 57.2
      & \underline{65.7} & 82.1 & 78.8 & 3.41 \\
      & MASt3R~\citep{leroy2024grounding} + MVTracker~\citep{rajivc2025multi}
      & 256.7 & 250.0 & 134.4 & 18.3 & 56.8
      & 65.0 & 81.7 & 78.7 & 3.65 \\
      & VisualSync~\citep{liu2025visualsync} + MVTracker~\citep{rajivc2025multi}
      & \underline{126.7} & \underline{100.0} & \underline{111.5} & \underline{48.3} & \underline{75.7}
      & 64.9 & \underline{82.8} & 78.1 & \textbf{3.13} \\
      & No Sync. + MVTracker (re-trained) & 216.7 & 220.0 & 50.6 & 18.3 & 57.2 & 64.5 & 80.6 & \underline{81.9} & 3.73 \\
      & MASt3R + MVTracker (re-trained) & 256.7 & 250.0 & 134.4 & 18.3 & 56.8 & 62.2 & 80.4 & 79.0 & 3.85 \\
      & VisualSync + MVTracker (re-trained) & \underline{126.7} & \underline{100.0} & \underline{111.5} & \underline{48.3} & \underline{75.7} & 65.3 & 82.0 & 80.6 & 3.42 \\
      & \textbf{SyncTAP (Ours)}
      & \textbf{53.1} & \textbf{59.2} & \textbf{26.4} & \textbf{63.8} & \textbf{89.2}
      & \textbf{73.0} & \textbf{84.5} & \textbf{89.0} & \underline{3.19} \\
      \bottomrule
    \end{tabular}
  }
  \end{center}
\end{table}

\subsection{Robustness for Varying Time Offset Amounts}
\label{sec:offsetstd_baselines}
Table~\ref{tab:offsetstd_kubric},~\ref{tab:offsetstd_panoptic}, and~\ref{tab:offsetstd_dexycb} compare the synchronization performance and the 3D tracking performance against baseline methods across various ground-truth time offset standard deviations $\sigma_\tau$ on the MV-Kubric2 dataset, CMU Panoptic Studio dataset, and DexYCB dataset, respectively. Although our SyncTAP is trained only with $\sigma_\tau=5$ on the 12 fps MV-Kubric2 dataset, it achieves consistently accurate sub-frame level time offset estimation, maintaining a mean error $\delta_{\text{mean}} \le 72$ \textit{ms} ($<1$ frame)  regardless of varying levels of unsynchronization. In contrast, baseline methods such as MASt3R~\citep{leroy2024grounding} and VisualSync~\citep{liu2025visualsync} suffer from severe performance degradation for larger $\sigma_\tau$, where our SyncTAP reduces $\delta_{\text{mean}}$ by 74.2\% against the SOTA visual-based synchronization method VisualSync~\citep{liu2025visualsync} at an extreme unsynchronization level of $\sigma_\tau=15$ on the MV-Kubric2 dataset. The positive effect of our SyncTAP becomes larger over baselines in highly unsynchronized settings. In the MV-Kubric2 and DexYCB dataset, other baselines show the degradation of the 3D tracking performance rapidly for larger $\sigma_\tau$, but our SyncTAP robustly performs 3D tracking with less drop. Furthermore, for perfectly synchronized videos ($\sigma_\tau=0$), our SyncTAP estimates time offsets well to be nearly zero, ensuring that our framework robustly performs 2D/3D tracking regardless of whether the multi-view input videos are initially synchronized or not.

The 2nd-order Taylor series approximation in our EpiInit module is a local approximation which works well only near the current estimate of time offsets. As shown in~\ref{sec:epiinititer}, for large time offsets, we empirically found that time offset estimation by the 2nd-order Taylor series approximation well converges via \textit{iterative} EpiInit procedure as long as sufficient temporal overlaps across views remain to make valid trajectory point pairs. The iterative procedure within our EpiInit module and the iterative refinement between our EpiRef and STCV attention module make our SyncTAP be robust for large $\sigma_\tau$.

\begin{table}[t]
  \caption{
    \textbf{Impact of the number of query points $N$ on MV-Kubric2 dataset.}
  }
  \label{tab:num_queries_kubric}
  \begin{center}
  \setlength{\tabcolsep}{4pt}
  \resizebox{\linewidth}{!}{%
    \begin{tabular}{c *{4}{c} *{5}{c} c}
      \toprule
      \multirow{2}{*}{$N$ (queries)}
      & \multicolumn{4}{c}{\textbf{3D Tracking}}
      & \multicolumn{5}{c}{\textbf{Synchronization}}
      & \multirow{2}{*}{Runtime (s) $\downarrow$} \\
      \cmidrule(lr){2-5} \cmidrule(lr){6-10}
        & 3D $\psi_{\text{aj}}$ $\uparrow$ & 3D $\psi_{\text{pa}}$ $\uparrow$ & 3D $\psi_{\text{oa}}$ $\uparrow$ & $\delta_{\text{mte}}$ $\downarrow$
        & $\delta_{\text{mean}}$ $\downarrow$ & $\delta_{\text{median}}$ $\downarrow$ & $\delta_{\text{std}}$ $\downarrow$
        & $\text{A}@100$ $\uparrow$ & $\text{A}@500$ $\uparrow$ & \\
      \midrule
      64   & 56.1 & 67.3 & 89.0 & 21.7 & 44.8 & 36.7 & 33.0 & 69.4 & 91.7 & 3.7  \\
      128  & 59.3 & 70.7 & 89.6 & 18.6 & 35.6 & 27.4 & 23.0 & 70.7 & 93.3 & 4.0  \\
      256  & 61.8 & 73.3 & 90.3 & 16.0 & 32.5 & 26.6 & 19.5 & 72.8 & 93.9 & 4.5  \\
      300 & 62.0 & 73.6 & 90.2 & 15.8 & \underline{30.2} & \underline{25.4} & \underline{18.2} & 73.3 & \underline{94.1} & 4.7 \\
      512  & 63.5 & 75.2 & \underline{90.5} & 14.4 & \textbf{26.9} & \textbf{25.0} & \textbf{16.6} & \textbf{75.6} & \textbf{94.8} & 5.9  \\
      1024 & \underline{64.3} & \underline{76.3} & 90.3 & \underline{13.4} & 38.4 & 28.9 & 28.1 & 74.3 & 93.4 & 7.7  \\
      2048 & \textbf{65.1} & \textbf{76.9} & \textbf{90.6} & \textbf{13.0} & 33.1 & 27.9 & 21.7 & \underline{74.8} & 93.9 & 11.0 \\
      \bottomrule
    \end{tabular}
  }
  \end{center}
\end{table}
\begin{table}[t]
  \caption{
    \textbf{Impact of the number of query points $N$ on CMU Panoptic Studio dataset.}
  }
  \label{tab:num_queries_panoptic}
  \begin{center}
  \setlength{\tabcolsep}{4pt}
  \resizebox{\linewidth}{!}{%
    \begin{tabular}{c *{4}{c} *{5}{c} c}
      \toprule
      \multirow{2}{*}{$N$ (queries)}
      & \multicolumn{4}{c}{\textbf{3D Tracking}}
      & \multicolumn{5}{c}{\textbf{Synchronization}}
      & \multirow{2}{*}{Runtime (s) $\downarrow$} \\
      \cmidrule(lr){2-5} \cmidrule(lr){6-10}
        & 3D $\psi_{\text{aj}}$ $\uparrow$ & 3D $\psi_{\text{pa}}$ $\uparrow$ & 3D $\psi_{\text{oa}}$ $\uparrow$ & $\delta_{\text{mte}}$ $\downarrow$
        & $\delta_{\text{mean}}$ $\downarrow$ & $\delta_{\text{median}}$ $\downarrow$ & $\delta_{\text{std}}$ $\downarrow$
        & $\text{A}@100$ $\uparrow$ & $\text{A}@500$ $\uparrow$ & \\
      \midrule
      64   & 60.8 & 82.5 & 79.3 & 5.9 & 118.5 & 103.3 & 94.8 & 46.6 & 75.4 & 5.2  \\
      128  & 64.9 & 84.3 & 84.3 & 5.3 & \underline{32.4}  & \underline{17.5}  & 28.9  & \underline{72.0} & 92.8 & 6.0  \\
      256  & 66.8 & 85.8 & \underline{85.0} & 4.7 & 32.5  & 21.2  & \underline{24.3}  & 71.4 & \underline{93.1} & 6.9  \\
      512  & \underline{66.9} & \underline{87.2} & 84.2 & \underline{4.3} & 47.7  & 25.7  & 45.4  & 61.8 & 89.2 & 8.6  \\
      1024 & \textbf{68.2} & \textbf{87.2} & \textbf{85.8} & \textbf{4.3} & \textbf{22.8}  & \textbf{16.1}  & \textbf{16.4}  & \textbf{78.2} & \textbf{95.6} & 12.6 \\
      \bottomrule
    \end{tabular}
  }
  \end{center}
\end{table}
\begin{table}[!t]
  \caption{
    \textbf{Impact of the number of query points $N$ on DexYCB dataset.}
  }
  \label{tab:num_queries_dexycb}
  \begin{center}
  \setlength{\tabcolsep}{4pt}
  \resizebox{\linewidth}{!}{%
    \begin{tabular}{c c *{9}{c} c}
      \toprule
      \multirow{2}{*}{$N$ (queries)}
      & \multirow{2}{*}{N$_{\text{valid}}$}
      & \multicolumn{4}{c}{\textbf{3D Tracking}}
      & \multicolumn{5}{c}{\textbf{Synchronization}}
      & \multirow{2}{*}{Runtime (s) $\downarrow$} \\
      \cmidrule(lr){3-6} \cmidrule(lr){7-11}
        &
        & 3D $\psi_{\text{aj}}$ $\uparrow$
        & 3D $\psi_{\text{pa}}$ $\uparrow$
        & 3D $\psi_{\text{oa}}$ $\uparrow$
        & $\delta_{\text{mte}}$ $\downarrow$
        & $\delta_{\text{mean}}$ $\downarrow$
        & $\delta_{\text{median}}$ $\downarrow$
        & $\delta_{\text{std}}$ $\downarrow$
        & $\text{A}@100$ $\uparrow$
        & $\text{A}@500$ $\uparrow$
        & \\
      \midrule

      64
        & 28
        & 71.8 & 82.6 & 89.6 & 3.3
        & 44.4 & 43.9 & \underline{21.7} & 68.7 & 91.1
        & 2.4 \\

      128
        & 49
        & 73.5 & 84.6 & 89.4 & 2.9
        & 44.1 & 42.0 & \textbf{19.7} & 70.1 & 91.5
        & 2.5 \\

      256
        & 97
        & 74.8 & 85.2 & \textbf{90.6} & 2.9
        & \textbf{39.9} & \textbf{34.3} & 24.7 & 69.9 & \textbf{92.8}
        & 2.9 \\

      512
        & 185
        & \underline{75.0} & \underline{85.5} & \underline{90.2} & \underline{2.8}
        & 52.6 & 37.2 & 32.8 & \underline{71.1} & 90.9
        & 3.7 \\

      1024
        & 360
        & \textbf{75.7} & \textbf{86.2} & 90.1 & \textbf{2.6}
        & \underline{41.5} & \underline{36.6} & 25.2 & \textbf{71.1} & \underline{92.7}
        & 5.1 \\

      \bottomrule
    \end{tabular}
  }
  \end{center}
\end{table}

\subsection{Impact of the Number of Queries (N)}
Table~\ref{tab:num_queries_kubric},~\ref{tab:num_queries_panoptic}, and~\ref{tab:num_queries_dexycb} show the impact of the number of query points $N$ on the 3D tracking performance, the synchronization performance, and the inference runtime in our MV-Kubric2 dataset, CMU Panoptic Studio dataset, and DexYCB dataset respectively. Our SyncTAP achieves consistently accurate synchronization accuracy across various values of $N$ even with as few as 64 trajectories ($N=64$) where even the number of valid (dynamic and co-visible) trajectories used for time offset estimation would be less than $N$.

The experiments demonstrate the robustness where, once a sufficient number of valid queries is available, our SyncTAP consistently achieves high synchronization accuracy independent of $N$. This is because, for input queries, we adopt the random query sampling where increasing $N$ mostly re-samples the same motions. That is, after saturation where a sufficient number of valid queries is available, increasing the number of queries brings redundancy as many trajectories describe the same motion of the same dynamic objects. Therefore, the synchronization performance based on dynamic trajectory pairs remains consistently high across all $N$ in our experiment.

On the other hand, unlike the synchronization performance, we found that the 3D tracking performance continues to improve with $N$. As noted in CoTracker~\citep{karaev2024cotracker}, spatial attention among query tracks allows reliable tracking information to be shared along spatial domain, so the 3D tracking performance keeps improving with abundant information as the number of queries increases.

\begin{table}[t]
  \caption{
    \textbf{Impact of the number of input views $V$ on MV-Kubric2 dataset.} \textbf{Bold}: best and \underline{underline}: second-best are marked among synchronization methods.
  }
  \label{tab:views_sync_kubric}
  \begin{center}
  \setlength{\tabcolsep}{4pt}
  \resizebox{\linewidth}{!}{%
    \begin{tabular}{c l *{5}{c} c}
      \toprule
      \multirow{2}{*}{$V$ (views)} & \multirow{2}{*}{Method}
      & \multicolumn{5}{c}{\textbf{Synchronization}} & \multirow{2}{*}{Runtime (s) $\downarrow$} \\
      \cmidrule(lr){3-7}
        & 
        & $\delta_{\text{mean}}$ $\downarrow$ & $\delta_{\text{median}}$ $\downarrow$ & $\delta_{\text{std}}$ $\downarrow$
        & $\text{A}@100$ $\uparrow$ & $\text{A}@500$ $\uparrow$ & \\
      \midrule
      \multirow{4}{*}{2}
      & GT offset       & 363.5          & 363.5          & 0.0            & 9.4           & 39.2           & -           \\
      & MASt3R~\citep{leroy2024grounding} + MVTracker~\citep{rajivc2025multi}        & 156.6          & 156.6          & 0.0            & 52.8           & 76.3           & 9.7           \\
      & VisualSync~\citep{liu2025visualsync} + MVTracker~\citep{rajivc2025multi}    & \underline{116.5}          & \underline{116.5}          & 0.0            & \underline{55.6}           & \underline{82.9}           & 13.8          \\
      & \textbf{SyncTAP (Ours)} & \textbf{37.9}  & \textbf{37.9}  & 0.0            & \textbf{66.8}  & \textbf{92.4}  & 2.3  \\
      \midrule
      \multirow{4}{*}{3}
      & GT offset       & 365.0          & 365.0          & 144.1          & 9.0           & 37.6           & -           \\
      & MASt3R~\citep{leroy2024grounding} + MVTracker~\citep{rajivc2025multi}         & 193.8          & 193.8          & \underline{64.3}          & 38.3           & 71.0           & 26.2          \\
      & VisualSync~\citep{liu2025visualsync} + MVTracker~\citep{rajivc2025multi}    & \underline{108.4}          & \underline{108.4}          & 69.3           & \underline{55.2}           & \underline{84.0}           & 32.7          \\
      & \textbf{SyncTAP (Ours)} & \textbf{47.3}  & \textbf{47.3}  & \textbf{26.9}  & \textbf{71.3}  & \textbf{92.3}  & 3.6  \\
      \midrule
      \multirow{4}{*}{4}
      & GT offset       & 351.1          & 325.3          & 188.7          & 9.9           & 39.3           & -           \\
      & MASt3R~\citep{leroy2024grounding} + MVTracker~\citep{rajivc2025multi}        & 157.0          & 147.6          & 79.2          & 40.0           & 74.7           & 51.0          \\
      & VisualSync~\citep{liu2025visualsync} + MVTracker~\citep{rajivc2025multi}    & \underline{94.4}          & \underline{73.3}          & \underline{71.7}           & \underline{56.9}           & \underline{85.0}           & 58.2          \\
      & \textbf{SyncTAP (Ours)} & \textbf{30.2}  & \textbf{25.4}  & \textbf{18.2}  & \textbf{73.3}  & \textbf{94.1}  & 4.7  \\
      \midrule
      \multirow{4}{*}{5}
      & GT offset       & 346.1          & 319.8          & 207.9          & 9.8            & 38.4           & -           \\
      & MASt3R~\citep{leroy2024grounding} + MVTracker~\citep{rajivc2025multi}        & 181.0          & 152.6          & 113.4          & 34.1           & 69.5           & 83.7          \\
      & VisualSync~\citep{liu2025visualsync} + MVTracker~\citep{rajivc2025multi}    & \underline{90.6}          & \underline{56.2}          & \underline{96.4}           & \underline{53.6}           & \underline{82.6}           & 86.7          \\
      & \textbf{SyncTAP (Ours)} & \textbf{33.8}  & \textbf{26.7}  & \textbf{25.3}  & \textbf{70.6}  & \textbf{93.2}  & 5.7  \\
      \midrule
      \multirow{4}{*}{6}
      & GT offset       & 342.4          & 297.2          & 220.2          & 10.1            & 36.8           & -           \\
      & MASt3R~\citep{leroy2024grounding} + MVTracker~\citep{rajivc2025multi}        & 179.9          & 149.6          & 114.6          & 39.6           & 71.2           & 120.9         \\
      & VisualSync~\citep{liu2025visualsync} + MVTracker~\citep{rajivc2025multi}    & \underline{78.1}          & \underline{52.2}          & \underline{83.8}          & \underline{51.9}           & \underline{84.6}           & 113.6         \\
      & \textbf{SyncTAP (Ours)} & \textbf{36.5}  & \textbf{26.0}  & \textbf{30.0}  & \textbf{69.7}  & \textbf{92.5}  & 6.8  \\
      \midrule
      \multirow{4}{*}{7}
      & GT offset       & 348.7          & 307.2          & 231.0          & 9.3            & 35.5           & -           \\
      & MASt3R~\citep{leroy2024grounding} + MVTracker~\citep{rajivc2025multi}        & 164.0          & 140.1          & 110.7          & 37.5           & 71.2           & 166.9         \\
      & VisualSync~\citep{liu2025visualsync} + MVTracker~\citep{rajivc2025multi}    & \underline{74.3}          & \underline{51.2}          & \underline{76.2}          & \underline{53.8}           & \underline{85.3}           & 149.7         \\
      & \textbf{SyncTAP (Ours)} & \textbf{36.0}  & \textbf{30.3}  & \textbf{26.3}  & \textbf{66.9}  & \textbf{92.5}  & 7.9  \\
      \midrule
      \multirow{4}{*}{8}
      & GT offset       & 345.8          & 301.2          & 234.4          & 8.8            & 34.7           & -           \\
      & MASt3R~\citep{leroy2024grounding} + MVTracker~\citep{rajivc2025multi}        & 171.8          & 131.5          & 142.8          & 33.6           & 67.6           & 219.8         \\
      & VisualSync~\citep{liu2025visualsync} + MVTracker~\citep{rajivc2025multi}    & \underline{75.4}          & \underline{46.2}          & \underline{89.1}           & \underline{53.7}           & \underline{84.3}           & 189.9         \\
      & \textbf{SyncTAP (Ours)} & \textbf{35.5}  & \textbf{30.4}  & \textbf{26.3}  & \textbf{67.5}  & \textbf{92.8}  & 8.9  \\
      \bottomrule
    \end{tabular}
  }
  \end{center}
\end{table}
\begin{table}[t]
  \caption{
    \textbf{Impact of the number of input views $V$ on CMU Panoptic Studio dataset.} \textbf{Bold}: best and \underline{underline}: second-best are marked among synchronization methods.
  }
  \label{tab:views_sync_panoptic}
  \begin{center}
  \setlength{\tabcolsep}{4pt}
  \resizebox{\linewidth}{!}{%
    \begin{tabular}{c l *{5}{c} c}
      \toprule
      \multirow{2}{*}{$V$ (views)} & \multirow{2}{*}{Method}
      & \multicolumn{5}{c}{\textbf{Synchronization}} & \multirow{2}{*}{Runtime (s) $\downarrow$} \\
      \cmidrule(lr){3-7}
        & 
        & $\delta_{\text{mean}}$ $\downarrow$ & $\delta_{\text{median}}$ $\downarrow$ & $\delta_{\text{std}}$ $\downarrow$
        & $\text{A}@100$ $\uparrow$ & $\text{A}@500$ $\uparrow$ & \\
      \midrule
      \multirow{4}{*}{2}
      & GT offset       & 411.1          & 411.1          & 0.0            & 0.0           & 25.6           & -           \\
      & MASt3R~\citep{leroy2024grounding} + MVTracker~\citep{rajivc2025multi}        
      & \textbf{166.7} & \textbf{166.7} & 0.0  & \underline{22.2} & \underline{66.7} & 19.2 \\
      & VisualSync~\citep{liu2025visualsync} + MVTracker~\citep{rajivc2025multi}    
      & 377.8  & 377.8  & 0.0 & 11.1 & 38.9  & 10.7 \\
      & \textbf{SyncTAP (Ours)} 
      & \underline{188.7}           & \underline{188.7}           & 0.0            & \textbf{40.9}  & \textbf{66.7}           & 3.2  \\
      \midrule
      \multirow{4}{*}{3}
      & GT offset       & 333.3          & 333.3          & 161.1          & 11.1           & 37.0           & -           \\
      & MASt3R~\citep{leroy2024grounding} + MVTracker~\citep{rajivc2025multi}        
      & 408.3  & 408.3  & 241.7 & 13.0  & 45.2 & 52.9 \\
      & VisualSync~\citep{liu2025visualsync} + MVTracker~\citep{rajivc2025multi}    
      & \underline{297.2} & \underline{297.2}  & \underline{108.3} & \underline{24.1}  & \underline{45.2}  & 25.0          \\
      & \textbf{SyncTAP (Ours)} & \textbf{100.9}  & \textbf{100.9}  & \textbf{55.2}   & \textbf{53.2}  & \textbf{79.6}  & 5.0  \\
      \midrule
      \multirow{4}{*}{4}
      & GT offset       & 361.1          & 355.6          & 163.6          & 8.3            & 33.4           & -           \\
      & MASt3R~\citep{leroy2024grounding} + MVTracker~\citep{rajivc2025multi}        & 479.6          & 511.1          & 209.7          & 14.4            & 42.0           & 102.0         \\
      & VisualSync~\citep{liu2025visualsync} + MVTracker~\citep{rajivc2025multi}    & \underline{168.5}          & \underline{166.7}          & \underline{89.2}          & \underline{31.5}           & \underline{67.8}           & 47.0          \\
      & \textbf{SyncTAP (Ours)} & \textbf{29.4}  & \textbf{27.5}  & \textbf{18.3}  & \textbf{70.9}  & \textbf{94.0}  & 7.3  \\
      \midrule
      \multirow{4}{*}{5}
      & GT offset       & 350.0          & 338.9          & 203.2          & 9.4            & 33.7           & -           \\
      & MASt3R~\citep{leroy2024grounding} + MVTracker~\citep{rajivc2025multi}
      & 484.7 & 469.4 & 279.9 & 8.6 & 32.6 & 167.0        \\
      & VisualSync~\citep{liu2025visualsync} + MVTracker~\citep{rajivc2025multi}    
      & \underline{295.8}          & \underline{305.6}           & \underline{147.2}           & \underline{29.4}           & \underline{58.8}           & 76.0           \\
      & \textbf{SyncTAP (Ours)} & \textbf{104.2}  & \textbf{110.3}  & \textbf{69.9}  & \textbf{47.6}  & \textbf{77.7}  & 8.5  \\
      \midrule
      \multirow{4}{*}{6}
      & GT offset       & 347.8          & 344.4          & 214.2          & 14.3            & 35.1           & -           \\
      & MASt3R~\citep{leroy2024grounding} + MVTracker~\citep{rajivc2025multi}        & 505.6          & 427.8          & 277.0          & 10.4            & 29.2           & 244.7         \\
      & VisualSync~\citep{liu2025visualsync} + MVTracker~\citep{rajivc2025multi}    
      & \underline{294.4}  & \underline{194.4} & \underline{263.1} & \underline{26.9} & \underline{56.1} & 104.8         \\
      & \textbf{SyncTAP (Ours)} & \textbf{52.7}  & \textbf{25.4}  & \textbf{55.1}  & \textbf{60.8}  & \textbf{87.8}  & 10.4 \\
      \midrule
      \multirow{4}{*}{7}
      & GT offset       & 342.6          & 350.0          & 220.8          & 12.0            & 35.0           & -           \\
      & MASt3R~\citep{leroy2024grounding} + MVTracker~\citep{rajivc2025multi}        & 537.0          & 569.4          & 307.0          & 4.6            & 26.5           & 332.4         \\
      & VisualSync~\citep{liu2025visualsync} + MVTracker~\citep{rajivc2025multi}    & \underline{218.5}          & \underline{216.7}          & \underline{127.3}          & \underline{29.0}           & \underline{61.9}           & 133.5         \\
      & \textbf{SyncTAP (Ours)} & \textbf{87.4}  & \textbf{69.4}  & \textbf{61.2}  & \textbf{62.0}  & \textbf{86.0}  & 12.2 \\
      \midrule
      \multirow{4}{*}{8}
      & GT offset       & 338.1          & 355.6          & 211.5          & 11.3            & 36.5           & -           \\
      & MASt3R~\citep{leroy2024grounding} + MVTracker~\citep{rajivc2025multi}        & 511.1          & 477.8          & 325.4          & 5.2            & 30.0           & 443.6         \\
      & VisualSync~\citep{liu2025visualsync} + MVTracker~\citep{rajivc2025multi}    & \underline{173.0}          & \underline{161.1}          & \underline{115.8}          & \underline{30.1}           & \underline{65.5}           & 176.6         \\
      & \textbf{SyncTAP (Ours)} & \textbf{54.9} & \textbf{37.5}  & \textbf{54.0}  & \textbf{65.8}  & \textbf{87.6}  & 13.5 \\
      \bottomrule
    \end{tabular}
  }
  \end{center}
\end{table}
\begin{table}[t]
  \caption{
    \textbf{Impact of the number of input views $V$ on DexYCB dataset.} \textbf{Bold}: best and \underline{underline}: second-best are marked among synchronization methods.
  }
  \label{tab:views_sync_dexycb}
  \begin{center}
  \setlength{\tabcolsep}{4pt}
  \resizebox{\linewidth}{!}{%
    \begin{tabular}{c l *{5}{c} c}
      \toprule
      \multirow{2}{*}{$V$ (views)} & \multirow{2}{*}{Method}
      & \multicolumn{5}{c}{\textbf{Synchronization}}
      & \multirow{2}{*}{Runtime (s) $\downarrow$} \\
      \cmidrule(lr){3-7}
        &
        & $\delta_{\text{mean}}$ $\downarrow$
        & $\delta_{\text{median}}$ $\downarrow$
        & $\delta_{\text{std}}$ $\downarrow$
        & $\text{A}@100$ $\uparrow$
        & $\text{A}@500$ $\uparrow$
        & \\
      \midrule

      \multirow{4}{*}{2}
      & GT offset
        & 220.0 & 220.0 & 0.0 & 10.0 & 56.0 & - \\
      & MASt3R~\citep{leroy2024grounding} + MVTracker~\citep{rajivc2025multi}
        & 190.0 & 190.0 & 0.0 & 20.0 & 62.0 & 3.3 \\
      & VisualSync~\citep{liu2025visualsync} + MVTracker~\citep{rajivc2025multi}
        & \underline{170.0} & \underline{170.0} & 0.0 & \underline{20.0} & \underline{66.0} & 4.2 \\
      & \textbf{SyncTAP (Ours)}
        & \textbf{38.8} & \textbf{38.8} & 0.0
        & \textbf{61.2} & \textbf{92.2} & 1.7 \\

      \midrule

      \multirow{4}{*}{3}
      & GT offset
        & 200.0 & 200.0 & 50.0 & 16.7 & 62.3 & - \\
      & MASt3R~\citep{leroy2024grounding} + MVTracker~\citep{rajivc2025multi}
        & 195.0 & 195.0 & 95.0 & 26.7 & 66.0 & 8.5 \\
      & VisualSync~\citep{liu2025visualsync} + MVTracker~\citep{rajivc2025multi}
        & \underline{120.0} & \underline{120.0} & \underline{80.0} & \underline{40.0} & \underline{76.3} & 8.7 \\
      & \textbf{SyncTAP (Ours)}
        & \textbf{63.1} & \textbf{63.1} & \textbf{31.4}
        & \textbf{67.0} & \textbf{89.5} & 2.3 \\

      \midrule

      \multirow{4}{*}{4}
      & GT offset
        & 193.3 & 190.0 & 57.1 & 20.0 & 61.5 & - \\
      & MASt3R~\citep{leroy2024grounding} + MVTracker~\citep{rajivc2025multi}
        & 233.3 & 230.0 & 112.5 & 18.3 & 62.0 & 15.3 \\
      & VisualSync~\citep{liu2025visualsync} + MVTracker~\citep{rajivc2025multi}
        & \underline{133.3} & \underline{100.0} & \underline{100.8} & \underline{45.0} & \underline{73.7} & 14.9 \\
      & \textbf{SyncTAP (Ours)}
        & \textbf{44.7} & \textbf{32.4} & \textbf{33.3}
        & \textbf{70.4} & \textbf{91.4} & 3.0 \\

      \midrule

      \multirow{4}{*}{5}
      & GT offset
        & 200.0 & 195.0 & 70.5 & 20.0 & 61.2 & - \\
      & MASt3R~\citep{leroy2024grounding} + MVTracker~\citep{rajivc2025multi}
        & 195.0 & 205.0 & 105.6 & 26.0 & 65.8 & 24.5 \\
      & VisualSync~\citep{liu2025visualsync} + MVTracker~\citep{rajivc2025multi}
        & \underline{142.5} & \underline{130.0} & \textbf{60.5} & \underline{37.0} & \underline{74.5} & 23.1 \\
      & \textbf{SyncTAP (Ours)}
        & \textbf{88.1} & \textbf{60.6} & \underline{71.6}
        & \textbf{59.7} & \textbf{83.3} & 3.6 \\

      \midrule

      \multirow{4}{*}{6}
      & GT offset
        & 206.0 & 200.0 & 77.7 & 20.0 & 57.5 & - \\
      & MASt3R~\citep{leroy2024grounding} + MVTracker~\citep{rajivc2025multi}
        & 194.0 & 180.0 & 133.0 & 14.7 & 60.1 & 36.3 \\
      & VisualSync~\citep{liu2025visualsync} + MVTracker~\citep{rajivc2025multi}
        & \underline{142.0} & \underline{140.0} & \underline{91.0} & \underline{39.3} & \underline{74.7} & 32.8 \\
      & \textbf{SyncTAP (Ours)}
        & \textbf{50.6} & \textbf{27.7} & \textbf{57.8}
        & \textbf{69.4} & \textbf{88.2} & 4.5 \\

      \bottomrule
    \end{tabular}
  }
  \end{center}
\end{table}

\subsection{Impact of the Number of Input Views (V)}
Table~\ref{tab:views_sync_kubric},~\ref{tab:views_sync_panoptic}, and~\ref{tab:views_sync_dexycb} show the impact of the number of input views $V$ on the synchronization performance and the inference runtime in our MV-Kubric2 dataset, CMU Panoptic Studio dataset, and DexYCB dataset, respectively. Our SyncTAP consistently outperforms VisualSync~\citep{liu2025visualsync} for most $V$ cases. While all methods achieve comparable synchronization performance regardless of $V$, they differ significantly in computational efficiency. MASt3R~\citep{leroy2024grounding} and VisualSync~\citep{liu2025visualsync} require to run external foundation models for segmentation, tracking, and matching for every view pair and those pre-processes take much time, leading to a quadratic ($\mathcal{O}(V^2)$) increase in the inference runtime. In contrast, our SyncTAP obtains time offsets from internally and jointly estimated trajectories in our STCV network at light cost without relying on external models and our view-pairwise operations in EpiInit or EpiRef do not take much time, leading to approximately linear ($\mathcal{O}(V)$) increase in the inference runtime for small $V \le 8$ which we used for our experiments.

\clearpage
\begin{table}[t]
  \caption{
    \textbf{Per-seed synchronization performance $\delta_{\text{mean}}$ and its mean with 95\% confidence interval.}
  }
  \label{tab:seed_perseed}
  \begin{center}
  \renewcommand{\arraystretch}{1.15}
  \setlength{\tabcolsep}{3pt}
  \resizebox{\linewidth}{!}{%
    \begin{tabular}{l *{4}{c} *{4}{c} *{4}{c}}
      \toprule
      \multirow{2}{*}{Seed}
        & \multicolumn{4}{c}{\textbf{MV-Kubric2}}
        & \multicolumn{4}{c}{\textbf{CMU Panoptic Studio}}
        & \multicolumn{4}{c}{\textbf{DexYCB}}
        \\
      \cmidrule(lr){2-5} \cmidrule(lr){6-9} \cmidrule(lr){10-13}
        & GT offset & MASt3R & VisualSync & Ours
        & GT offset & MASt3R & VisualSync & Ours
        & GT offset & MASt3R & VisualSync & Ours
        \\
      \midrule
      0 (main tables) & 351.1 & 157.0 & 94.4 & 30.2 & 361.1 & 479.6 & 168.5 & 29.4 & 193.3 & 233.3 & 133.3 & 44.7 \\
      1 & 344.7 & 170.3 & 82.7 & 30.7 & 368.5 & 357.4 & 327.8 & 129.3 & 176.7 & 183.3 & 103.3 & 49.2 \\
      2 & 323.0 & 164.3 & 81.0 & 29.2 & 359.3 & 322.2 & 357.4 & 73.4 & 190.0 & 186.7 & 90.0 & 56.6 \\
      3 & 317.9 & 179.0 & 104.4 & 29.0 & 311.1 & 338.9 & 277.8 & 121.0 & 196.7 & 176.7 & 116.7 & 23.5 \\
      4 & 309.2 & 190.1 & 81.7 & 31.6 & 270.4 & 431.5 & 211.1 & 83.8 & 170.0 & 173.3 & 110.0 & 62.1 \\
      \midrule
      Mean $\pm$ 95\% CI & 329.2 $\pm$ 22.2 & 172.2 $\pm$ 16.0 & 88.8 $\pm$ 12.8 & 30.1 $\pm$ 1.3 & 334.1 $\pm$ 52.4 & 385.9 $\pm$ 83.1 & 268.5 $\pm$ 97.7 & 87.4 $\pm$ 49.9 & 185.3 $\pm$ 14.2 & 190.7 $\pm$ 30.3 & 110.7 $\pm$ 19.9 & 47.2 $\pm$ 18.4 \\
      \bottomrule
    \end{tabular}
  }
  \end{center}
\end{table}

\begin{table}[t]
  \caption{
    \textbf{Multi-view synchronization performance statistics.} Each metric's mean value over five random seeds with 95\% confidence interval is reported.
  }
  \label{tab:seed_sync}
  \begin{center}
  \renewcommand{\arraystretch}{1.15}
  \setlength{\tabcolsep}{2pt}
  \resizebox{\linewidth}{!}{%
    \begin{tabular}{l *{5}{c} *{5}{c} *{5}{c}}
      \toprule
      \multirow{2}{*}{\textbf{Method}}
        & \multicolumn{5}{c}{\textbf{MV-Kubric2}}
        & \multicolumn{5}{c}{\textbf{CMU Panoptic Studio}}
        & \multicolumn{5}{c}{\textbf{DexYCB}}
        \\
      \cmidrule(lr){2-6} \cmidrule(lr){7-11} \cmidrule(lr){12-16}
        & $\delta_{\text{mean}}$ $\downarrow$ & $\delta_{\text{median}}$ $\downarrow$ & $\delta_{\text{std}}$ $\downarrow$ & $\text{A}@100$ $\uparrow$ & $\text{A}@500$ $\uparrow$
        & $\delta_{\text{mean}}$ $\downarrow$ & $\delta_{\text{median}}$ $\downarrow$ & $\delta_{\text{std}}$ $\downarrow$ & $\text{A}@100$ $\uparrow$ & $\text{A}@500$ $\uparrow$
        & $\delta_{\text{mean}}$ $\downarrow$ & $\delta_{\text{median}}$ $\downarrow$ & $\delta_{\text{std}}$ $\downarrow$ & $\text{A}@100$ $\uparrow$ & $\text{A}@500$ $\uparrow$
        \\
      \midrule
      GT offset
        & 329.2 $\pm$ 22.2 & 306.2 $\pm$ 26.1 & 171.4 $\pm$ 12.2 & 10.3 $\pm$ 1.9 & 41.6 $\pm$ 2.9 & 334.1 $\pm$ 52.4 & 340.0 $\pm$ 52.4 & 158.3 $\pm$ 38.8 & 10.1 $\pm$ 3.6 & 39.3 $\pm$ 6.6 & 185.3 $\pm$ 14.2 & 186.0 $\pm$ 25.7 & 79.0 $\pm$ 17.5 & 15.7 $\pm$ 6.3 & 61.9 $\pm$ 1.9 \\
      MASt3R
        & 172.2 $\pm$ 16.0 & 151.0 $\pm$ 21.3 & 96.8 $\pm$ 14.7 & 39.7 $\pm$ 3.1 & 72.3 $\pm$ 3.1 & 385.9 $\pm$ 83.1 & 358.9 $\pm$ 110.3 & 202.4 $\pm$ 67.0 & 8.2 $\pm$ 4.8 & 41.3 $\pm$ 6.8 & 190.7 $\pm$ 30.3 & 190.0 $\pm$ 29.1 & 101.1 $\pm$ 14.0 & 16.0 $\pm$ 5.0 & 64.7 $\pm$ 2.3 \\
      VisualSync
        & 88.8 $\pm$ 12.8 & 68.7 $\pm$ 7.3 & 63.1 $\pm$ 11.2 & 54.7 $\pm$ 3.4 & 84.7 $\pm$ 1.1 & 268.5 $\pm$ 97.7 & 230.0 $\pm$ 134.2 & 182.4 $\pm$ 75.2 & 26.9 $\pm$ 6.6 & 57.4 $\pm$ 8.9 & 110.7 $\pm$ 19.9 & 82.0 $\pm$ 16.2 & 85.5 $\pm$ 21.9 & 43.3 $\pm$ 13.9 & 77.1 $\pm$ 5.4 \\
      \textbf{SyncTAP (Ours)}
        & \textbf{30.1 $\pm$ 1.3} & \textbf{25.8 $\pm$ 2.4} & \textbf{17.2 $\pm$ 3.2} & \textbf{74.5 $\pm$ 0.9} & \textbf{94.4 $\pm$ 0.3} & \textbf{87.4 $\pm$ 49.9} & \textbf{58.8 $\pm$ 55.3} & \textbf{65.7 $\pm$ 65.8} & \textbf{62.9 $\pm$ 9.3} & \textbf{84.4 $\pm$ 8.2} & \textbf{47.2 $\pm$ 18.4} & \textbf{41.2 $\pm$ 23.0} & \textbf{35.7 $\pm$ 15.1} & \textbf{67.6 $\pm$ 9.2} & \textbf{90.5 $\pm$ 4.1} \\
      \bottomrule
    \end{tabular}
  }
  \end{center}
\end{table}

\begin{table}[!t]
  \caption{
    \textbf{Multi-view 3D tracking performance statistics.} Each metric's mean value over five random seeds with 95\% confidence interval is reported.
  }
  \label{tab:seed_3dtracking}
  \begin{center}
  \renewcommand{\arraystretch}{1.15}
  \setlength{\tabcolsep}{2pt}
  \resizebox{\linewidth}{!}{%
    \begin{tabular}{l *{4}{c} *{4}{c} *{4}{c}}
      \toprule
      \multirow{2}{*}{\textbf{Method}}
        & \multicolumn{4}{c}{\textbf{MV-Kubric2}}
        & \multicolumn{4}{c}{\textbf{CMU Panoptic Studio}}
        & \multicolumn{4}{c}{\textbf{DexYCB}}
        \\
      \cmidrule(lr){2-5} \cmidrule(lr){6-9} \cmidrule(lr){10-13}
        & 3D $\psi_{\text{aj}}$ $\uparrow$ & 3D $\psi_{\text{pa}}$ $\uparrow$ & 3D $\psi_{\text{oa}}$ $\uparrow$ & $\delta_{\text{mte}}$ $\downarrow$
        & 3D $\psi_{\text{aj}}$ $\uparrow$ & 3D $\psi_{\text{pa}}$ $\uparrow$ & 3D $\psi_{\text{oa}}$ $\uparrow$ & $\delta_{\text{mte}}$ $\downarrow$
        & 3D $\psi_{\text{aj}}$ $\uparrow$ & 3D $\psi_{\text{pa}}$ $\uparrow$ & 3D $\psi_{\text{oa}}$ $\uparrow$ & $\delta_{\text{mte}}$ $\downarrow$
        \\
      \midrule
      No Sync + MVTracker
        & 51.2 $\pm$ 0.8 & 70.5 $\pm$ 0.9 & 76.5 $\pm$ 0.5 & 19.1 $\pm$ 1.6 & 55.0 $\pm$ 4.4 & 81.0 $\pm$ 3.7 & 68.0 $\pm$ 3.5 & 9.4 $\pm$ 1.5 & 66.0 $\pm$ 2.6 & 81.5 $\pm$ 4.3 & 79.0 $\pm$ 1.3 & 3.4 $\pm$ 1.2 \\
      MASt3R + MVTracker
        & 51.2 $\pm$ 0.7 & 69.7 $\pm$ 0.4 & 77.9 $\pm$ 0.5 & 19.1 $\pm$ 1.2 & 50.6 $\pm$ 6.1 & 77.8 $\pm$ 5.5 & 66.4 $\pm$ 4.4 & 9.0 $\pm$ 2.2 & 65.7 $\pm$ 2.3 & 81.8 $\pm$ 4.0 & 78.9 $\pm$ 0.8 & 3.1 $\pm$ 1.0 \\
      VisualSync + MVTracker
        & 53.1 $\pm$ 0.7 & 71.2 $\pm$ 0.9 & 78.8 $\pm$ 0.7 & 17.8 $\pm$ 1.8 & 52.0 $\pm$ 6.3 & 78.8 $\pm$ 5.4 & 66.9 $\pm$ 4.5 & 8.8 $\pm$ 2.5 & 67.2 $\pm$ 1.9 & 83.3 $\pm$ 3.4 & 79.7 $\pm$ 0.5 & \textbf{3.0 $\pm$ 1.0} \\
      No Sync. + MVTracker (re-trained) & 49.8 $\pm$ 0.9 & 70.5 $\pm$ 0.7 & 75.7 $\pm$ 0.5 & 19.7 $\pm$ 1.4 & 55.7 $\pm$ 5.2 & 80.5 $\pm$ 3.7 & 69.7 $\pm$ 3.7 & 9.6 $\pm$ 1.5 & 63.2 $\pm$ 3.2 & 79.9 $\pm$ 4.0 & 80.8 $\pm$ 1.3 & 3.8 $\pm$ 1.1 \\
      MASt3R + MVTracker (re-trained) & 55.2 $\pm$ 0.6 & 72.2 $\pm$ 0.5 & 81.7 $\pm$ 0.6 & 16.8 $\pm$ 0.4 & 54.9 $\pm$ 3.8 & 80.2 $\pm$ 3.1 & 71.8 $\pm$ 2.4 & 8.2 $\pm$ 1.0 & 62.6 $\pm$ 2.4 & 79.4 $\pm$ 3.6 & 80.5 $\pm$ 0.3 & 3.9 $\pm$ 1.1 \\
      VisualSync + MVTracker (re-trained) & 58.2 $\pm$ 0.4 & \textbf{74.2 $\pm$ 0.7} & 83.9 $\pm$ 0.4 & \textbf{15.0 $\pm$ 1.2} & 56.6 $\pm$ 4.9 & 81.2 $\pm$ 4.6 & 74.1 $\pm$ 3.7 & 7.9 $\pm$ 2.1 & 65.2 $\pm$ 2.4 & 80.9 $\pm$ 3.4 & 82.0 $\pm$ 0.6 & 3.7 $\pm$ 1.1 \\
      \textbf{SyncTAP (Ours)}
        & \textbf{62.3 $\pm$ 0.6} & \textbf{74.0 $\pm$ 0.7} & \textbf{90.1 $\pm$ 0.1} & \textbf{15.0 $\pm$ 1.2} & \textbf{64.1 $\pm$ 4.1} & \textbf{84.1 $\pm$ 3.7} & \textbf{81.8 $\pm$ 3.1} & \textbf{6.1 $\pm$ 2.1} & \textbf{73.1 $\pm$ 1.9} & \textbf{83.4 $\pm$ 2.7} & \textbf{90.1 $\pm$ 1.3} & 3.1 $\pm$ 0.7 \\
      \bottomrule
    \end{tabular}
  }
  \end{center}
\end{table}

\subsection{Random Seed Statistics}
\label{sec:random_seed}

Table~\ref{tab:seed_perseed} shows the synchronization performance of the Mean Absolute Error $\mathbf{\delta_{\text{mean}}}$ for five different random seeds. It also calculates the mean value of $\mathbf{\delta_{\text{mean}}}$ for the 5 random seeds with 95\% confidence interval. Each seed re-samples the options which have randomness such as the input views, the ground-truth time offsets, and the input query points, where random seed 0 corresponds to the seed value which we used to report in the main tables. Our SyncTAP consistently achieves more accurate synchronization performance compared to the SOTA baseline VisualSync~\citep{liu2025visualsync}. Even the worst value of $\mathbf{\delta_{\text{mean}}}$ of our SyncTAP among the 5 seeds is better than the best value of $\mathbf{\delta_{\text{mean}}}$ of VisualSync among the 5 seeds.

Table~\ref{tab:seed_sync} shows the mean value of each synchronization metric for 5 different random seeds with 95\% confidence interval. Similarly, Table~\ref{tab:seed_3dtracking} shows the mean value of each 3D tracking metric for 5 different random seeds with 95\% confidence interval. The two tables show the robustness of our SyncTAP to estimate highly accurate sub-frame time offsets and high-fidelity trajectories under unsynchronized multi-view videos across many trials of real applications.

\subsection{Robustness to the Noise of Estimates}
\label{sec:noise_robustness}
There are several strategies used to ensure the robustness against the estimates' noise.

\textbf{Filtering}. Savitzky-Golay filter smooths velocity and acceleration to reduce the jitters of estimated trajectories. Trajectory pairs are filtered by co-visibility, confidence, motion magnitude, and orthogonality to utilize only well-conditioned trajectory pairs for point-pairwise time offset estimation.

\textbf{Robust Estimation and Aggregation}. We compute the closed-form point-pairwise time offsets by taking numerically stable conjugate form with a first-order fallback to deal with tracker noise or negligible acceleration. When aggregating them to view-pairwise time offsets, we take the mode value of orthogonality-weighted histogram of point-pairwise time offsets to downweight non-reliable trajectory pairs whose motions are nearly parallel to their epipolar lines. When aggregating them to per-view time offsets, we set the view-pair confidence weight using the number of valid point pairs and the sharpness of the pairwise time offset distribution to downweight less reliable view pairs. We set the stop criteria of convergence algorithm of our EpiInit in Appendix~\ref{sec:epiinititer} as the persistence or the descent of small time offset estimates so that the stop criteria are not triggered by a noise at a single iteration.

\textbf{Noise-aware Training}. For training, we augment input query positions and camera poses by injecting Gaussian noise perturbations. This ensures the robustness to estimated queries or estimated camera parameters at inference phase as shown in~\ref{sec:robustness_query_source} and~\ref{sec:robustness_cam_depth}.

\begin{table}[htbp]
\caption{\textbf{Synchronization and 3D tracking performance under combined poor conditions.} It shows the evaluation with estimated cameras and depths, sparse valid points, and slow motion on DexYCB with $\sigma_\tau=5$. Motion is an upper threshold in pixels/frame.}
\label{tab:revision_combined}
\begin{center}
\setlength{\tabcolsep}{4pt}
\renewcommand{\arraystretch}{1.05}
\resizebox{0.9\linewidth}{!}{\begin{tabular}{cccccccccccc}
\toprule
$N$ & Motion & $N_{\mathrm{valid}}$ & $\delta_{\mathrm{mean}}$ $\downarrow$ & $\delta_{\mathrm{median}}$ $\downarrow$ & $\delta_{\mathrm{std}}$ $\downarrow$ & $\text{A}@100$ $\uparrow$ & $\text{A}@500$ $\uparrow$ & 3D $\psi_{\text{aj}}$ $\uparrow$ & 3D $\psi_{\text{pa}}$ $\uparrow$ & 3D $\psi_{\text{oa}}$ $\uparrow$ & $\delta_{\text{mte}}$ $\downarrow$ \\
\midrule
\multicolumn{12}{l}{\textit{GT cameras + DUSt3R depth}} \\
8 & $\infty$ & 4 & 161.8 & 185.7 & 49.6 & 39.0 & 71.0 & 57.4 & 73.6 & 83.5 & 5.21 \\
16 & $\infty$ & 6 & 114.6 & 111.2 & 45.4 & 55.6 & 82.0 & 64.3 & 77.3 & 85.9 & 4.72 \\
64 & $\infty$ & 23 & 43.2 & 45.5 & 24.4 & 69.6 & 90.5 & 70.6 & 82.4 & 88.6 & 3.44 \\
300 & $\infty$ & 104 & 53.1 & 59.2 & 26.4 & 63.8 & 89.2 & 73.0 & 84.5 & 89.0 & 3.19 \\
300 & $<16$ & 63 & 54.2 & 58.4 & 23.0 & 64.2 & 89.2 & 72.5 & 83.9 & 89.1 & 3.33 \\
300 & $<8$ & 27 & 98.4 & 105.8 & 37.6 & 55.9 & 84.0 & 70.4 & 82.7 & 87.7 & 3.75 \\
300 & $<2$ & 1 & 221.7 & 222.4 & 52.8 & 16.8 & 56.3 & 65.5 & 81.0 & 82.6 & 3.71 \\
\midrule
\multicolumn{12}{l}{\textit{VGGT-$\Omega$ cameras + VGGT-$\Omega$ depth}} \\
8 & $\infty$ & 4 & 134.9 & 146.2 & 29.0 & 41.4 & 75.7 & 59.4 & 74.1 & 84.5 & 5.16 \\
16 & $\infty$ & 6 & 126.3 & 122.1 & 62.7 & 47.5 & 78.7 & 63.7 & 76.9 & 86.3 & 4.25 \\
64 & $\infty$ & 23 & 47.0 & 54.3 & 20.0 & 67.1 & 90.0 & 69.6 & 81.2 & 88.2 & 3.20 \\
300 & $\infty$ & 104 & 51.0 & 56.5 & 23.8 & 62.6 & 89.0 & 73.0 & 84.6 & 89.0 & 2.94 \\
300 & $<16$ & 63 & 63.2 & 69.1 & 29.5 & 58.3 & 87.4 & 72.2 & 84.2 & 88.2 & 2.93 \\
300 & $<8$ & 27 & 92.6 & 109.8 & 42.6 & 53.9 & 83.8 & 71.7 & 83.4 & 88.8 & 3.04 \\
300 & $<2$ & 2 & 224.9 & 233.8 & 60.9 & 16.2 & 55.3 & 65.9 & 81.5 & 82.6 & 3.47 \\
\bottomrule
\end{tabular}}
\end{center}
\end{table}

\subsection{Combined Poor Conditions}
\label{sec:revision_combined}
Table~\ref{tab:revision_combined} extends the evaluation on DexYCB in Table~\ref{tab:estimated_camera_depth} to combined conditions of estimated cameras and depths, larger offsets, fewer valid points, and slow motion. At 10\,fps, $\sigma_\tau=5$ frames equals 500\,ms, approximately 28\% of an 18-frame clip. For estimated cameras and depths, we use either GT cameras with DUSt3R depth or VGGT-$\Omega$ cameras and depth. Gaussian perturbations of cameras and query positions during training support robustness to these estimated inputs. The motion thresholds are defined on $384\times512$ images of 10\,fps DexYCB dataset, and the robustness to motion thresholds is evaluated at $N=300$ because smaller query sets leave too few valid pairs.

The 3D tracking performance degrades as the query count decreases, and the synchronization performance also degrades when only four or six valid points remain. Restricting valid trajectories to those, of which motion is below 8 pixels/frame, degrades the synchronization performance. Below 2 pixels/frame, only one or two valid points remain and $\delta_{\mathrm{mean}}$ exceeds 220\,ms. Small displacement relative to tracking or geometric error due to slow motion makes derivative-based offset estimation unreliable. Unless such extremely challenging conditions are given, our SyncTAP shows robustness to combined estimated inputs for most cases when sufficient dynamic evidence remains.

\begin{table}[htbp]
\caption{\textbf{Synchronization and 3D tracking performance with/without EpiInit on MV-Kubric2 and Panoptic Studio.} Fully learnable refinement network with and without EpiInit.}
\label{tab:revision_noinit}
\begin{center}
\setlength{\tabcolsep}{4pt}
\renewcommand{\arraystretch}{1.05}
\resizebox{\linewidth}{!}{\begin{tabular}{llccccccccc}
\toprule
Dataset & Setting & 3D $\psi_{\text{aj}}$ $\uparrow$ & 3D $\psi_{\text{pa}}$ $\uparrow$ & 3D $\psi_{\text{oa}}$ $\uparrow$ & $\delta_{\text{mte}}$ $\downarrow$ & $\delta_{\mathrm{mean}}$ $\downarrow$ & $\delta_{\mathrm{median}}$ $\downarrow$ & $\delta_{\mathrm{std}}$ $\downarrow$ & $\text{A}@100$ $\uparrow$ & $\text{A}@500$ $\uparrow$ \\
\midrule
MV-Kubric2 & (i) Off at inference & 52.6 & 69.9 & 80.5 & 20.7 & 283.8 & 262.1 & 155.0 & 13.3 & 47.7 \\
 & (ii) Trained without EpiInit & 59.4 & 72.9 & 88.5 & 15.5 & 52.4 & 47.6 & 30.0 & 58.5 & 90.1 \\
 & (iii) Trained With EpiInit & 62.0 & 73.6 & 90.2 & 15.8 & 30.2 & 25.4 & 18.2 & 73.3 & 94.1 \\
\midrule
Panoptic Studio & (i) Off at inference & 61.3 & 83.1 & 73.5 & 8.0 & 322.6 & 314.7 & 147.0 & 12.8 & 38.0 \\
 & (ii) Trained without EpiInit & 66.4 & 87.4 & 82.4 & 5.0 & 90.2 & 82.9 & 39.7 & 39.7 & 81.4 \\
 & (iii) Trained with EpiInit & 67.7 & 86.5 & 85.4 & 4.4 & 29.4 & 27.5 & 18.3 & 70.9 & 94.0 \\
\bottomrule
\end{tabular}}
\end{center}
\end{table}

\subsection{Necessity of EpiInit}
\label{sec:revision_noinit}
To demonstrate the necessity of our EpiInit module, we compare the full refinement network including CVTAL and U3DAL without geometry-based EpiInit: (i) EpiInit disabled only at inference after standard SyncTAP training and (ii) a newly trained model without EpiInit that starts from zero initialized offsets, against (iii) our full SyncTAP standard model with EpiInit. As shown in Table~\ref{tab:revision_noinit}, case (i) performs poorly. Case (ii) learns synchronization but is less accurate than (iii). EpiRef observes candidates within $\pm4$ frames of the current estimate per each refinement step. For (ii), EpiRef learns to correct large errors from zero offsets without EpiInit, and it must spend many updates moving just toward target offsets. However, for (iii), EpiRef finely refines the residual error of EpiInit which provides a good starting point. A geometric initialization, EpiInit, thus gives the iterative refinement a good starting point from which it can specialize in fine, sub-frame refinement.

\begin{table}[htbp]
\caption{\textbf{Synchronization performance for different offset refinement strategies on MV-Kubric2 and Panoptic Studio.}}
\label{tab:revision_epiref}
\begin{center}
\setlength{\tabcolsep}{4pt}
\renewcommand{\arraystretch}{1.05}
\resizebox{\linewidth}{!}{\begin{tabular}{llcccccc}
\toprule
Dataset & Offset Estimation Strategy & $\delta_{\mathrm{mean}}\downarrow$ (ms) & $\delta_{\mathrm{mean}}\downarrow$ (frames) & $\delta_{\mathrm{median}}\downarrow$ & $\delta_{\mathrm{std}}\downarrow$ & $\text{A}@100$ $\uparrow$ & $\text{A}@500$ $\uparrow$ \\
\midrule
MV-Kubric2 & (a) VisualSync & 94.4 & 1.13 & 73.3 & 71.7 & 56.9 & 85.0 \\
 & (b) EpiInit only & 29.7 & 0.36 & 24.1 & 18.4 & 74.6 & 93.9 \\
 & (c) Refine by Per-view argmin & 199.7 & 2.40 & 177.9 & 126.7 & 24.1 & 61.2 \\
 & (d) Refine by Pairwise argmin + global fit & 166.9 & 2.00 & 135.4 & 96.7 & 25.3 & 68.8 \\
 & (e) Refine by EpiRef (ours) & 30.2 & 0.36 & 25.4 & 18.2 & 73.3 & 94.1 \\
\midrule
Panoptic Studio & (a) VisualSync & 168.5 & 5.05 & 166.7 & 89.2 & 31.5 & 67.8 \\
 & (b) EpiInit only & 60.9 & 1.83 & 62.8 & 45.1 & 53.2 & 86.4 \\
 & (c) Refine by Per-view argmin & 63.7 & 1.91 & 29.9 & 62.2 & 55.8 & 85.3 \\
 & (d) Refine by Pairwise argmin + global fit & 79.5 & 2.39 & 62.9 & 47.9 & 55.1 & 85.7 \\
 & (e) Refine by EpiRef (ours) & 29.4 & 0.88 & 27.5 & 18.3 & 70.9 & 94.0 \\
\bottomrule
\end{tabular}}
\end{center}
\end{table}

\subsection{Necessity of EpiRef}
\label{sec:revision_epiref}
Table~\ref{tab:revision_epiref} compares (a) VisualSync, (b) EpiInit only, (c) per-view geometric refinement, (d) pairwise geometric refinement with global fitting, and (e) learned EpiRef. Methods (b)--(e) use SyncTAP trajectories and the same EpiInit initialization. Methods (a,b) predict time offsets as pre-processing and keep them fixed, but methods (c)--(e) update offsets along with the tracker with different offset refinement strategies. Methods (c,d) adopt geometry-based refinement which directly minimizes the Sampson error, and method (e) adopts learning-based refinement.

Let $E_{\mathrm{Sam}}^{ij}(\delta)$ be the mean Sampson error for view pair $(i,j)$ with view $j$ shifted by $\delta\in\mathcal C=\{0,\pm1,\pm2,\pm4\}$, and let $q_{ij}$ denote the view pair quality from the concentration of epipolar roots. Method (c) chooses $\arg\min_{\delta\in\mathcal C}E_{\mathrm{Sam}}^j(\delta)$ at each refinement step, where $E_{\mathrm{Sam}}^j$ is the $q_{ij}$-weighted mean of $E_{\mathrm{Sam}}^{ij}(\delta)$ over $i$. Method (d) first selects each pair's minimum $\hat \delta_{ij} = \arg\min_{\delta \in \mathcal C} E_{sam}^{ij}(\delta)$ for each view pair $i, j$ at each refinement step, and then fits globally consistent offsets $\Delta \tau_j = \arg\min_{\Delta \tau_j} \sum_{i\neq j}q_{ij}\,\rho_{\text{Huber}}(\Delta\tau_j - \Delta\tau_i - \hat \delta_{ij})$ using quality-weighted Huber loss and IRLS(iteratively reweighted least squares), as in VisualSync's global fitting. VisualSync searches the full discrete offset range as pre-processing, but method (d) searches local discrete offset range at each refinement step. Finally, method (e), our EpiRef, predicts a supervised time offset residual $\Delta \tau_j = f_{\theta}(E_{sam}^{ij}(\delta), q_{ij}, N_j^{vp}, \tau_{i})$ from the local error landscape, view pair quality, valid view pair coverage, and all views' current offsets rather than selecting a sampled minimum.

On MV-Kubric2, EpiRef preserves the already accurate 0.36-frame EpiInit initialization, while geometric refinement drifts to 2.40 or 2.00 frames. On Panoptic where EpiInit is not accurate yet, only EpiRef reduces the residual error from 1.83 to 0.88 frames. Estimated trajectories can induce flat or multimodal error curves, where slow or epipolar-parallel motion provides weak temporal evidence and occlusions or tracking noise can create the fake minima. Smaller inter-frame motion relative to tracking noise also makes derivative-based time offset initialization in EpiInit less reliable.

\begin{table}[htbp]
\caption{\textbf{Synchronization and 3D tracking performance for ablation on mutual alternating refinement on Panoptic Studio.}}
\label{tab:revision_feedback}
\begin{center}
\setlength{\tabcolsep}{4pt}
\renewcommand{\arraystretch}{1.05}
\resizebox{0.95\linewidth}{!}{\begin{tabular}{lccccccccc}
\toprule
Setting & 3D $\psi_{\text{aj}}$ $\uparrow$ & 3D $\psi_{\text{pa}}$ $\uparrow$ & 3D $\psi_{\text{oa}}$ $\uparrow$ & $\delta_{\text{mte}}$ $\downarrow$ & $\delta_{\mathrm{mean}}$ $\downarrow$ & $\delta_{\mathrm{median}}$ $\downarrow$ & $\delta_{\mathrm{std}}$ $\downarrow$ & $\text{A}@100$ $\uparrow$ & $\text{A}@500$ $\uparrow$ \\
\midrule
(i) Fixed EpiInit & 66.9 & 86.7 & 83.6 & 4.4 & 60.9 & 62.8 & 45.1 & 53.2 & 86.4 \\
(ii) Full SyncTAP & 67.7 & 86.5 & 85.4 & 4.4 & 29.4 & 27.5 & 18.3 & 70.9 & 94.0 \\
(iii) No trajectory feedback & 65.9 & 86.1 & 83.2 & 4.7 & 69.2 & 70.0 & 45.8 & 47.1 & 85.6 \\
(iv) No CVTAL/U3DAL & 58.1 & 82.2 & 76.3 & 5.4 & 38.9 & 30.9 & 28.7 & 70.1 & 92.0 \\
\bottomrule
\end{tabular}}
\end{center}
\end{table}

\subsection{Necessity of Mutual Alternating Refinement}
\label{sec:revision_alternating}
As shown in Table~\ref{tab:revision_feedback}, we isolate the gain from alternating refinement via three variants (i, iii, iv) of SyncTAP (ii): (i) Fixed EpiInit: Time offset is fixed as EpiInit initialization, and only trajectories are updated with CVTAL and U3DAL; (ii) Full SyncTAP: Time offsets are updated by EpiRef, and trajectories are updated with CVTAL and U3DAL, by a mutually beneficial alternating manner; (iii) No trajectory feedback: Time offsets are updated by EpiRef, and trajectories are updated with CVTAL and U3DAL, but EpiRef only reads not-updated trajectories; (iv) No CVTAL/U3DAL: Time offsets are updated by EpiRef, and trajectories are updated, by a mutually beneficial alternating manner, but no use of CVTAL and U3DAL at inference. Since EpiInit already achieves sub-frame synchronization on MV-Kubric2 dataset as shown in Table~\ref{tab:revision_epiref}, we show the gain from alternating refinement on Panoptic dataset where EpiInit-only is not accurate in sub-frame level yet.

Comparing (i) and (ii) in Table~\ref{tab:revision_feedback}, offset refinement by EpiRef is beneficial for trajectory estimation in alternating refinement. Refining time offsets together with tracking improves both the synchronization performance and the 3D tracking performance since more accurate offsets better align temporal features for each step. Comparing (ii) and (iii) in Table~\ref{tab:revision_feedback}, feedback from trajectory refinement is beneficial for offset estimation in alternating refinement. Feeding the refined trajectories to EpiRef module improves both the synchronization performance and the 3D tracking performance since refined trajectories provide clear Sampson landscape with less noise. Comparing (ii) and (iv) in Table~\ref{tab:revision_feedback}, CVTAL and U3DAL give large 3D tracking performance gain, where CVTAL tolerates residual time offset error by attending to a temporal neighborhood and U3DAL tolerates by utilizing rich 2D evidence, even if turning a module off at inference might disrupt the trained model's performance. Therefore, each refinement benefits from the other, showing the necessity of mutual alternating refinement beyond a simpler cascaded pipeline.

\begin{table}[htbp]
\caption{\textbf{Synchronization performance of EpiInit-only with first-order and second-order Taylor series approximations.}}
\label{tab:revision_taylor}
\begin{center}
\setlength{\tabcolsep}{4pt}
\renewcommand{\arraystretch}{1.05}
\resizebox{0.9\linewidth}{!}{\begin{tabular}{llcccccc}
\toprule
Dataset & Taylor order & $\delta_{\mathrm{mean}}$ $\downarrow$ (ms) & $\delta_{\mathrm{mean}}$ $\downarrow$ (frames) & $\delta_{\mathrm{median}}$ $\downarrow$ & $\delta_{\mathrm{std}}$ $\downarrow$ & $\text{A}@100$ $\uparrow$ & $\text{A}@500$ $\uparrow$ \\
\midrule
MV-Kubric2 & First & 28.9 & 0.35 & 22.9 & 18.9 & 74.0 & 94.1 \\
 & Second (Ours) & 29.7 & 0.36 & 24.1 & 18.4 & 74.6 & 93.9 \\
\midrule
Panoptic Studio & First & 58.8 & 1.77 & 50.0 & 43.5 & 50.1 & 86.6 \\
 & Second (Ours) & 60.9 & 1.83 & 62.8 & 45.1 & 53.2 & 86.4 \\
\bottomrule
\end{tabular}}
\end{center}
\end{table}

\subsection{Order of the Taylor Series Approximation in EpiInit}
\label{sec:revision_taylor}
Table~\ref{tab:revision_taylor} compares first-order and second-order EpiInit using SyncTAP trajectories. Both methods achieve similarly accurate synchronization performance in EpiInit on the evaluated datasets. However, for another dataset having strongly accelerating motion, the second-order taylor model may perform better even if it is not proven in this paper.

\begin{table}[htbp]
\caption{\textbf{Synchronization performance for different ways of aggregating Sampson errors for each offset candidate in EpiRef.} We compare candidate-dependent valid correspondence set against common valid correspondence set at inference.}
\label{tab:revision_validsets}
\begin{center}
\setlength{\tabcolsep}{4pt}
\renewcommand{\arraystretch}{1.05}
\resizebox{0.75\linewidth}{!}{\begin{tabular}{llccccc}
\toprule
Dataset & Candidate scoring & $\delta_{\mathrm{mean}}$ $\downarrow$ & $\delta_{\mathrm{median}}$ $\downarrow$ & $\delta_{\mathrm{std}}$ $\downarrow$ & $\text{A}@100$ $\uparrow$ & $\text{A}@500$ $\uparrow$ \\
\midrule
MV-Kubric2 & (i) Per-candidate & 30.2 & 25.4 & 18.2 & 73.3 & 94.1 \\
 & (ii) Common & 27.7 & 22.7 & 16.3 & 75.6 & 94.6 \\
\midrule
Panoptic Studio & (i) Per-candidate & 29.4 & 27.5 & 18.3 & 70.9 & 94.0 \\
 & (ii) Common & 29.5 & 26.2 & 20.1 & 71.5 & 93.7 \\
\midrule
DexYCB & (i) Per-candidate & 44.7 & 32.4 & 33.3 & 70.4 & 91.4 \\
 & (ii) Common & 42.9 & 28.9 & 32.5 & 72.1 & 91.6 \\
\midrule
3D-POP & (i) Per-candidate & 37.2 & 38.9 & 27.4 & 68.2 & 93.2 \\
 & (ii) Common & 41.3 & 44.7 & 21.1 & 68.1 & 93.1 \\
\midrule
Harmony4D & (i) Per-candidate & 135.6 & 125.7 & 90.3 & 49.3 & 73.6 \\
 & (ii) Common & 133.1 & 123.7 & 91.4 & 49.1 & 73.6 \\
\bottomrule
\end{tabular}}
\end{center}
\end{table}

\subsection{Candidate-dependent Valid Correspondences Set}
\label{sec:revision_validsets}
In EpiRef, method (i) averages Sampson errors over a separate valid correspondence set for each time offset candidate, and method (ii) averages over a common valid correspondence set in which point pairs are valid across all candidate temporal offsets. As shown in  Table~\ref{tab:revision_validsets}, both methods achieve similar performance. Since we average the Sampson errors for each candidate, the effect of the set size is less influential, but the differences of reliability in each set are more influential. In our evaluated datasets, each estimate's reliability is similarly good for different offset candidates, so both methods show the similar performance. Both scoring options will be included in the released code.

\begin{table}[htbp]
\caption{\textbf{Synchronization performance for different ways of handling disconnected edges in EpiInit.}}
\label{tab:revision_connectivity}
\begin{center}
\setlength{\tabcolsep}{4pt}
\renewcommand{\arraystretch}{1.05}
\resizebox{0.8\linewidth}{!}{\begin{tabular}{llccccc}
\toprule
Dataset & Disconnected Edges & $\delta_{\mathrm{mean}}$ $\downarrow$ & $\delta_{\mathrm{median}}$ $\downarrow$ & $\delta_{\mathrm{std}}$ $\downarrow$ & $\text{A}@100$ $\uparrow$ & $\text{A}@500$ $\uparrow$ \\
\midrule
MV-Kubric2 & No check & 30.2 & 25.4 & 18.2 & 73.3 & 94.1 \\
 & Set Residual as Zero & 30.0 & 25.2 & 18.0 & 73.5 & 94.2 \\
\midrule
Panoptic Studio & No check & 29.4 & 27.5 & 18.3 & 70.9 & 94.0 \\
 & Set Residual as Zero & 39.2 & 28.4 & 28.7 & 65.7 & 91.8 \\
\bottomrule
\end{tabular}}
\end{center}
\end{table}

\subsection{Disconnected View Graphs}
\label{sec:revision_connectivity}
Let us call 'a group' as a set of views linked by edges, directly or through other views. The time offset update for each view is determined relative to the reference camera (e.g. Camera 1). Each group of views with no path to the reference camera increases the dimension of the null space of the graph Laplacian by one, so one-dimensional null space mentioned is only for all connected view graph. However, the Tikhonov term selects the minimum-norm solution, which gives each group a zero mean update, and fixing $\Delta \tau_1=0$ shifts all views by the same constant. Therefore, for a view that has no valid path to Camera 1's group, it is moved by the mean update of Camera 1's group. For example, if Cameras 1, 2, 3 are updated by 0, +2, and +3 frames and Camera 4 is not connected to a group of Cameras 1~3, an isolated Camera 4 moves by +1.67 frames.

We additionally evaluated a variant with connectivity check: at every EpiInit fitting, it distinguishes the connected groups and sets the time offset update of the views outside Camera 1's group as zero, even though there can be other choices to deal with detected edge disconnections. In our evaluation, as shown in Table~\ref{tab:revision_connectivity}, the variant leaves MV-Kubric2 almost unchanged and degrades Panoptic a little bit. Both the zero update and the original regularized shift cannot explain desirable offsets relative to the reference view since they are unobserved. The constraints to the reference view are restored only when the disconnected edges return to be connected. The detection guard and selectable handling options of the disconnected views will be included in the released code.

\section{Qualitative Results}
\label{sec:qualitative}

This section provides additional qualitative results to compare the 3D tracking performance of our SyncTAP against the baselines under unsynchronized multi-view input videos. Furthermore, we provide demo videos for the same 5 scenes of this section by the supplementary material for clearer demonstration. 

\begin{figure}[ht]
\begin{center}
\includegraphics[width=0.88\linewidth]{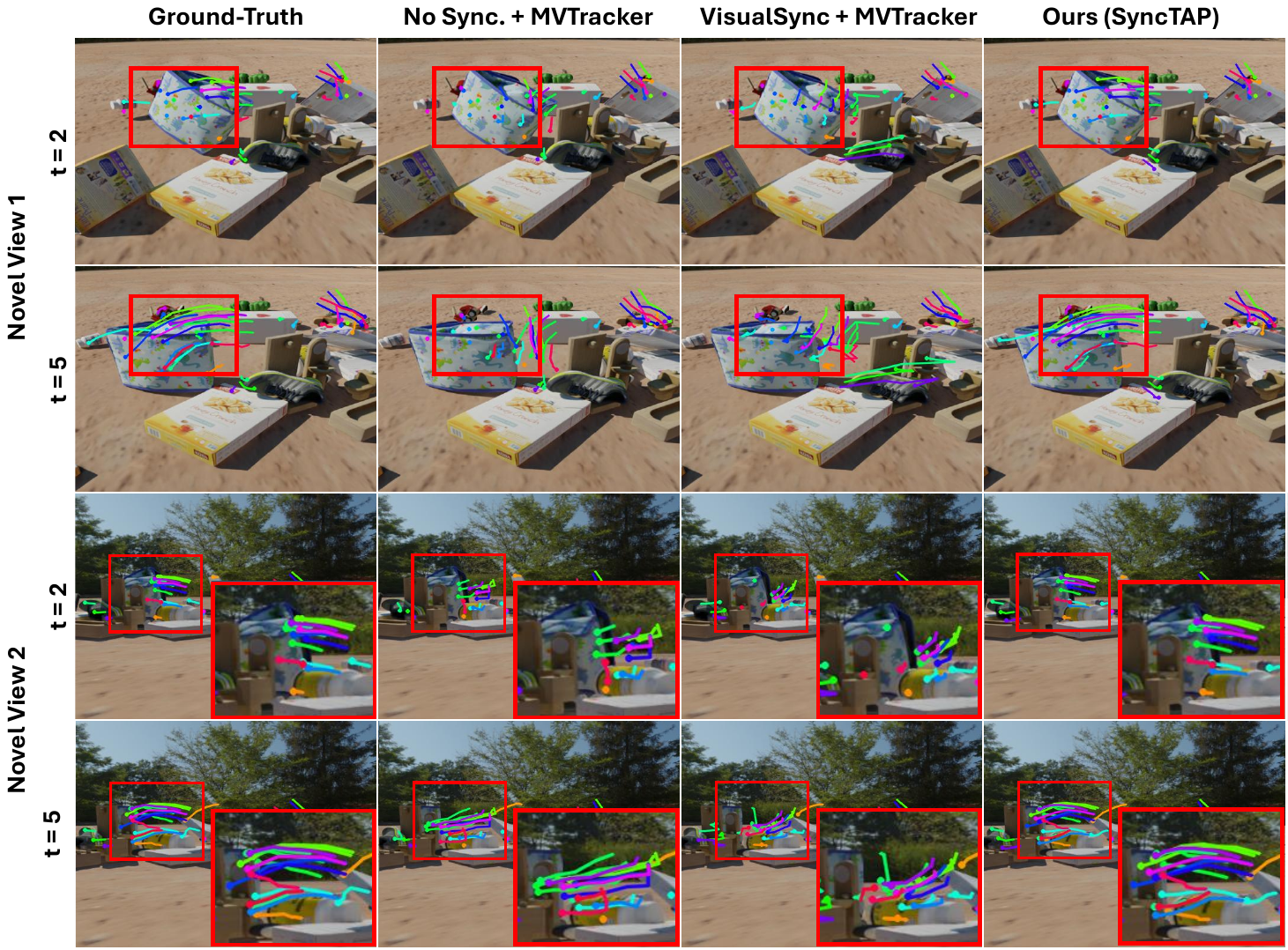}
\end{center}
\caption{\textbf{Multi-view 3D point tracking for unsynchronized videos on the MV-Kubric2 dataset.} We visualize 3D trajectories by projecting them onto novel viewpoints unseen in 4-view inference inputs. Our SyncTAP robustly estimates high-fidelity 3D trajectories for highly dynamic object (e.g. blue basket in this figure).}
\label{fig:qualitative_kubric}
\end{figure}

\begin{figure}[ht]
\begin{center}
\includegraphics[width=0.89\linewidth]{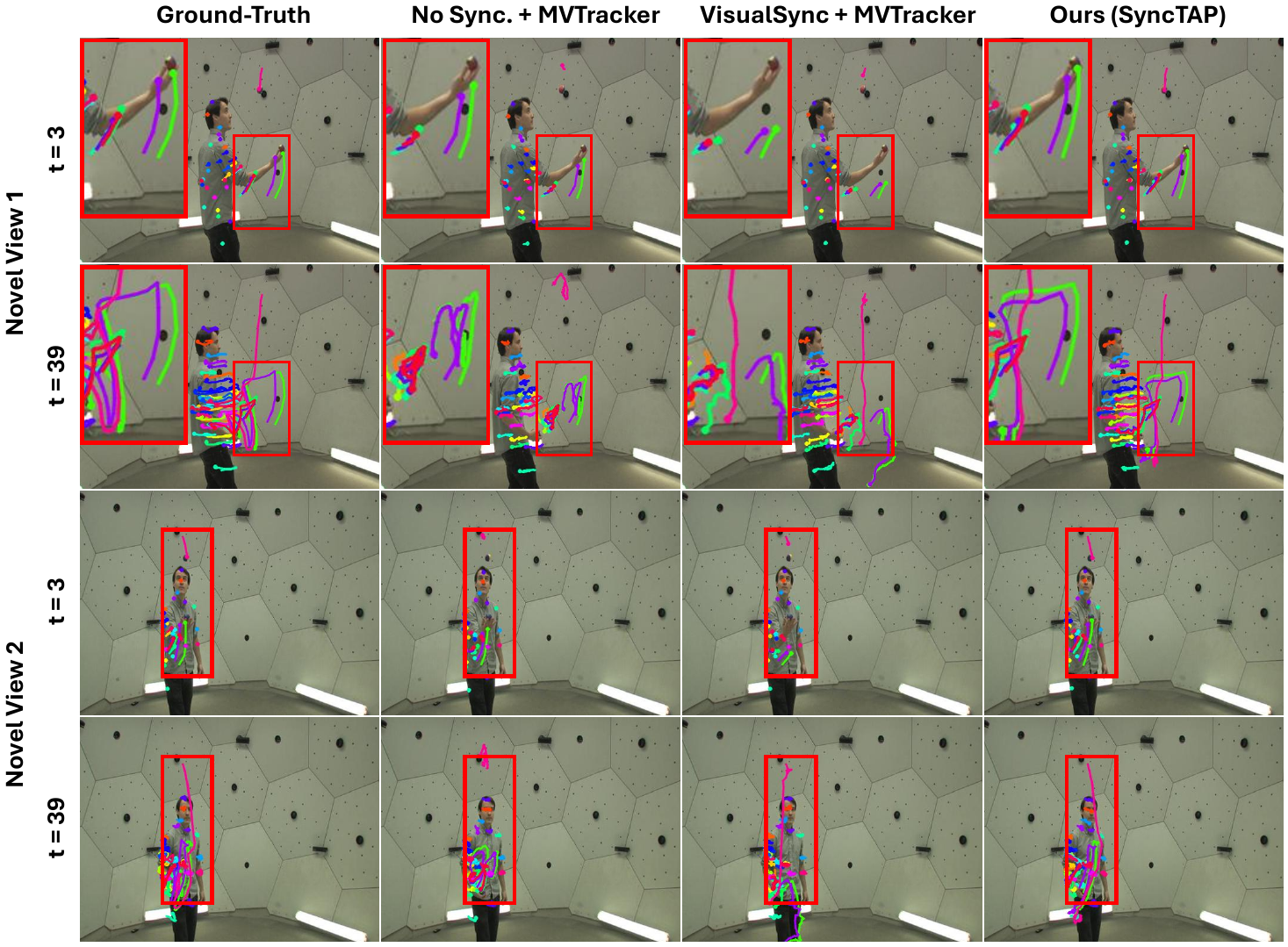}
\end{center}
\caption{\textbf{Multi-view 3D point tracking for unsynchronized videos on the CMU Panoptic Studio dataset.} We visualize 3D trajectories by projecting them onto novel viewpoints unseen in 4-view inference inputs. Our SyncTAP robustly estimates high-fidelity 3D trajectories for highly dynamic object (e.g. hand with purple/light green trajectory and ball with pink trajectory).}
\label{fig:qualitative_juggle}
\end{figure}

\begin{figure}[ht]
\begin{center}
\includegraphics[width=0.89\linewidth]{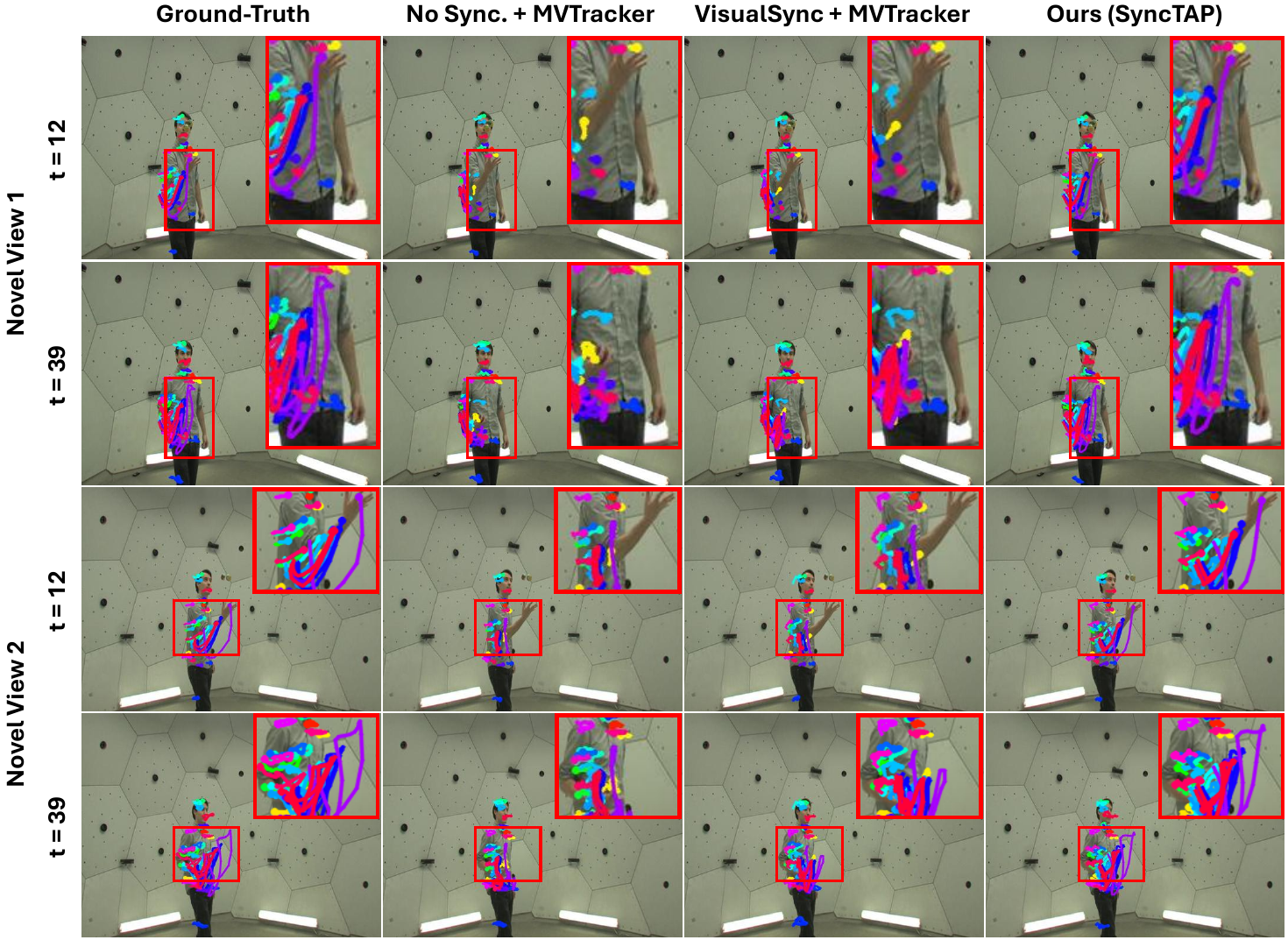}
\end{center}
\caption{\textbf{Multi-view 3D point tracking for unsynchronized videos on the CMU Panoptic Studio dataset.} We visualize 3D trajectories by projecting them onto novel viewpoints unseen in 4-view inference inputs. Our SyncTAP robustly estimates high-fidelity 3D trajectories for highly dynamic object (e.g. hand with purple/blue trajectory).}
\label{fig:qualitative_juggle_v2}
\end{figure}

\begin{figure}[ht]
\begin{center}
\includegraphics[width=0.89\linewidth]{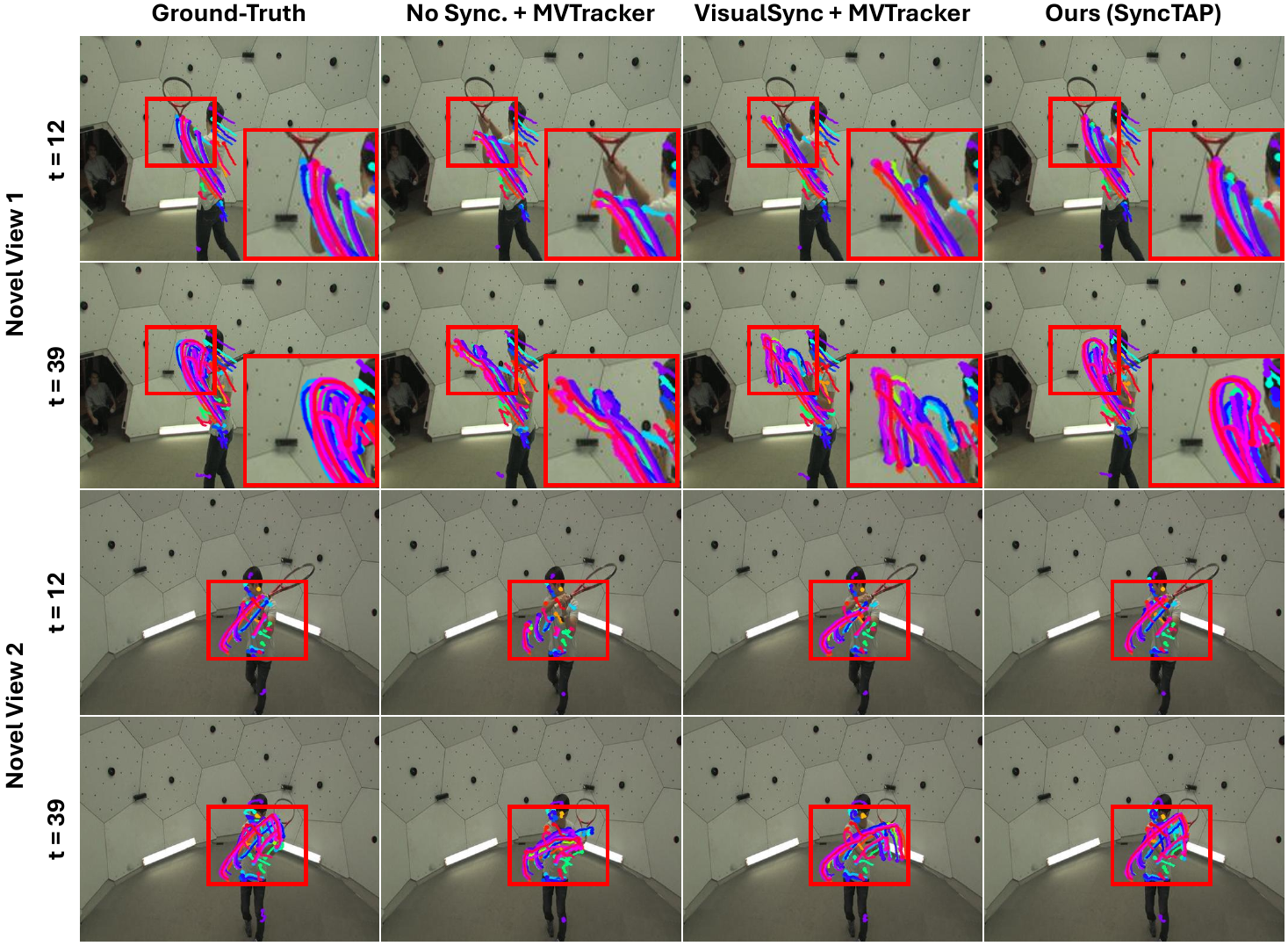}
\end{center}
\caption{\textbf{Multi-view 3D point tracking for unsynchronized videos on the CMU Panoptic Studio dataset.} We visualize 3D trajectories by projecting them onto novel viewpoints unseen in 4-view inference inputs. Our SyncTAP robustly estimates high-fidelity 3D trajectories for highly dynamic object (e.g. tennis racket with pink trajectories).}
\label{fig:qualitative_tennis}
\end{figure}

In this section, we visualize 3D trajectories by projecting them onto novel viewpoints unseen in 4-view inference input views. Successfully estimating multi-view consistent 3D trajectories leads to high-fidelity trajectory visualization on novel viewpoints. All the figures of Fig.~\ref{fig:qualitative_dexycb},~\ref{fig:qualitative_kubric},~\ref{fig:qualitative_juggle},~\ref{fig:qualitative_juggle_v2}, and~\ref{fig:qualitative_tennis} show the degraded 3D tracking performance of the baselines for highly dynamic objects, but show the high-fidelity 3D tracking performance of our SyncTAP even for highly dynamic objects. The figures commonly demonstrate that for highly dynamic objects, even slight temporal misalignment can result in large spatial difference across views, causing 3D tracking to fail even with slightly inaccurate time offset estimation.



Fig.~\ref{fig:qualitative_kubric} compares qualitative results of projected 3D trajectories across methods on the \textit{1342} scene of the MV-Kubric2 dataset by providing two frames for each of two novel viewpoints. Fig.~\ref{fig:qualitative_3dtracking} in the main paper shows the projected 3D trajectories on the \textit{1342} scene of the 12 fps MV-Kubric2 dataset by the setting of original input frames, and VisualSync~\citep{liu2025visualsync} also performs high-quality 3D tracking with quite good synchronization. In contrast, Fig.~\ref{fig:qualitative_kubric} shows the projected 3D trajectories on the same \textit{1342} scene of the 12 fps MV-Kubric2 dataset by the setting of downsampled($S=2$) input frames, and VisualSync~\citep{liu2025visualsync} fails to track highly dynamic objects such as blue basket.

Fig.~\ref{fig:qualitative_juggle} and~\ref{fig:qualitative_juggle_v2} compares qualitative results of projected 3D trajectories across methods on the \textit{juggle} scene of the CMU Panoptic Studio dataset for two different random seeds by providing two frames for each of two novel viewpoints. Both figures show that only our SyncTAP successfully tracks highly dynamic points such as hand with purple/light green trajectory and ball with pink trajectory in Fig.~\ref{fig:qualitative_juggle} and hand with purple/blue trajectory in Fig.~\ref{fig:qualitative_juggle_v2}.

Fig.~\ref{fig:qualitative_tennis} compares qualitative results of projected 3D trajectories across methods on the \textit{tennis} scene of the CMU Panoptic Studio dataset by providing two frames for each of two novel viewpoints. This figure also shows that only our SyncTAP smoothly follows the 3D trajectories of highly dynamic tennis racket.

\clearpage
\section{Limitations and Future Work}
\label{sec:limitation}

While our SyncTAP achieves strong performance for joint 2D/3D tracking and synchronization under unsynchronized multi-view videos, several limitations remain. First, our framework assumes accurate camera parameters and depth maps as inputs, inherited from our backbones MV-TAP~\citep{koo2026mv} and MVTracker~\citep{rajivc2025multi}. Second, following MV-TAP~\citep{koo2026mv}, we assume that multi-view 2D queries are given across all views, while single-view query initialization remains an open problem. Some foundation models for feature matching (e.g., DINOv3~\citep{simeoni2025dinov3}) and multi-view consistent depth (e.g., DepthAnything~3~\citep{lin2025depth} and MapAnything~\citep{keetha2026mapanything}) can provide reasonable initial estimates of multi-view queries that our framework would refine. As shown in Appendix~\ref{sec:robustness_query_source}, it is proven that our SyncTAP also robustly works for human pose estimated multi-view queries. Finally, we model per-view sub-frame time offsets as scalar values, which do not reflect clock drift and rolling-shutter effects. Importantly, given unsynchronized multi-view input videos, the main novelty of our SyncTAP is to bridge the gap between time-offset estimation and dynamic multi-view 2D/3D tracking via an unified framework that utilizes pretrained 2D trackers and epipolar constraint (with 2nd-order TSA) as geometric cues. For future work, we plan to relax these input constraints by jointly estimating camera poses, depths, query correspondences, time-varying offsets, and trajectories directly from unsynchronized multi-view input videos.

\end{document}